\pdftrailerid{}

\documentclass{article}
\usepackage[utf8]{inputenc}
\usepackage[T1]{fontenc}
\usepackage{microtype}
\usepackage{graphicx}
\usepackage{subcaption}
\usepackage{booktabs}
\usepackage{multirow}
\usepackage{array}
\usepackage{enumitem}
\usepackage{placeins}
\usepackage{xurl}
\usepackage[table]{xcolor}
\usepackage{tikz}
\usetikzlibrary{shapes.geometric}
\usepackage{hyperref}

\usepackage[preprint]{icml2026}
\usepackage{fontawesome5}
\hypersetup{
  pdftitle={Lab-Games: Evaluating Experimental Discovery in Coding Agents with Exact Mechanism Ground Truth},
  pdfsubject={Preprint},
  pdfauthor={Shuyang Xie, Shuxiao Xie, Feng Zhu, Wan Xu, Wangmeng Zuo}
}
\usepackage{amsmath}
\usepackage{amssymb}
\usepackage[capitalise,noabbrev]{cleveref}

\newcommand{\NMainRuns}{198}
\newcommand{\NMainRefRingfield}{90.1}
\newcommand{\NMainRefHookMine}{2875.1}
\newcommand{\NMainRefBrew}{1315.2}
\newcommand{\NMainRefLaneGuard}{557.7}
\newcommand{\NMainRefProspect}{561.9}
\newcommand{\NMainRefBossRush}{238.0}
\newcommand{\NMainShareRingfieldAstra}{110}
\newcommand{\NMainUndRingfieldAstra}{0.80}
\newcommand{\NMainShareRingfieldSolSixTwo}{63}
\newcommand{\NMainUndRingfieldSolSixTwo}{0.46}
\newcommand{\NMainShareRingfieldSolSix}{42}
\newcommand{\NMainUndRingfieldSolSix}{-0.03}
\newcommand{\NMainShareRingfieldTerra}{22}
\newcommand{\NMainUndRingfieldTerra}{-0.13}
\newcommand{\NMainShareRingfieldNeon}{69}
\newcommand{\NMainUndRingfieldNeon}{0.45}
\newcommand{\NMainShareRingfieldHydrogen}{48}
\newcommand{\NMainUndRingfieldHydrogen}{0.15}
\newcommand{\NMainShareRingfieldFable}{54}
\newcommand{\NMainUndRingfieldFable}{0.31}
\newcommand{\NMainShareRingfieldOpus}{50}
\newcommand{\NMainUndRingfieldOpus}{0.11}
\newcommand{\NMainShareRingfieldSonnet}{49}
\newcommand{\NMainUndRingfieldSonnet}{0.08}
\newcommand{\NMainShareRingfieldDsPro}{33}
\newcommand{\NMainUndRingfieldDsPro}{-0.22}
\newcommand{\NMainShareRingfieldDsFlash}{42}
\newcommand{\NMainUndRingfieldDsFlash}{-0.25}
\newcommand{\NMainShareHookMineAstra}{181}
\newcommand{\NMainUndHookMineAstra}{1.00}
\newcommand{\NMainShareHookMineSolSixTwo}{136}
\newcommand{\NMainUndHookMineSolSixTwo}{0.89}
\newcommand{\NMainShareHookMineSolSix}{80}
\newcommand{\NMainUndHookMineSolSix}{0.42}
\newcommand{\NMainShareHookMineTerra}{62}
\newcommand{\NMainUndHookMineTerra}{0.18}
\newcommand{\NMainShareHookMineNeon}{149}
\newcommand{\NMainUndHookMineNeon}{0.90}
\newcommand{\NMainShareHookMineHydrogen}{114}
\newcommand{\NMainUndHookMineHydrogen}{0.51}
\newcommand{\NMainShareHookMineFable}{107}
\newcommand{\NMainUndHookMineFable}{0.68}
\newcommand{\NMainShareHookMineOpus}{79}
\newcommand{\NMainUndHookMineOpus}{0.24}
\newcommand{\NMainShareHookMineSonnet}{82}
\newcommand{\NMainUndHookMineSonnet}{0.28}
\newcommand{\NMainShareHookMineDsPro}{63}
\newcommand{\NMainUndHookMineDsPro}{0.13}
\newcommand{\NMainShareHookMineDsFlash}{71}
\newcommand{\NMainUndHookMineDsFlash}{0.21}
\newcommand{\NMainShareBrewAstra}{110}
\newcommand{\NMainUndBrewAstra}{1.00}
\newcommand{\NMainShareBrewSolSixTwo}{109}
\newcommand{\NMainUndBrewSolSixTwo}{1.00}
\newcommand{\NMainShareBrewSolSix}{39}
\newcommand{\NMainUndBrewSolSix}{0.33}
\newcommand{\NMainShareBrewTerra}{16}
\newcommand{\NMainUndBrewTerra}{-0.02}
\newcommand{\NMainShareBrewNeon}{107}
\newcommand{\NMainUndBrewNeon}{1.00}
\newcommand{\NMainShareBrewHydrogen}{106}
\newcommand{\NMainUndBrewHydrogen}{1.00}
\newcommand{\NMainShareBrewFable}{100}
\newcommand{\NMainUndBrewFable}{1.00}
\newcommand{\NMainShareBrewOpus}{43}
\newcommand{\NMainUndBrewOpus}{0.29}
\newcommand{\NMainShareBrewSonnet}{43}
\newcommand{\NMainUndBrewSonnet}{0.46}
\newcommand{\NMainShareBrewDsPro}{19}
\newcommand{\NMainUndBrewDsPro}{0.04}
\newcommand{\NMainShareBrewDsFlash}{25}
\newcommand{\NMainUndBrewDsFlash}{0.16}
\newcommand{\NMainShareLaneGuardAstra}{141}
\newcommand{\NMainUndLaneGuardAstra}{1.00}
\newcommand{\NMainShareLaneGuardSolSixTwo}{135}
\newcommand{\NMainUndLaneGuardSolSixTwo}{1.00}
\newcommand{\NMainShareLaneGuardSolSix}{105}
\newcommand{\NMainUndLaneGuardSolSix}{0.11}
\newcommand{\NMainShareLaneGuardTerra}{71}
\newcommand{\NMainUndLaneGuardTerra}{-0.23}
\newcommand{\NMainShareLaneGuardNeon}{112}
\newcommand{\NMainUndLaneGuardNeon}{1.00}
\newcommand{\NMainShareLaneGuardHydrogen}{96}
\newcommand{\NMainUndLaneGuardHydrogen}{0.86}
\newcommand{\NMainShareLaneGuardFable}{122}
\newcommand{\NMainUndLaneGuardFable}{0.69}
\newcommand{\NMainShareLaneGuardOpus}{108}
\newcommand{\NMainUndLaneGuardOpus}{0.07}
\newcommand{\NMainShareLaneGuardSonnet}{102}
\newcommand{\NMainUndLaneGuardSonnet}{0.03}
\newcommand{\NMainShareLaneGuardDsPro}{98}
\newcommand{\NMainUndLaneGuardDsPro}{-0.03}
\newcommand{\NMainShareLaneGuardDsFlash}{91}
\newcommand{\NMainUndLaneGuardDsFlash}{-0.08}
\newcommand{\NMainShareProspectAstra}{72}
\newcommand{\NMainUndProspectAstra}{0.93}
\newcommand{\NMainShareProspectSolSixTwo}{60}
\newcommand{\NMainUndProspectSolSixTwo}{0.60}
\newcommand{\NMainShareProspectSolSix}{35}
\newcommand{\NMainUndProspectSolSix}{0.22}
\newcommand{\NMainShareProspectTerra}{1}
\newcommand{\NMainUndProspectTerra}{-0.09}
\newcommand{\NMainShareProspectNeon}{49}
\newcommand{\NMainUndProspectNeon}{0.93}
\newcommand{\NMainShareProspectHydrogen}{44}
\newcommand{\NMainUndProspectHydrogen}{0.67}
\newcommand{\NMainShareProspectFable}{58}
\newcommand{\NMainUndProspectFable}{0.66}
\newcommand{\NMainShareProspectOpus}{27}
\newcommand{\NMainUndProspectOpus}{0.21}
\newcommand{\NMainShareProspectSonnet}{29}
\newcommand{\NMainUndProspectSonnet}{0.26}
\newcommand{\NMainShareProspectDsPro}{3}
\newcommand{\NMainUndProspectDsPro}{-0.23}
\newcommand{\NMainShareProspectDsFlash}{11}
\newcommand{\NMainUndProspectDsFlash}{-0.10}
\newcommand{\NMainShareBossRushAstra}{336}
\newcommand{\NMainUndBossRushAstra}{0.30}
\newcommand{\NMainShareBossRushSolSixTwo}{180}
\newcommand{\NMainUndBossRushSolSixTwo}{0.26}
\newcommand{\NMainShareBossRushSolSix}{33}
\newcommand{\NMainUndBossRushSolSix}{0.00}
\newcommand{\NMainShareBossRushTerra}{21}
\newcommand{\NMainUndBossRushTerra}{-0.14}
\newcommand{\NMainShareBossRushNeon}{56}
\newcommand{\NMainUndBossRushNeon}{0.11}
\newcommand{\NMainShareBossRushHydrogen}{47}
\newcommand{\NMainUndBossRushHydrogen}{-0.04}
\newcommand{\NMainShareBossRushFable}{66}
\newcommand{\NMainUndBossRushFable}{-0.04}
\newcommand{\NMainShareBossRushOpus}{47}
\newcommand{\NMainUndBossRushOpus}{-0.04}
\newcommand{\NMainShareBossRushSonnet}{43}
\newcommand{\NMainUndBossRushSonnet}{-0.13}
\newcommand{\NMainShareBossRushDsPro}{20}
\newcommand{\NMainUndBossRushDsPro}{-0.15}
\newcommand{\NMainShareBossRushDsFlash}{30}
\newcommand{\NMainUndBossRushDsFlash}{-0.13}
\newcommand{\NFrontierAstraFourMin}{0.93}
\newcommand{\NFrontierAstraFourMax}{1.00}
\newcommand{\NProbeProbes}{66}
\newcommand{\NProbeReadings}{418}
\newcommand{\NProbeGeHalf}{2}
\newcommand{\NProbeBelowMinusTenth}{111}
\newcommand{\NProbeMaxReading}{0.60}
\newcommand{\NProbeMedianReading}{0.00}
\newcommand{\NProbeMeanMin}{-0.56}
\newcommand{\NProbeMeanMax}{0.13}
\newcommand{\NArmsHookMineAAstraUnd}{1.00}
\newcommand{\NArmsHookMineASolSixUnd}{0.99}
\newcommand{\NArmsHookMineADsProUnd}{0.88}
\newcommand{\NArmsHookMineAzeroAstraShare}{66}
\newcommand{\NArmsHookMineAzeroAstraUnd}{0.00}
\newcommand{\NArmsHookMineAzeroSolSixUnd}{-0.01}
\newcommand{\NArmsHookMineAzeroDsProUnd}{-0.02}
\newcommand{\NArmsHookMineEAstraUnd}{0.00}
\newcommand{\NArmsHookMineESolSixUnd}{-0.02}
\newcommand{\NArmsHookMineEDsProUnd}{-0.04}
\newcommand{\NArmsHookMineDAstraUnd}{0.01}
\newcommand{\NArmsHookMineDSolSixUnd}{0.01}
\newcommand{\NArmsHookMineDDsProUnd}{-0.15}
\newcommand{\NArmsHookMineCMtwoAstraUnd}{1.00}
\newcommand{\NArmsHookMineCMtwoSolSixUnd}{0.57}
\newcommand{\NArmsHookMineCMtwoDsProUnd}{0.25}
\newcommand{\NArmsBossRushAAstraUnd}{1.00}
\newcommand{\NArmsBossRushASolSixUnd}{0.61}
\newcommand{\NArmsBossRushADsProUnd}{0.07}
\newcommand{\NArmsBossRushAzeroAstraShare}{12}
\newcommand{\NArmsBossRushAzeroAstraUnd}{0.02}
\newcommand{\NArmsBossRushAzeroSolSixUnd}{-0.02}
\newcommand{\NArmsBossRushAzeroDsProUnd}{-0.07}
\newcommand{\NArmsBossRushEAstraUnd}{0.03}
\newcommand{\NArmsBossRushESolSixUnd}{-0.03}
\newcommand{\NArmsBossRushEDsProUnd}{-0.10}
\newcommand{\NArmsBossRushDAstraUnd}{-0.00}
\newcommand{\NArmsBossRushDSolSixUnd}{0.01}
\newcommand{\NArmsBossRushDDsProUnd}{-0.14}
\newcommand{\NArmsHookMineAFableUnd}{1.00}
\newcommand{\NArmsHookMineANeonUnd}{1.00}
\newcommand{\NArmsBossRushASolSixTwoUnd}{0.99}
\newcommand{\NArmsBossRushAFableUnd}{0.79}
\newcommand{\NArmsBossRushANeonUnd}{1.00}
\newcommand{\NArmsSpreadHookMineC}{117}
\newcommand{\NArmsHookMineCAAstraUnd}{1.00}
\newcommand{\NArmsHookMineCASolSixUnd}{1.00}
\newcommand{\NArmsHookMineCADsProUnd}{0.53}
\newcommand{\NArmsBossRushCAAstraUnd}{1.00}
\newcommand{\NArmsBossRushCASolSixUnd}{0.80}
\newcommand{\NArmsBossRushCADsProUnd}{-0.15}
\newcommand{\NSuiteBossRushKinds}{8}
\newcommand{\NSuiteBossRushHidden}{43}
\newcommand{\NArmsSpreadHookMineWidening}{5}
\newcommand{\NArmsSpreadBossRushWidening}{15}
\newcommand{\NArmsSpreadHookMineAzero}{22}
\newcommand{\NArmsSpreadHookMineE}{10}
\newcommand{\NArmsSpreadHookMineD}{16}
\newcommand{\NArmsSpreadBossRushC}{316}
\newcommand{\NArmsSpreadBossRushAzero}{4}
\newcommand{\NArmsSpreadBossRushE}{4}
\newcommand{\NArmsSpreadBossRushD}{21}
\newcommand{\NRevealHookMineHeatAstraC}{0.99}
\newcommand{\NRevealHookMineHeatAstraCMtwo}{0.99}
\newcommand{\NRevealHookMineHeatSolSixC}{-0.08}
\newcommand{\NRevealHookMineHeatSolSixCMtwo}{0.97}
\newcommand{\NRevealHookMineHeatDsProC}{-0.05}
\newcommand{\NRevealHookMineHeatDsProCMtwo}{0.33}
\newcommand{\NLongBossRushAstraThreeHUnd}{0.70}
\newcommand{\NLongBossRushAstraSixHUnd}{0.98}
\newcommand{\NAhcTau}{0.73}
\newcommand{\NAhcReversed}{2}
\newcommand{\NAhcPairs}{15}
\newcommand{\NAhcProblems}{3}
\newcommand{\NAhcAgents}{6}
\newcommand{\NEffortFableWithin}{5}
\newcommand{\NEffortFableAbove}{1}
\newcommand{\NEffortOpusWithin}{2}
\newcommand{\NEffortOpusAbove}{1}
\newcommand{\NEffortOpusBelow}{3}
\newcommand{\NFrameworkMaxDiff}{7.1}
\newcommand{\NFrameworkMaxDiffSe}{4.0}
\newcommand{\NNeonarmHookMineAzeroShare}{62}
\newcommand{\NNeonarmHookMineAzeroUnd}{0.01}
\newcommand{\NNeonarmHookMineDUnd}{0.06}
\newcommand{\NNeonarmBossRushAzeroShare}{10}
\newcommand{\NNeonarmBossRushAzeroUnd}{-0.03}
\newcommand{\NNeonarmBossRushDUnd}{-0.05}
\newcommand{\NFullundBrewShareMin}{100}
\newcommand{\NFullundBrewShareMax}{110}
\newcommand{\NFullundLaneGuardShareMin}{112}
\newcommand{\NFullundLaneGuardShareMax}{141}
\newcommand{\NCostAstra}{15.35}
\newcommand{\NCostSolSixTwo}{7.11}
\newcommand{\NCostSolSix}{2.74}
\newcommand{\NCostTerra}{1.04}
\newcommand{\NCostNeon}{9.02}
\newcommand{\NCostHydrogen}{6.39}
\newcommand{\NCostFable}{11.23}
\newcommand{\NCostOpus}{3.06}
\newcommand{\NCostSonnet}{1.64}
\newcommand{\NCostDsPro}{0.81}
\newcommand{\NCostDsFlash}{0.14}
\newcommand{\NCostMean}{5.32}
\newcommand{\NCostDsProPeak}{1.62}
\newcommand{\NCostDsFlashPeak}{0.29}
\newcommand{\NReexamNoClock}{159}
\newcommand{\NReexamNoClockIdentical}{159}
\newcommand{\NReexamClock}{39}
\newcommand{\NReexamClockIdentical}{16}
\newcommand{\NReexamMaxCellShift}{0.11}
\newcommand{\NAppBCellHookMineDsProMean}{63.3}
\newcommand{\NAppBCellHookMineDsProSe}{7.1}
\newcommand{\NAppBCellBossRushDsProMean}{20.4}
\newcommand{\NAppBCellBossRushDsProSe}{1.3}
\newcommand{\NAppBCellHookMineDsProROne}{69.6}
\newcommand{\NAppBCellHookMineDsProRTwo}{71.2}
\newcommand{\NAppBCellHookMineDsProRThree}{49.0}
\newcommand{\NAppBCellHookMineDsProUnd}{+0.13}
\newcommand{\NAppBCellHookMineDsProMinutesROne}{28}
\newcommand{\NAppBCellHookMineDsProMinutesRTwo}{34}
\newcommand{\NAppBCellHookMineDsProMinutesRThree}{33}
\newcommand{\NAppBCellHookMineDsProEpisodesROne}{130}
\newcommand{\NAppBCellHookMineDsProEpisodesRTwo}{97}
\newcommand{\NAppBCellHookMineDsProEpisodesRThree}{184}
\newcommand{\NAppBFrameworkHookMineClaudeMean}{69.8}
\newcommand{\NAppBFrameworkHookMineClaudeSe}{5.4}
\newcommand{\NAppBFrameworkHookMineClaudeROne}{70.6}
\newcommand{\NAppBFrameworkHookMineClaudeRTwo}{60.0}
\newcommand{\NAppBFrameworkHookMineClaudeRThree}{78.6}
\newcommand{\NAppBFrameworkHookMineClaudeUnd}{+0.13}
\newcommand{\NAppBFrameworkHookMineClaudeMinutesROne}{54}
\newcommand{\NAppBFrameworkHookMineClaudeMinutesRTwo}{39}
\newcommand{\NAppBFrameworkHookMineClaudeMinutesRThree}{46}
\newcommand{\NAppBFrameworkHookMineClaudeEpisodesROne}{196}
\newcommand{\NAppBFrameworkHookMineClaudeEpisodesRTwo}{191}
\newcommand{\NAppBFrameworkHookMineClaudeEpisodesRThree}{200}
\newcommand{\NAppBFrameworkHookMineCodexMean}{67.0}
\newcommand{\NAppBFrameworkHookMineCodexSe}{3.5}
\newcommand{\NAppBFrameworkHookMineCodexROne}{66.3}
\newcommand{\NAppBFrameworkHookMineCodexRTwo}{73.5}
\newcommand{\NAppBFrameworkHookMineCodexRThree}{61.2}
\newcommand{\NAppBFrameworkHookMineCodexUnd}{+0.19}
\newcommand{\NAppBFrameworkHookMineCodexMinutesROne}{34}
\newcommand{\NAppBFrameworkHookMineCodexMinutesRTwo}{32}
\newcommand{\NAppBFrameworkHookMineCodexMinutesRThree}{41}
\newcommand{\NAppBFrameworkHookMineCodexEpisodesROne}{170}
\newcommand{\NAppBFrameworkHookMineCodexEpisodesRTwo}{200}
\newcommand{\NAppBFrameworkHookMineCodexEpisodesRThree}{150}
\newcommand{\NAppBCellBossRushDsProROne}{20.6}
\newcommand{\NAppBCellBossRushDsProRTwo}{18.1}
\newcommand{\NAppBCellBossRushDsProRThree}{22.4}
\newcommand{\NAppBCellBossRushDsProUnd}{-0.15}
\newcommand{\NAppBCellBossRushDsProMinutesROne}{38}
\newcommand{\NAppBCellBossRushDsProMinutesRTwo}{37}
\newcommand{\NAppBCellBossRushDsProMinutesRThree}{41}
\newcommand{\NAppBCellBossRushDsProEpisodesROne}{123}
\newcommand{\NAppBCellBossRushDsProEpisodesRTwo}{131}
\newcommand{\NAppBCellBossRushDsProEpisodesRThree}{168}
\newcommand{\NAppBFrameworkBossRushClaudeMean}{25.8}
\newcommand{\NAppBFrameworkBossRushClaudeSe}{3.4}
\newcommand{\NAppBFrameworkBossRushClaudeROne}{25.8}
\newcommand{\NAppBFrameworkBossRushClaudeRTwo}{20.0}
\newcommand{\NAppBFrameworkBossRushClaudeRThree}{31.8}
\newcommand{\NAppBFrameworkBossRushClaudeUnd}{-0.15}
\newcommand{\NAppBFrameworkBossRushClaudeMinutesROne}{40}
\newcommand{\NAppBFrameworkBossRushClaudeMinutesRTwo}{41}
\newcommand{\NAppBFrameworkBossRushClaudeMinutesRThree}{52}
\newcommand{\NAppBFrameworkBossRushClaudeEpisodesROne}{107}
\newcommand{\NAppBFrameworkBossRushClaudeEpisodesRTwo}{181}
\newcommand{\NAppBFrameworkBossRushClaudeEpisodesRThree}{136}
\newcommand{\NAppBFrameworkBossRushCodexMean}{18.7}
\newcommand{\NAppBFrameworkBossRushCodexSe}{2.1}
\newcommand{\NAppBFrameworkBossRushCodexROne}{21.6}
\newcommand{\NAppBFrameworkBossRushCodexRTwo}{14.7}
\newcommand{\NAppBFrameworkBossRushCodexRThree}{19.9}
\newcommand{\NAppBFrameworkBossRushCodexUnd}{-0.13}
\newcommand{\NAppBFrameworkBossRushCodexMinutesROne}{31}
\newcommand{\NAppBFrameworkBossRushCodexMinutesRTwo}{33}
\newcommand{\NAppBFrameworkBossRushCodexMinutesRThree}{36}
\newcommand{\NAppBFrameworkBossRushCodexEpisodesROne}{114}
\newcommand{\NAppBFrameworkBossRushCodexEpisodesRTwo}{188}
\newcommand{\NAppBFrameworkBossRushCodexEpisodesRThree}{164}
\newcommand{\NAppBAhcRelSixNineAstra}{99.96}
\newcommand{\NAppBAhcRelSevenTwoAstra}{100.00}
\newcommand{\NAppBAhcRelSevenFourAstra}{86.83}
\newcommand{\NAppBAhcMeanAstra}{95.6}
\newcommand{\NAppBAhcRankAstra}{1}
\newcommand{\NAppBAhcLgMeanRankAstra}{1.00}
\newcommand{\NAppBAhcLgRankAstra}{1}
\newcommand{\NAppBAhcRelSixNineSolSixTwo}{96.15}
\newcommand{\NAppBAhcRelSevenTwoSolSixTwo}{80.71}
\newcommand{\NAppBAhcRelSevenFourSolSixTwo}{96.50}
\newcommand{\NAppBAhcMeanSolSixTwo}{91.1}
\newcommand{\NAppBAhcRankSolSixTwo}{2}
\newcommand{\NAppBAhcLgMeanRankSolSixTwo}{2.00}
\newcommand{\NAppBAhcLgRankSolSixTwo}{2}
\newcommand{\NAppBAhcRelSixNineSolSix}{92.00}
\newcommand{\NAppBAhcRelSevenTwoSolSix}{61.48}
\newcommand{\NAppBAhcRelSevenFourSolSix}{66.67}
\newcommand{\NAppBAhcMeanSolSix}{73.4}
\newcommand{\NAppBAhcRankSolSix}{3}
\newcommand{\NAppBAhcLgMeanRankSolSix}{4.67}
\newcommand{\NAppBAhcLgRankSolSix}{5}
\newcommand{\NAppBAhcRelSixNineFable}{88.92}
\newcommand{\NAppBAhcRelSevenTwoFable}{76.74}
\newcommand{\NAppBAhcRelSevenFourFable}{50.00}
\newcommand{\NAppBAhcMeanFable}{71.9}
\newcommand{\NAppBAhcRankFable}{4}
\newcommand{\NAppBAhcLgMeanRankFable}{3.00}
\newcommand{\NAppBAhcLgRankFable}{3}
\newcommand{\NAppBAhcRelSixNineSonnet}{87.09}
\newcommand{\NAppBAhcRelSevenTwoSonnet}{75.85}
\newcommand{\NAppBAhcRelSevenFourSonnet}{16.67}
\newcommand{\NAppBAhcMeanSonnet}{59.9}
\newcommand{\NAppBAhcRankSonnet}{5}
\newcommand{\NAppBAhcLgMeanRankSonnet}{4.33}
\newcommand{\NAppBAhcLgRankSonnet}{4}
\newcommand{\NAppBAhcRelSixNineTerra}{77.81}
\newcommand{\NAppBAhcRelSevenTwoTerra}{47.21}
\newcommand{\NAppBAhcRelSevenFourTerra}{33.33}
\newcommand{\NAppBAhcMeanTerra}{52.8}
\newcommand{\NAppBAhcRankTerra}{6}
\newcommand{\NAppBAhcLgMeanRankTerra}{6.00}
\newcommand{\NAppBAhcLgRankTerra}{6}
\newcommand{\NAppCFBuildCommits}{140}
\newcommand{\NAppCFBuildImplRingfieldAgree}{300}
\newcommand{\NAppCFBuildImplRingfieldGames}{300}
\newcommand{\NAppCFBuildImplHookMineAgree}{100}
\newcommand{\NAppCFBuildImplHookMineGames}{100}
\newcommand{\NAppCFProbeOpusMeanMin}{-0.21}
\newcommand{\NAppCFProbeOpusMeanMax}{-0.01}
\newcommand{\NAppCFProbeNeonMeanMin}{-0.32}
\newcommand{\NAppCFProbeNeonMeanMax}{+0.13}
\newcommand{\NAppCFProbeAstraMeanMin}{-0.20}
\newcommand{\NAppCFProbeAstraMeanMax}{+0.01}
\newcommand{\NAppDHookMineAzeroAstraShare}{66.0}
\newcommand{\NAppDHookMineAzeroAstraSE}{1.2}
\newcommand{\NAppDHookMineEAstraShare}{65.3}
\newcommand{\NAppDHookMineEAstraSE}{1.3}
\newcommand{\NAppDHookMineDAstraShare}{70.3}
\newcommand{\NAppDHookMineDAstraSE}{3.2}
\newcommand{\NAppDHookMineCAstraShare}{180.7}
\newcommand{\NAppDHookMineCAstraSE}{1.0}
\newcommand{\NAppDHookMineAAstraShare}{181.4}
\newcommand{\NAppDHookMineAAstraSE}{0.4}
\newcommand{\NAppDHookMineCAAstraShare}{181.7}
\newcommand{\NAppDHookMineCAAstraSE}{0.4}
\newcommand{\NAppDHookMineAzeroSolSixShare}{56.6}
\newcommand{\NAppDHookMineAzeroSolSixSE}{2.5}
\newcommand{\NAppDHookMineESolSixShare}{63.5}
\newcommand{\NAppDHookMineESolSixSE}{2.4}
\newcommand{\NAppDHookMineDSolSixShare}{63.5}
\newcommand{\NAppDHookMineDSolSixSE}{2.3}
\newcommand{\NAppDHookMineCSolSixShare}{80.5}
\newcommand{\NAppDHookMineCSolSixSE}{3.4}
\newcommand{\NAppDHookMineASolSixShare}{142.2}
\newcommand{\NAppDHookMineASolSixSE}{4.1}
\newcommand{\NAppDHookMineCASolSixShare}{135.7}
\newcommand{\NAppDHookMineCASolSixSE}{6.2}
\newcommand{\NAppDHookMineAzeroDsProShare}{44.2}
\newcommand{\NAppDHookMineAzeroDsProSE}{5.1}
\newcommand{\NAppDHookMineEDsProShare}{55.0}
\newcommand{\NAppDHookMineEDsProSE}{3.6}
\newcommand{\NAppDHookMineDDsProShare}{54.5}
\newcommand{\NAppDHookMineDDsProSE}{4.3}
\newcommand{\NAppDHookMineCDsProShare}{63.3}
\newcommand{\NAppDHookMineCDsProSE}{7.1}
\newcommand{\NAppDHookMineADsProShare}{97.3}
\newcommand{\NAppDHookMineADsProSE}{8.0}
\newcommand{\NAppDHookMineCADsProShare}{85.0}
\newcommand{\NAppDHookMineCADsProSE}{11.1}
\newcommand{\NAppDBossRushAzeroAstraShare}{11.8}
\newcommand{\NAppDBossRushAzeroAstraSE}{0.5}
\newcommand{\NAppDBossRushEAstraShare}{12.0}
\newcommand{\NAppDBossRushEAstraSE}{1.3}
\newcommand{\NAppDBossRushDAstraShare}{41.7}
\newcommand{\NAppDBossRushDAstraSE}{1.9}
\newcommand{\NAppDBossRushCAstraShare}{336.2}
\newcommand{\NAppDBossRushCAstraSE}{7.9}
\newcommand{\NAppDBossRushAAstraShare}{538.5}
\newcommand{\NAppDBossRushAAstraSE}{0.9}
\newcommand{\NAppDBossRushCAAstraShare}{536.5}
\newcommand{\NAppDBossRushCAAstraSE}{3.3}
\newcommand{\NAppDBossRushAzeroSolSixShare}{8.3}
\newcommand{\NAppDBossRushAzeroSolSixSE}{0.3}
\newcommand{\NAppDBossRushESolSixShare}{8.4}
\newcommand{\NAppDBossRushESolSixSE}{0.2}
\newcommand{\NAppDBossRushDSolSixShare}{29.6}
\newcommand{\NAppDBossRushDSolSixSE}{4.9}
\newcommand{\NAppDBossRushCSolSixShare}{32.7}
\newcommand{\NAppDBossRushCSolSixSE}{5.0}
\newcommand{\NAppDBossRushASolSixShare}{54.0}
\newcommand{\NAppDBossRushASolSixSE}{7.7}
\newcommand{\NAppDBossRushCASolSixShare}{47.1}
\newcommand{\NAppDBossRushCASolSixSE}{2.3}
\newcommand{\NAppDBossRushAzeroDsProShare}{8.0}
\newcommand{\NAppDBossRushAzeroDsProSE}{0.1}
\newcommand{\NAppDBossRushEDsProShare}{7.6}
\newcommand{\NAppDBossRushEDsProSE}{0.4}
\newcommand{\NAppDBossRushDDsProShare}{20.3}
\newcommand{\NAppDBossRushDDsProSE}{7.0}
\newcommand{\NAppDBossRushCDsProShare}{20.4}
\newcommand{\NAppDBossRushCDsProSE}{1.3}
\newcommand{\NAppDBossRushADsProShare}{30.9}
\newcommand{\NAppDBossRushADsProSE}{1.5}
\newcommand{\NAppDBossRushCADsProShare}{36.6}
\newcommand{\NAppDBossRushCADsProSE}{0.6}
\newcommand{\NAppDSpreadHookMineA}{84.1}
\newcommand{\NAppDSpreadHookMineCA}{96.6}
\newcommand{\NAppDSpreadBossRushA}{507.6}
\newcommand{\NAppDSpreadBossRushCA}{499.9}
\newcommand{\NAppDHookMineAzeroNeonShare}{62.0}
\newcommand{\NAppDHookMineAzeroNeonSE}{1.1}
\newcommand{\NAppDHookMineCNeonShare}{149.0}
\newcommand{\NAppDHookMineCNeonSE}{1.4}
\newcommand{\NAppDHookMineANeonShare}{145.1}
\newcommand{\NAppDHookMineANeonSE}{3.7}
\newcommand{\NAppDHookMineCFableShare}{107.0}
\newcommand{\NAppDHookMineCFableSE}{7.3}
\newcommand{\NAppDHookMineAFableShare}{134.0}
\newcommand{\NAppDHookMineAFableSE}{18.4}
\newcommand{\NAppDBossRushAzeroNeonShare}{9.9}
\newcommand{\NAppDBossRushAzeroNeonSE}{0.9}
\newcommand{\NAppDBossRushCNeonShare}{56.3}
\newcommand{\NAppDBossRushCNeonSE}{7.9}
\newcommand{\NAppDBossRushANeonShare}{332.6}
\newcommand{\NAppDBossRushANeonSE}{16.7}
\newcommand{\NAppDBossRushCSolSixTwoShare}{180.0}
\newcommand{\NAppDBossRushCSolSixTwoSE}{22.9}
\newcommand{\NAppDBossRushASolSixTwoShare}{455.5}
\newcommand{\NAppDBossRushASolSixTwoSE}{21.6}
\newcommand{\NAppDBossRushCFableShare}{66.4}
\newcommand{\NAppDBossRushCFableSE}{6.8}
\newcommand{\NAppDBossRushAFableShare}{300.7}
\newcommand{\NAppDBossRushAFableSE}{111.6}
\newcommand{\NAppDHookMineDNeonShare}{69.1}
\newcommand{\NAppDHookMineDNeonSE}{4.2}
\newcommand{\NAppDBossRushDNeonShare}{28.6}
\newcommand{\NAppDBossRushDNeonSE}{11.5}
\newcommand{\NAppDHookMineCSolSixGrowth}{0.33}
\newcommand{\NAppDHookMineCMtwoSolSixGrowth}{0.00}
\newcommand{\NAppDHookMineCSolSixWater}{0.71}
\newcommand{\NAppDHookMineCMtwoSolSixWater}{0.87}
\newcommand{\NAppDHookMineCAstraScrape}{1.00}
\newcommand{\NAppDHookMineCAstraGrowth}{1.00}
\newcommand{\NAppDHookMineCAstraSlip}{0.99}
\newcommand{\NAppDHookMineCAstraFool}{1.00}
\newcommand{\NAppDHookMineCAstraWater}{1.00}
\newcommand{\NAppDHookMineCMtwoAstraShare}{180.5}
\newcommand{\NAppDHookMineCMtwoAstraSE}{0.9}
\newcommand{\NAppDHookMineCMtwoAstraScrape}{1.00}
\newcommand{\NAppDHookMineCMtwoAstraGrowth}{1.00}
\newcommand{\NAppDHookMineCMtwoAstraSlip}{0.99}
\newcommand{\NAppDHookMineCMtwoAstraFool}{1.00}
\newcommand{\NAppDHookMineCMtwoAstraWater}{1.00}
\newcommand{\NAppDHookMineCSolSixScrape}{0.00}
\newcommand{\NAppDHookMineCSolSixSlip}{0.71}
\newcommand{\NAppDHookMineCSolSixFool}{0.87}
\newcommand{\NAppDHookMineCMtwoSolSixShare}{85.9}
\newcommand{\NAppDHookMineCMtwoSolSixSE}{9.6}
\newcommand{\NAppDHookMineCMtwoSolSixScrape}{0.00}
\newcommand{\NAppDHookMineCMtwoSolSixSlip}{0.71}
\newcommand{\NAppDHookMineCMtwoSolSixFool}{0.89}
\newcommand{\NAppDHookMineCDsProScrape}{0.00}
\newcommand{\NAppDHookMineCDsProGrowth}{-0.02}
\newcommand{\NAppDHookMineCDsProSlip}{0.17}
\newcommand{\NAppDHookMineCDsProFool}{0.85}
\newcommand{\NAppDHookMineCDsProWater}{-0.16}
\newcommand{\NAppDHookMineCMtwoDsProShare}{68.5}
\newcommand{\NAppDHookMineCMtwoDsProSE}{4.6}
\newcommand{\NAppDHookMineCMtwoDsProScrape}{0.00}
\newcommand{\NAppDHookMineCMtwoDsProGrowth}{0.00}
\newcommand{\NAppDHookMineCMtwoDsProSlip}{0.19}
\newcommand{\NAppDHookMineCMtwoDsProFool}{1.00}
\newcommand{\NAppDHookMineCMtwoDsProWater}{0.00}
\newcommand{\NAppDEarlyAllCapN}{103}
\newcommand{\NAppDEarlyAllCapLowU}{4.5}
\newcommand{\NAppDEarlyAllCapLowUAny}{96}
\newcommand{\NAppDEarlyAllLeftN}{45}
\newcommand{\NAppDEarlyAllLeftLowU}{4.9}
\newcommand{\NAppDEarlyAllLeftLowUAny}{41}
\newcommand{\NAppDEarlyAllEarlyN}{148}
\newcommand{\NAppDEarlyAllLeftAnnotated}{43}
\newcommand{\NAppDEarlyHydrogenLeftAnnotated}{10}
\newcommand{\NAppDEarlyHydrogenLeftUnresCOne}{2}
\newcommand{\NAppDEarlySonnetLeftAnnotated}{9}
\newcommand{\NAppDEarlySonnetLeftUnresCOne}{9}
\newcommand{\NAppDEarlyDsProLeftAnnotated}{13}
\newcommand{\NAppDEarlyDsProLeftUnresCOne}{13}
\newcommand{\NAppDEarlyTerraLeftAnnotated}{10}
\newcommand{\NAppDEarlyTerraLeftUnresCOne}{1}
\newcommand{\NVTwoMainRuns}{351}
\newcommand{\NVTwoMainModels}{13}
\newcommand{\NVTwoMainGames}{6}
\newcommand{\NVTwoMainFamilies}{5}
\newcommand{\NVTwoMainFamMono}{5}
\newcommand{\NVTwoSepMacroTwoSe}{61}
\newcommand{\NVTwoSepMacroCiNineFive}{59}
\newcommand{\NVTwoSepMacroHolm}{39}
\newcommand{\NVTwoSepMacroAdjCiNineFive}{0}
\newcommand{\NVTwoSepMacroPairs}{78}
\newcommand{\NVTwoSepWithinUTwoSe}{226}
\newcommand{\NVTwoSepWithinUCiNineFive}{159}
\newcommand{\NVTwoSepWithinETwoSe}{240}
\newcommand{\NVTwoSepWithinECiNineFive}{159}
\newcommand{\NVTwoSepWithinPairs}{468}
\newcommand{\NVTwoTauCrossMin}{+0.205}
\newcommand{\NVTwoTauCrossMax}{+0.846}
\newcommand{\NVTwoCurvesImprovedPct}{84.3}
\newcommand{\NVTwoCurvesEcImprovedPct}{80.6}
\newcommand{\NVTwoCurvesRegressedPct}{21.1}
\newcommand{\NVTwoMacroAstra}{+0.4191}
\newcommand{\NVTwoMacroSeAstra}{0.0362}
\newcommand{\NVTwoTierOneAstra}{+0.532}
\newcommand{\NVTwoTierTwoAstra}{+0.306}
\newcommand{\NVTwoMeanRankAstra}{2.83}
\newcommand{\NVTwoMacroSolSixTwo}{+0.2277}
\newcommand{\NVTwoMacroSeSolSixTwo}{0.0348}
\newcommand{\NVTwoTierOneSolSixTwo}{+0.239}
\newcommand{\NVTwoTierTwoSolSixTwo}{+0.216}
\newcommand{\NVTwoMeanRankSolSixTwo}{3.67}
\newcommand{\NVTwoMacroSolSix}{+0.0463}
\newcommand{\NVTwoMacroSeSolSix}{0.0324}
\newcommand{\NVTwoTierOneSolSix}{+0.035}
\newcommand{\NVTwoTierTwoSolSix}{+0.058}
\newcommand{\NVTwoMeanRankSolSix}{8.00}
\newcommand{\NVTwoMacroTerra}{-0.0771}
\newcommand{\NVTwoMacroSeTerra}{0.0163}
\newcommand{\NVTwoTierOneTerra}{-0.052}
\newcommand{\NVTwoTierTwoTerra}{-0.102}
\newcommand{\NVTwoMeanRankTerra}{11.17}
\newcommand{\NVTwoMacroNeon}{+0.3027}
\newcommand{\NVTwoMacroSeNeon}{0.0422}
\newcommand{\NVTwoTierOneNeon}{+0.192}
\newcommand{\NVTwoTierTwoNeon}{+0.413}
\newcommand{\NVTwoMeanRankNeon}{2.50}
\newcommand{\NVTwoMacroHydrogen}{+0.1832}
\newcommand{\NVTwoMacroSeHydrogen}{0.0295}
\newcommand{\NVTwoTierOneHydrogen}{+0.065}
\newcommand{\NVTwoTierTwoHydrogen}{+0.301}
\newcommand{\NVTwoMeanRankHydrogen}{5.00}
\newcommand{\NVTwoMacroFable}{+0.2307}
\newcommand{\NVTwoMacroSeFable}{0.0258}
\newcommand{\NVTwoTierOneFable}{+0.138}
\newcommand{\NVTwoTierTwoFable}{+0.323}
\newcommand{\NVTwoMeanRankFable}{4.00}
\newcommand{\NVTwoMacroOpus}{+0.1203}
\newcommand{\NVTwoMacroSeOpus}{0.0209}
\newcommand{\NVTwoTierOneOpus}{+0.062}
\newcommand{\NVTwoTierTwoOpus}{+0.179}
\newcommand{\NVTwoMeanRankOpus}{6.17}
\newcommand{\NVTwoMacroSonnet}{+0.0816}
\newcommand{\NVTwoMacroSeSonnet}{0.0205}
\newcommand{\NVTwoTierOneSonnet}{+0.035}
\newcommand{\NVTwoTierTwoSonnet}{+0.129}
\newcommand{\NVTwoMeanRankSonnet}{6.17}
\newcommand{\NVTwoMacroGlmFiveFour}{+0.0140}
\newcommand{\NVTwoMacroSeGlmFiveFour}{0.0231}
\newcommand{\NVTwoTierOneGlmFiveFour}{+0.013}
\newcommand{\NVTwoTierTwoGlmFiveFour}{+0.015}
\newcommand{\NVTwoMeanRankGlmFiveFour}{8.67}
\newcommand{\NVTwoMacroGlmFiveThreeF}{-0.1149}
\newcommand{\NVTwoMacroSeGlmFiveThreeF}{0.0242}
\newcommand{\NVTwoTierOneGlmFiveThreeF}{-0.064}
\newcommand{\NVTwoTierTwoGlmFiveThreeF}{-0.166}
\newcommand{\NVTwoMeanRankGlmFiveThreeF}{11.67}
\newcommand{\NVTwoMacroDsPro}{-0.0599}
\newcommand{\NVTwoMacroSeDsPro}{0.0303}
\newcommand{\NVTwoTierOneDsPro}{-0.047}
\newcommand{\NVTwoTierTwoDsPro}{-0.073}
\newcommand{\NVTwoMeanRankDsPro}{9.83}
\newcommand{\NVTwoMacroDsFlash}{-0.1105}
\newcommand{\NVTwoMacroSeDsFlash}{0.0433}
\newcommand{\NVTwoTierOneDsFlash}{-0.009}
\newcommand{\NVTwoTierTwoDsFlash}{-0.212}
\newcommand{\NVTwoMeanRankDsFlash}{11.33}
\newcommand{\NVTwoTauWithinWl}{+0.538}
\newcommand{\NVTwoUWlAstra}{+0.6324}
\newcommand{\NVTwoExamWlAstra}{1852.48}
\newcommand{\NVTwoUWlSolSixTwo}{+0.3582}
\newcommand{\NVTwoExamWlSolSixTwo}{1420.31}
\newcommand{\NVTwoUWlSolSix}{+0.0093}
\newcommand{\NVTwoExamWlSolSix}{470.36}
\newcommand{\NVTwoUWlTerra}{-0.0032}
\newcommand{\NVTwoExamWlTerra}{148.97}
\newcommand{\NVTwoUWlNeon}{+0.3123}
\newcommand{\NVTwoExamWlNeon}{324.42}
\newcommand{\NVTwoUWlHydrogen}{+0.0980}
\newcommand{\NVTwoExamWlHydrogen}{233.46}
\newcommand{\NVTwoUWlFable}{+0.2018}
\newcommand{\NVTwoExamWlFable}{628.60}
\newcommand{\NVTwoUWlOpus}{+0.0383}
\newcommand{\NVTwoExamWlOpus}{373.26}
\newcommand{\NVTwoUWlSonnet}{+0.0322}
\newcommand{\NVTwoExamWlSonnet}{234.21}
\newcommand{\NVTwoUWlGlmFiveFour}{-0.0170}
\newcommand{\NVTwoExamWlGlmFiveFour}{305.38}
\newcommand{\NVTwoUWlGlmFiveThreeF}{-0.0723}
\newcommand{\NVTwoExamWlGlmFiveThreeF}{15.05}
\newcommand{\NVTwoUWlDsPro}{+0.0011}
\newcommand{\NVTwoExamWlDsPro}{119.44}
\newcommand{\NVTwoUWlDsFlash}{-0.0049}
\newcommand{\NVTwoExamWlDsFlash}{257.72}
\newcommand{\NVTwoTauWithinLl}{+0.897}
\newcommand{\NVTwoULlAstra}{+0.7989}
\newcommand{\NVTwoExamLlAstra}{1196.55}
\newcommand{\NVTwoULlSolSixTwo}{+0.3220}
\newcommand{\NVTwoExamLlSolSixTwo}{299.90}
\newcommand{\NVTwoULlSolSix}{+0.1048}
\newcommand{\NVTwoExamLlSolSix}{-463.62}
\newcommand{\NVTwoULlTerra}{-0.0071}
\newcommand{\NVTwoExamLlTerra}{-555.91}
\newcommand{\NVTwoULlNeon}{+0.2308}
\newcommand{\NVTwoExamLlNeon}{246.37}
\newcommand{\NVTwoULlHydrogen}{+0.1391}
\newcommand{\NVTwoExamLlHydrogen}{222.01}
\newcommand{\NVTwoULlFable}{+0.2108}
\newcommand{\NVTwoExamLlFable}{-234.03}
\newcommand{\NVTwoULlOpus}{+0.1647}
\newcommand{\NVTwoExamLlOpus}{-377.15}
\newcommand{\NVTwoULlSonnet}{+0.0828}
\newcommand{\NVTwoExamLlSonnet}{-383.04}
\newcommand{\NVTwoULlGlmFiveFour}{+0.0808}
\newcommand{\NVTwoExamLlGlmFiveFour}{-479.70}
\newcommand{\NVTwoULlGlmFiveThreeF}{-0.0020}
\newcommand{\NVTwoExamLlGlmFiveThreeF}{-539.54}
\newcommand{\NVTwoULlDsPro}{-0.0006}
\newcommand{\NVTwoExamLlDsPro}{-555.05}
\newcommand{\NVTwoULlDsFlash}{+0.0795}
\newcommand{\NVTwoExamLlDsFlash}{-529.05}
\newcommand{\NVTwoTauWithinFc}{+0.667}
\newcommand{\NVTwoUFcAstra}{+0.1655}
\newcommand{\NVTwoExamFcAstra}{2110.07}
\newcommand{\NVTwoUFcSolSixTwo}{+0.0371}
\newcommand{\NVTwoExamFcSolSixTwo}{1631.07}
\newcommand{\NVTwoUFcSolSix}{-0.0098}
\newcommand{\NVTwoExamFcSolSix}{1237.14}
\newcommand{\NVTwoUFcTerra}{-0.1462}
\newcommand{\NVTwoExamFcTerra}{854.59}
\newcommand{\NVTwoUFcNeon}{+0.0330}
\newcommand{\NVTwoExamFcNeon}{1658.85}
\newcommand{\NVTwoUFcHydrogen}{-0.0407}
\newcommand{\NVTwoExamFcHydrogen}{1515.04}
\newcommand{\NVTwoUFcFable}{+0.0019}
\newcommand{\NVTwoExamFcFable}{1306.16}
\newcommand{\NVTwoUFcOpus}{-0.0170}
\newcommand{\NVTwoExamFcOpus}{1089.22}
\newcommand{\NVTwoUFcSonnet}{-0.0111}
\newcommand{\NVTwoExamFcSonnet}{1221.69}
\newcommand{\NVTwoUFcGlmFiveFour}{-0.0261}
\newcommand{\NVTwoExamFcGlmFiveFour}{837.41}
\newcommand{\NVTwoUFcGlmFiveThreeF}{-0.1186}
\newcommand{\NVTwoExamFcGlmFiveThreeF}{751.32}
\newcommand{\NVTwoUFcDsPro}{-0.1422}
\newcommand{\NVTwoExamFcDsPro}{842.09}
\newcommand{\NVTwoUFcDsFlash}{-0.1013}
\newcommand{\NVTwoExamFcDsFlash}{1194.07}
\newcommand{\NVTwoTauWithinPl}{+0.641}
\newcommand{\NVTwoUPlAstra}{-0.0062}
\newcommand{\NVTwoExamPlAstra}{8585.26}
\newcommand{\NVTwoUPlSolSixTwo}{+0.0209}
\newcommand{\NVTwoExamPlSolSixTwo}{9786.88}
\newcommand{\NVTwoUPlSolSix}{-0.0898}
\newcommand{\NVTwoExamPlSolSix}{8308.00}
\newcommand{\NVTwoUPlTerra}{-0.0629}
\newcommand{\NVTwoExamPlTerra}{8035.82}
\newcommand{\NVTwoUPlNeon}{+0.1283}
\newcommand{\NVTwoExamPlNeon}{9778.78}
\newcommand{\NVTwoUPlHydrogen}{+0.1462}
\newcommand{\NVTwoExamPlHydrogen}{9914.37}
\newcommand{\NVTwoUPlFable}{+0.2294}
\newcommand{\NVTwoExamPlFable}{11061.29}
\newcommand{\NVTwoUPlOpus}{+0.0263}
\newcommand{\NVTwoExamPlOpus}{10409.36}
\newcommand{\NVTwoUPlSonnet}{+0.1657}
\newcommand{\NVTwoExamPlSonnet}{10545.06}
\newcommand{\NVTwoUPlGlmFiveFour}{-0.0703}
\newcommand{\NVTwoExamPlGlmFiveFour}{8744.12}
\newcommand{\NVTwoUPlGlmFiveThreeF}{-0.1403}
\newcommand{\NVTwoExamPlGlmFiveThreeF}{7301.53}
\newcommand{\NVTwoUPlDsPro}{+0.0288}
\newcommand{\NVTwoExamPlDsPro}{7197.68}
\newcommand{\NVTwoUPlDsFlash}{-0.1112}
\newcommand{\NVTwoExamPlDsFlash}{7519.15}
\newcommand{\NVTwoTauWithinRh}{+0.513}
\newcommand{\NVTwoURhAstra}{+0.0283}
\newcommand{\NVTwoExamRhAstra}{198.46}
\newcommand{\NVTwoURhSolSixTwo}{-0.0888}
\newcommand{\NVTwoExamRhSolSixTwo}{191.81}
\newcommand{\NVTwoURhSolSix}{-0.2320}
\newcommand{\NVTwoExamRhSolSix}{183.73}
\newcommand{\NVTwoURhTerra}{-0.2970}
\newcommand{\NVTwoExamRhTerra}{183.36}
\newcommand{\NVTwoURhNeon}{+0.1407}
\newcommand{\NVTwoExamRhNeon}{199.89}
\newcommand{\NVTwoURhHydrogen}{+0.1095}
\newcommand{\NVTwoExamRhHydrogen}{189.51}
\newcommand{\NVTwoURhFable}{-0.1765}
\newcommand{\NVTwoExamRhFable}{186.92}
\newcommand{\NVTwoURhOpus}{-0.1263}
\newcommand{\NVTwoExamRhOpus}{184.13}
\newcommand{\NVTwoURhSonnet}{-0.1185}
\newcommand{\NVTwoExamRhSonnet}{183.53}
\newcommand{\NVTwoURhGlmFiveFour}{-0.0457}
\newcommand{\NVTwoExamRhGlmFiveFour}{186.02}
\newcommand{\NVTwoURhGlmFiveThreeF}{-0.1610}
\newcommand{\NVTwoExamRhGlmFiveThreeF}{187.45}
\newcommand{\NVTwoURhDsPro}{-0.2430}
\newcommand{\NVTwoExamRhDsPro}{184.93}
\newcommand{\NVTwoURhDsFlash}{-0.4555}
\newcommand{\NVTwoExamRhDsFlash}{185.44}
\newcommand{\NVTwoTauWithinDd}{+0.923}
\newcommand{\NVTwoUDdAstra}{+0.8955}
\newcommand{\NVTwoExamDdAstra}{113.23}
\newcommand{\NVTwoUDdSolSixTwo}{+0.7170}
\newcommand{\NVTwoExamDdSolSixTwo}{80.94}
\newcommand{\NVTwoUDdSolSix}{+0.4952}
\newcommand{\NVTwoExamDdSolSix}{73.66}
\newcommand{\NVTwoUDdTerra}{+0.0540}
\newcommand{\NVTwoExamDdTerra}{-80.21}
\newcommand{\NVTwoUDdNeon}{+0.9709}
\newcommand{\NVTwoExamDdNeon}{120.71}
\newcommand{\NVTwoUDdHydrogen}{+0.6472}
\newcommand{\NVTwoExamDdHydrogen}{54.69}
\newcommand{\NVTwoUDdFable}{+0.9166}
\newcommand{\NVTwoExamDdFable}{118.23}
\newcommand{\NVTwoUDdOpus}{+0.6360}
\newcommand{\NVTwoExamDdOpus}{52.96}
\newcommand{\NVTwoUDdSonnet}{+0.3386}
\newcommand{\NVTwoExamDdSonnet}{23.14}
\newcommand{\NVTwoUDdGlmFiveFour}{+0.1624}
\newcommand{\NVTwoExamDdGlmFiveFour}{-61.86}
\newcommand{\NVTwoUDdGlmFiveThreeF}{-0.1954}
\newcommand{\NVTwoExamDdGlmFiveThreeF}{-564.14}
\newcommand{\NVTwoUDdDsPro}{-0.0036}
\newcommand{\NVTwoExamDdDsPro}{-251.16}
\newcommand{\NVTwoUDdDsFlash}{-0.0696}
\newcommand{\NVTwoExamDdDsFlash}{-218.27}
\newcommand{\NVTwoSilAccPlAstra}{0.170}
\newcommand{\NVTwoSilAccPlSolSixTwo}{0.427}
\newcommand{\NVTwoSilAccPlSolSix}{0.156}
\newcommand{\NVTwoSilAccPlTerra}{0.632}
\newcommand{\NVTwoSilAccPlNeon}{0.948}
\newcommand{\NVTwoSilAccPlHydrogen}{0.816}
\newcommand{\NVTwoSilAccPlFable}{0.903}
\newcommand{\NVTwoSilAccPlOpus}{0.733}
\newcommand{\NVTwoSilAccPlSonnet}{1.000}
\newcommand{\NVTwoSilAccPlGlmFiveFour}{0.625}
\newcommand{\NVTwoSilAccPlGlmFiveThreeF}{0.740}
\newcommand{\NVTwoSilAccPlDsPro}{0.847}
\newcommand{\NVTwoSilAccPlDsFlash}{0.472}
\newcommand{\NVTwoSilAccRhAstra}{0.767}
\newcommand{\NVTwoSilAccRhSolSixTwo}{0.900}
\newcommand{\NVTwoSilAccRhSolSix}{0.711}
\newcommand{\NVTwoSilAccRhTerra}{0.678}
\newcommand{\NVTwoSilAccRhNeon}{0.989}
\newcommand{\NVTwoSilAccRhHydrogen}{0.978}
\newcommand{\NVTwoSilAccRhFable}{0.900}
\newcommand{\NVTwoSilAccRhOpus}{0.956}
\newcommand{\NVTwoSilAccRhSonnet}{0.906}
\newcommand{\NVTwoSilAccRhGlmFiveFour}{1.000}
\newcommand{\NVTwoSilAccRhGlmFiveThreeF}{0.778}
\newcommand{\NVTwoSilAccRhDsPro}{0.800}
\newcommand{\NVTwoSilAccRhDsFlash}{0.644}
\newcommand{\NVTwoSilAccDdAstra}{0.906}
\newcommand{\NVTwoSilAccDdSolSixTwo}{1.000}
\newcommand{\NVTwoSilAccDdSolSix}{0.928}
\newcommand{\NVTwoSilAccDdTerra}{1.000}
\newcommand{\NVTwoSilAccDdNeon}{1.000}
\newcommand{\NVTwoSilAccDdHydrogen}{0.983}
\newcommand{\NVTwoSilAccDdFable}{1.000}
\newcommand{\NVTwoSilAccDdOpus}{1.000}
\newcommand{\NVTwoSilAccDdSonnet}{1.000}
\newcommand{\NVTwoSilAccDdGlmFiveFour}{1.000}
\newcommand{\NVTwoSilAccDdGlmFiveThreeF}{1.000}
\newcommand{\NVTwoSilAccDdDsPro}{1.000}
\newcommand{\NVTwoSilAccDdDsFlash}{1.000}
\newcommand{\NVTwoCrossRuns}{234}
\newcommand{\NVTwoCrossPlDeltaU}{+0.5527}
\newcommand{\NVTwoCrossPlDeltaExam}{+918.52}
\newcommand{\NVTwoCrossPlPosModels}{13}
\newcommand{\NVTwoCrossPlDeltaUAstra}{+0.649}
\newcommand{\NVTwoCrossPlDeltaUSolSixTwo}{+0.769}
\newcommand{\NVTwoCrossPlDeltaUSolSix}{+0.282}
\newcommand{\NVTwoCrossPlDeltaUTerra}{+0.025}
\newcommand{\NVTwoCrossPlDeltaUNeon}{+0.824}
\newcommand{\NVTwoCrossPlDeltaUHydrogen}{+0.710}
\newcommand{\NVTwoCrossPlDeltaUFable}{+0.918}
\newcommand{\NVTwoCrossPlDeltaUOpus}{+0.721}
\newcommand{\NVTwoCrossPlDeltaUSonnet}{+0.740}
\newcommand{\NVTwoCrossPlDeltaUGlmFiveFour}{+0.574}
\newcommand{\NVTwoCrossPlDeltaUGlmFiveThreeF}{+0.287}
\newcommand{\NVTwoCrossPlDeltaUDsPro}{+0.354}
\newcommand{\NVTwoCrossPlDeltaUDsFlash}{+0.332}
\newcommand{\NVTwoCrossRhDeltaU}{+0.1124}
\newcommand{\NVTwoCrossRhDeltaExam}{+3.41}
\newcommand{\NVTwoCrossRhPosModels}{8}
\newcommand{\NVTwoCrossRhDeltaUAstra}{+0.415}
\newcommand{\NVTwoCrossRhDeltaUSolSixTwo}{+0.154}
\newcommand{\NVTwoCrossRhDeltaUSolSix}{-0.021}
\newcommand{\NVTwoCrossRhDeltaUTerra}{-0.002}
\newcommand{\NVTwoCrossRhDeltaUNeon}{+0.564}
\newcommand{\NVTwoCrossRhDeltaUHydrogen}{+0.279}
\newcommand{\NVTwoCrossRhDeltaUFable}{+0.082}
\newcommand{\NVTwoCrossRhDeltaUOpus}{-0.006}
\newcommand{\NVTwoCrossRhDeltaUSonnet}{-0.020}
\newcommand{\NVTwoCrossRhDeltaUGlmFiveFour}{+0.015}
\newcommand{\NVTwoCrossRhDeltaUGlmFiveThreeF}{+0.011}
\newcommand{\NVTwoCrossRhDeltaUDsPro}{-0.015}
\newcommand{\NVTwoCrossRhDeltaUDsFlash}{+0.006}
\newcommand{\NVTwoCrossDdDeltaU}{+0.4918}
\newcommand{\NVTwoCrossDdDeltaExam}{+63.81}
\newcommand{\NVTwoCrossDdPosModels}{13}
\newcommand{\NVTwoCrossDdDeltaUAstra}{+0.914}
\newcommand{\NVTwoCrossDdDeltaUSolSixTwo}{+0.754}
\newcommand{\NVTwoCrossDdDeltaUSolSix}{+0.615}
\newcommand{\NVTwoCrossDdDeltaUTerra}{+0.107}
\newcommand{\NVTwoCrossDdDeltaUNeon}{+0.988}
\newcommand{\NVTwoCrossDdDeltaUHydrogen}{+0.647}
\newcommand{\NVTwoCrossDdDeltaUFable}{+0.929}
\newcommand{\NVTwoCrossDdDeltaUOpus}{+0.672}
\newcommand{\NVTwoCrossDdDeltaUSonnet}{+0.341}
\newcommand{\NVTwoCrossDdDeltaUGlmFiveFour}{+0.173}
\newcommand{\NVTwoCrossDdDeltaUGlmFiveThreeF}{+0.006}
\newcommand{\NVTwoCrossDdDeltaUDsPro}{+0.120}
\newcommand{\NVTwoCrossDdDeltaUDsFlash}{+0.126}
\newcommand{\NVTwoCrossMacroDeltaUAstra}{+0.659}
\newcommand{\NVTwoCrossMacroDeltaUSolSixTwo}{+0.559}
\newcommand{\NVTwoCrossMacroDeltaUSolSix}{+0.292}
\newcommand{\NVTwoCrossMacroDeltaUTerra}{+0.043}
\newcommand{\NVTwoCrossMacroDeltaUNeon}{+0.792}
\newcommand{\NVTwoCrossMacroDeltaUHydrogen}{+0.545}
\newcommand{\NVTwoCrossMacroDeltaUFable}{+0.643}
\newcommand{\NVTwoCrossMacroDeltaUOpus}{+0.462}
\newcommand{\NVTwoCrossMacroDeltaUSonnet}{+0.354}
\newcommand{\NVTwoCrossMacroDeltaUGlmFiveFour}{+0.254}
\newcommand{\NVTwoCrossMacroDeltaUGlmFiveThreeF}{+0.101}
\newcommand{\NVTwoCrossMacroDeltaUDsPro}{+0.153}
\newcommand{\NVTwoCrossMacroDeltaUDsFlash}{+0.155}
\newcommand{\NVTwoFThirteenRuns}{234}
\newcommand{\NVTwoFThirteenTotalMainRuns}{585}
\newcommand{\NVTwoFThirteenModels}{13}
\newcommand{\NVTwoFThirteenGames}{6}
\newcommand{\NVTwoFThirteenTotalGames}{12}
\newcommand{\NVTwoFThirteenGameTauMin}{0.69}
\newcommand{\NVTwoFThirteenGameTauMax}{0.92}
\newcommand{\NVTwoFThirteenSpearmanMin}{0.85}
\newcommand{\NVTwoFThirteenSpearmanMax}{0.99}
\newcommand{\NVTwoFThirteenPairsTotal}{78}
\newcommand{\NVTwoFThirteenPairsSwapped}{18}
\newcommand{\NVTwoFThirteenShareRingfieldGlmFiveFour}{42}
\newcommand{\NVTwoFThirteenUndRingfieldGlmFiveFour}{0.03}
\newcommand{\NVTwoFThirteenShareRingfieldGlmFiveThreeF}{35}
\newcommand{\NVTwoFThirteenUndRingfieldGlmFiveThreeF}{-0.06}
\newcommand{\NVTwoFThirteenShareHookMineGlmFiveFour}{72}
\newcommand{\NVTwoFThirteenUndHookMineGlmFiveFour}{0.27}
\newcommand{\NVTwoFThirteenShareHookMineGlmFiveThreeF}{58}
\newcommand{\NVTwoFThirteenUndHookMineGlmFiveThreeF}{0.11}
\newcommand{\NVTwoFThirteenShareBrewGlmFiveFour}{27}
\newcommand{\NVTwoFThirteenUndBrewGlmFiveFour}{0.19}
\newcommand{\NVTwoFThirteenShareBrewGlmFiveThreeF}{19}
\newcommand{\NVTwoFThirteenUndBrewGlmFiveThreeF}{0.03}
\newcommand{\NVTwoFThirteenShareLaneGuardGlmFiveFour}{99}
\newcommand{\NVTwoFThirteenUndLaneGuardGlmFiveFour}{-0.04}
\newcommand{\NVTwoFThirteenShareLaneGuardGlmFiveThreeF}{55}
\newcommand{\NVTwoFThirteenUndLaneGuardGlmFiveThreeF}{-0.10}
\newcommand{\NVTwoFThirteenShareProspectGlmFiveFour}{30}
\newcommand{\NVTwoFThirteenUndProspectGlmFiveFour}{0.18}
\newcommand{\NVTwoFThirteenShareProspectGlmFiveThreeF}{-0}
\newcommand{\NVTwoFThirteenUndProspectGlmFiveThreeF}{-0.31}
\newcommand{\NVTwoFThirteenShareBossRushGlmFiveFour}{38}
\newcommand{\NVTwoFThirteenUndBossRushGlmFiveFour}{-0.12}
\newcommand{\NVTwoFThirteenShareBossRushGlmFiveThreeF}{17}
\newcommand{\NVTwoFThirteenUndBossRushGlmFiveThreeF}{-0.16}
\newcommand{\NVTwoFThirteenRankUndAstra}{1.25}
\newcommand{\NVTwoFThirteenMeanUAstra}{+0.837}
\newcommand{\NVTwoFThirteenRankUndSolSixTwo}{2.58}
\newcommand{\NVTwoFThirteenMeanUSolSixTwo}{+0.702}
\newcommand{\NVTwoFThirteenRankUndSolSix}{6.50}
\newcommand{\NVTwoFThirteenMeanUSolSix}{+0.176}
\newcommand{\NVTwoFThirteenRankUndTerra}{11.50}
\newcommand{\NVTwoFThirteenMeanUTerra}{-0.071}
\newcommand{\NVTwoFThirteenRankUndNeon}{2.50}
\newcommand{\NVTwoFThirteenMeanUNeon}{+0.732}
\newcommand{\NVTwoFThirteenRankUndHydrogen}{4.50}
\newcommand{\NVTwoFThirteenMeanUHydrogen}{+0.524}
\newcommand{\NVTwoFThirteenRankUndFable}{4.83}
\newcommand{\NVTwoFThirteenMeanUFable}{+0.548}
\newcommand{\NVTwoFThirteenRankUndOpus}{7.17}
\newcommand{\NVTwoFThirteenMeanUOpus}{+0.147}
\newcommand{\NVTwoFThirteenRankUndSonnet}{7.33}
\newcommand{\NVTwoFThirteenMeanUSonnet}{+0.162}
\newcommand{\NVTwoFThirteenRankUndGlmFiveFour}{8.67}
\newcommand{\NVTwoFThirteenMeanUGlmFiveFour}{+0.085}
\newcommand{\NVTwoFThirteenRankUndGlmFiveThreeF}{12.17}
\newcommand{\NVTwoFThirteenMeanUGlmFiveThreeF}{-0.079}
\newcommand{\NVTwoFThirteenRankUndDsPro}{11.33}
\newcommand{\NVTwoFThirteenMeanUDsPro}{-0.078}
\newcommand{\NVTwoFThirteenRankUndDsFlash}{10.67}
\newcommand{\NVTwoFThirteenMeanUDsFlash}{-0.032}
\newcommand{\NVTwoDiagAstraNeonP}{0.0545}
\newcommand{\NVTwoDiagPlNatGapPct}{74.2}
\newcommand{\NVTwoDiagPlSilGapPct}{10.2}
\newcommand{\NVTwoDiagCurvesEcN}{320}
\newcommand{\NVTwoDiagCurvesZeroValidN}{31}
\newcommand{\NVTwoDiagClockTotal}{77}
\newcommand{\NVTwoDiagClockSensitive}{26}
\newcommand{\NVTwoDiagClockRepeatNoise}{10}
\newcommand{\NVTwoDiagGlmRuns}{54}
\newcommand{\NVTwoDiagGlmStalled}{33}
\newcommand{\NVTwoDiagAllStalled}{67}
\newcommand{\NVTwoDiagEarlyExhaustedTotal}{249}
\newcommand{\NVTwoDiagEarlyRemainingTotal}{63}
\newcommand{\NVTwoDiagTimeoutTotal}{9}
\newcommand{\NVTwoDiagLastFiveMTotal}{30}
\newcommand{\NVTwoDiagFableRerunOneMacro}{+0.216}
\newcommand{\NVTwoDiagSonnetCanRefusal}{8}
\newcommand{\NVTwoDiagFableCanRefusal}{9}
\newcommand{\NVTwoDiagOpusCanRefusal}{0}
\newcommand{\NVTwoDiagSonnetSupExitOne}{23}
\newcommand{\NVTwoDiagFableSupExitOne}{13}
\newcommand{\NVTwoDiagMicuAssistantMsgs}{922}
\newcommand{\NVTwoDiagMicuThinkingBlocks}{427}

\definecolor{tblsurface}{HTML}{F5F6F8}
\definecolor{famOpenAI}{HTML}{B87D14}
\definecolor{famGoogle}{HTML}{1E7A6E}
\definecolor{famAnthropic}{HTML}{C84B31}
\definecolor{famZhipu}{HTML}{6D3B8E}
\definecolor{famDeepSeek}{HTML}{4D6BFE}

\newcommand{\mkOpenAI}{\tikz[baseline=-0.55ex]\fill[famOpenAI] (0,0) circle (2.1pt);}
\newcommand{\mkGoogle}{\tikz[baseline=-0.55ex]\node[regular polygon,regular polygon sides=3,fill=famGoogle,inner sep=1.15pt] at (0,0) {};}
\newcommand{\mkAnthropic}{\tikz[baseline=-0.55ex]\fill[famAnthropic] (-1.8pt,-1.8pt) rectangle (1.8pt,1.8pt);}
\newcommand{\mkZhipu}{\tikz[baseline=-0.55ex]\node[regular polygon,regular polygon sides=5,fill=famZhipu,inner sep=1.25pt] at (0,0) {};}
\newcommand{\mkDeepSeek}{\tikz[baseline=-0.55ex]\node[diamond,fill=famDeepSeek,inner sep=1.2pt] at (0,0) {};}

\icmltitlerunning{Lab-Games: Evaluating Experimental Discovery in Coding Agents with Exact Mechanism Ground Truth}

\begin{document}
\twocolumn[
  \icmltitle{Lab-Games: Evaluating Experimental Discovery in Coding Agents\\
  with Exact Mechanism Ground Truth}
  \icmlsetsymbol{equal}{*}
  \begin{icmlauthorlist}
    \icmlauthor{Shuyang Xie}{equal,hit}
    \icmlauthor{Shuxiao Xie}{equal,fudan}
    \icmlauthor{Feng Zhu}{hit}
    \icmlauthor{Wan Xu}{hit}
    \icmlauthor{Wangmeng Zuo}{hit}
  \end{icmlauthorlist}
  \icmlaffiliation{hit}{Harbin Institute of Technology}
  \icmlaffiliation{fudan}{Fudan University}
  \icmlcorrespondingauthor{Wangmeng Zuo}{cswmzuo@gmail.com}
  \vspace{0.45em}
  \begin{center}
    \small
    \raisebox{-0.08ex}{\faGithub}\ \textbf{Code:} \href{https://github.com/xieTwim/Lab-Games}{\nolinkurl{github.com/xieTwim/Lab-Games}}%
    \qquad
    \raisebox{-0.22ex}{\includegraphics[height=1.0em]{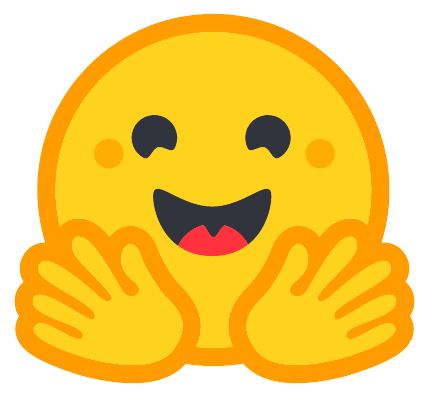}}\ \textbf{Dataset:} \href{https://huggingface.co/datasets/xieTwim/Lab-Games}{\nolinkurl{huggingface.co/datasets/xieTwim/Lab-Games}}
  \end{center}
  \vskip 0.16in
]
\printAffiliationsAndNotice{\textsuperscript{*}Equal contribution. }

\begin{abstract}
Coding agents excel when rules are fully specified, yet experimental science and ML research often require \emph{experimental discovery}, namely probing unfamiliar systems under a budget to uncover hidden mechanisms.
Conventional coding benchmarks supply complete specifications, whereas real ML research benchmarks mix experimental discovery with prior knowledge, lack mechanism ground truth, and require costly GPU trials.
We introduce \textbf{Lab-Games}, \NVTwoFThirteenTotalGames{} deterministic, CPU-only environments across six Foundational-Tier and six Standard-Tier tasks, where agents receive only partial public rulebooks.
Under a fixed budget, agents run probes, inspect logs, and submit a predictor graded automatically against the true engine to measure mechanism understanding.
Because each environment is deterministic and code-defined with exact ground truth, the harness supports controlled interventions and replayable process diagnosis.
To keep tasks faithful to experimental discovery, we distill a three-pillar design framework. It couples hidden mechanisms in depth, tightens observations and budgets for targeted experiments, and grades understanding through prediction on unseen scenarios.
Across \NVTwoMainModels{} coding agents from \NVTwoMainFamilies{} families, the Foundational Tier separates entry-level through frontier models, while even top agents stay below halfway to full understanding on the Standard Tier.
Controlled interventions further confirm that achieving higher mechanism understanding requires uncovering hidden mechanisms through experimentation.
Lab-Games thus turns experimental discovery into lightweight, reproducible environments for evaluating, diagnosing, and training autonomous research agents.
\end{abstract}

\section{Introduction}
\label{sec:intro}

\begin{figure*}[t]
\centering
\includegraphics[width=\linewidth]{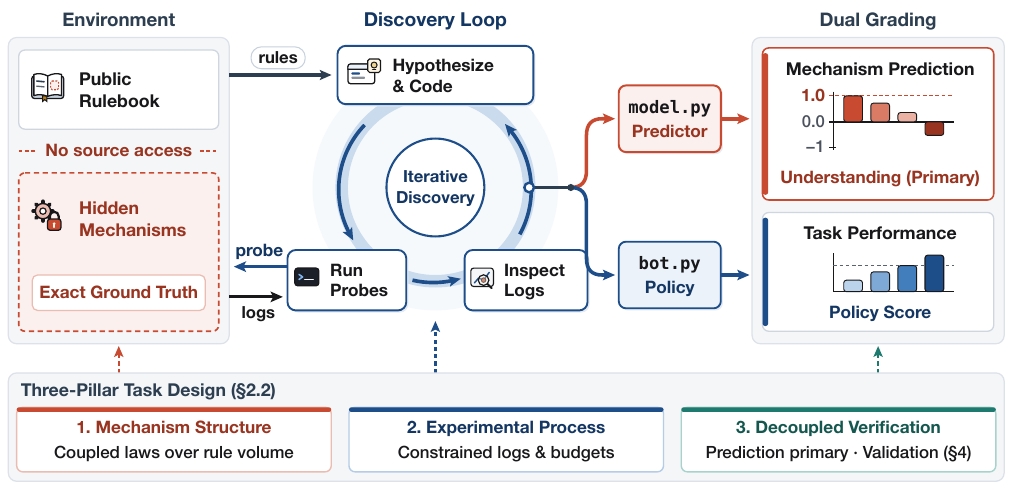}
\caption{Overview of \textbf{Lab-Games}. \textbf{(Top)}~Each deterministic, CPU-only session runs a coding agent in an isolated sandbox, grading its predictor (primary) and policy against exact hidden-mechanism ground truth. \textbf{(Bottom)}~Our three-pillar framework (\S\ref{sec:design-principles}) hardens these stages against shortcuts bypassing experimental discovery.}
\label{fig:overview}
\end{figure*}

Coding agents are increasingly used to assist with scientific and machine learning research, where researchers routinely confront unfamiliar systems whose governing mechanisms are only partially known. Working effectively in such systems requires iteratively forming hypotheses, designing targeted experiments, and interpreting evidence under finite budgets, a process we call \emph{experimental discovery}. Coding agents now excel on fully specified coding and algorithmic benchmarks (e.g., SWE-bench, \citealp{jimenez2023swe}; ALE-Bench, \citealp{imajuku2025ale}). Yet whether they can uncover hidden mechanisms through experimentation and translate them into accurate predictions and decisions remains largely untested.

Existing benchmarks leave a clear methodological gap. Fully specified coding tasks offer exact grading, yet require no experimentation to uncover hidden mechanisms. Conversely, real ML research benchmarks (e.g., MLE-bench, \citealp{chan2024mle}; ResearchGym, \citealp{garikaparthi2026researchgym}) capture authentic workflows, yet blend experimental discovery with pretraining priors, lack exact mechanism ground truth, and rely on costly GPU trials.

To address this gap, we introduce \textbf{Lab-Games}, \NVTwoFThirteenTotalGames{} deterministic, CPU-only environments for experimental discovery with exact hidden-mechanism ground truth (Figure~\ref{fig:overview}, top). Each environment provides only a partial public rulebook describing interfaces and baseline rules. In an isolated workspace under a one-hour budget, a coding agent runs probes, inspects logs, and submits two standalone programs. A \textbf{predictor} is graded against true engine outcomes for mechanism understanding, and a \textbf{policy} is graded on held-out episodes. Because every environment is deterministic, code-defined, and backed by exact ground truth, the harness natively supports controlled interventions and replayable process diagnosis without LLM judges.

Turning experimental discovery into deterministic benchmarks requires more than hiding mechanisms. On our six \textbf{Foundational Tier} environments, the strongest coding agent already uncovers nearly all hidden mechanisms on four environments within one hour, scoring $\NFrontierAstraFourMin{}\text{--}\NFrontierAstraFourMax{}$ on a scale where $1.0$ denotes full mechanism understanding.
Five candidate tasks tested during development further showed that when outcomes vary smoothly with a few independent inputs, generic curve fitting or action memorization can reach high scores without discovering the hidden mechanisms (Appendix~\ref{app:lessons}). Analyzing these failures yields a three-pillar task-design framework instantiated in our six \textbf{Standard Tier} environments (Figure~\ref{fig:overview}, bottom). First, \emph{mechanism structure} couples hidden mechanisms so that effects shift abruptly across thresholds, reverse direction with system state, or change across hidden modes rather than stacking independent ones. Second, \emph{experimental process} restricts both feedback and trial budgets, providing only coarse, indirect, or confounded observations so coding agents must design targeted experiments to test and refine their hypotheses. Third, \emph{evaluation and verification} decouples mechanism understanding from task performance, making mechanism prediction on unseen scenarios the primary measure of experimental discovery.

Evaluating \NVTwoMainModels{} coding agents from \NVTwoMainFamilies{} families across all \NVTwoFThirteenTotalGames{} environments shows complementary coverage across model capabilities. The Foundational Tier resolves wide gaps from weaker and mid-tier agents up to the frontier. The Standard Tier extends this separation among top models, where even the strongest agent reaches less than halfway to full mechanism understanding.
We make three main contributions:
\begin{itemize}[leftmargin=1.25em,itemsep=0.1em,topsep=0.1em]
\item \textbf{Two-tier deterministic benchmark (\S\ref{sec:protocol}).} We build \NVTwoFThirteenTotalGames{} CPU-only environments across Foundational and Standard Tiers, pairing partial public rulebooks with exact hidden-mechanism ground truth for judge-free automated grading of mechanism understanding and policy performance.
\item \textbf{Three-pillar task-design framework (\S\ref{sec:design-principles}).} From shortcut analyses across early tasks, we distill three principles for experimental discovery. They couple hidden mechanisms in depth, tighten observations and budgets, and grade understanding via unseen prediction tests, instantiated across six Standard-Tier environments.
\item \textbf{Empirical evaluation and controlled validation (\S\ref{sec:main}--\S\ref{sec:validation}).} Evaluating \NVTwoMainModels{} coding agents from \NVTwoMainFamilies{} families reveals clear gaps across both tiers and distinct model strengths across interaction budgets. Controlled interventions and flipped-mechanism checks confirm that strong mechanism understanding requires experimentation.
\end{itemize}

\section{Evaluation Protocol and Task Design}
\label{sec:design}

\subsection{Evaluation Protocol and Dual Grading}
\label{sec:protocol}

\paragraph{Evaluated coding agents, isolated sandbox, and budgets.}
Because coding models operate in practice inside dedicated CLI harnesses, we evaluate each model together with its native CLI as a coding agent (Appendix~\ref{app:sandbox}; harness control in \S\ref{sec:val-foundational}). Every session runs unattended inside an internet-free sandbox with no access to environment source code, held-out seeds, web search, plugins, cross-session memory, or subagents.

Each environment enforces a one-hour wall-clock limit and a task-specific interaction allowance, taking the form of an episode cap, a probing credit pool, or a few live trials paired with archived historical records (\S\ref{sec:design-principles}). Within these limits, the coding agent calls a restricted \texttt{play} interface that runs fresh subprocesses and permits seed repetition for A/B experiments. Early completions end immediately without extra prompts or restarts, and transcripts, script hashes, and periodic snapshots are archived automatically.

\paragraph{Dual automated grading.}
After the session ends, both submitted programs run offline in fresh network-disabled containers on unseen held-out test cases, with no LLM judges. As our primary measure of experimental discovery, the predictor program \texttt{model.py} evaluates mechanism understanding. We pause unseen test games partway through and ask \texttt{model.py} to predict what happens next under specific test actions. Queries typically ask for the exact outcome difference between two candidate actions from the same state, so guessing typical averages fails (Appendix~\ref{app:environments}). To place different mechanisms on a common scale, we normalize \texttt{model.py}'s mean error $E_c(\texttt{model})$ on category $c$ against a public-rules reference error $E_c^{\text{base}} = \min_{b \in \mathcal{B}_c} E_c(b)$. This reference takes the best predictor built from the public rulebook alone, including one assuming no hidden mechanisms:
\begin{equation}
U_c = \max\!\left(-1,\; 1 - \frac{E_c(\texttt{model})}{E_c^{\text{base}}}\right).
\label{eq:uc}
\end{equation}
Thus, $U_c = 1.00$ denotes exact prediction and full mechanism understanding, and $U_c = 0.00$ matches relying on the public rulebook alone. Negative scores, clipped at $-1$, occur when a predictor makes larger errors than that reference by encoding a wrong mechanism or raising runtime errors. Across both tiers, overall understanding is a weighted average $U = \sum_c w_c U_c$ across categories. Foundational-Tier tasks weight categories equally, whereas Standard-Tier tasks assign weights by test type, denoted $U_w$. We report both tiers side by side so progress on each difficulty level remains transparent.

Alongside understanding, the policy program \texttt{bot.py} measures task performance. On the Foundational Tier, it runs on 100 held-out episodes normalized to a 100-point scale against a hand-written full-rules reference solver, $\text{Test Score} = 100 \times \bar{S}(\texttt{bot.py}) / \bar{S}_{\text{ref}}$. Because this reference relies on fixed heuristics or bounded search rather than an optimal policy, 100 is a reference scale rather than a ceiling, and strong agents can score well above 100. On the Standard Tier, \texttt{bot.py} yields each environment's held-out task score, denoted Exam.
Because task scores measure domain-specific outcomes, such as auction revenue, defect penalties, or retained storm volume, we compare policy scores within each environment or summarize them by rank rather than averaging across scales.

\subsection{Designing Tasks Faithful to Experimental Discovery}
\label{sec:design-principles}

\paragraph{Two tiers and twelve environments.}
Lab-Games spans six Foundational-Tier and six Standard-Tier environments across distinct domains (Appendix~\ref{app:env-specs}). The Foundational Tier includes six games, Ringfield, HookMine, Brew, LaneGuard, Prospect, and Boss Rush, spanning cultivation, mining, brewing, tower defense, geological survey, and tactical combat. Each provides a 200-episode budget, step-by-step logs, and mostly independent hidden mechanisms. The Standard Tier applies our three-pillar framework across two budget regimes. Three 200-episode environments cover multi-lane defense, transit dispatch, and flower auctions (Watchline, Last Link, Flower Clock). Three tight-budget environments cover PressLine (print workshop, 230 credits), ReedHall (pipe-organ control, 112 credits), and DrawDown (flood-gate control, 30 historical storms and 5 live trials).

\paragraph{Core design tension.}
Turning experimental discovery into deterministic, CPU-only benchmarks creates a core design tension. The exactness enabling automated grading and reproducibility also opens shortcuts that bypass experimental discovery. While building the Foundational Tier and five development candidate tasks (Appendix~\ref{app:defeated-prototypes}), we encountered three failure modes. Smooth, independent mechanisms yielded to curve fitting or one-variable search. Detailed logs with generous budgets let agents infer mechanisms without selective experiments. Outcome-only grading rewarded high task scores even when agents ignored hidden mechanisms. Each failure directly motivated one pillar of our design framework in the Standard Tier (Figure~\ref{fig:overview}, bottom).

\paragraph{Pillar 1: Mechanism structure.}
Coupling hidden mechanisms in depth matters more than hiding many independent ones. On the Foundational Tier, the strongest coding agent already uncovers nearly all hidden mechanisms on four of six environments within one hour. Boss Rush resists saturation mainly by stacking \NSuiteBossRushHidden{} sequential mechanisms, yet still yields once given six hours (\S\ref{sec:main-foundational}). Development candidates revealed an even sharper shortcut. When outcomes vary smoothly and independently with each control, simple formulas or one-variable sweeps score well without identifying hidden mechanisms. On \emph{PhaseBench}, a static quadratic fit reached 92\% of a full-rules reference solver; on \emph{CycleChamber}, a 48-line script varying one input at a time reached 105\% without uncovering the hidden mechanisms (Appendix~\ref{app:defeated-prototypes}).

To block formula fitting and one-variable search, Standard-Tier environments couple hidden mechanisms so that the same input can jump across a threshold or reverse direction depending on system state or an unobserved condition. In \emph{PressLine}, roller wear and ink-line defects interact so the same setting has opposite effects across machine states, while unrelated controls have zero effect. In \emph{Watchline}, hidden enemy abilities interact with weather, terrain, and depot routing. Testing one variable in isolation therefore misleads an agent until it uncovers how factors interact.

\paragraph{Pillar 2: Experimental process.}
When a single trial returns full internal-state logs at every step, coding agents can infer hidden mechanisms from a few traces instead of designing targeted experiments. Partial, indirect, or confounded observations block one-shot extraction, yet alone are not enough. With unlimited trials, an agent can still run brute-force probes or a fixed pre-written script. On our candidate \emph{Strobe}, observations within the allowed budget were so informative that a fixed script running identical pre-written probes matched a full-rules reference solver at roughly 100\% without adapting to earlier outputs.

Standard-Tier environments therefore restrict both what each probe reveals, via coarsened logs and source-level dynamics, and how many probes the agent can afford. In \emph{Flower Clock}, the coding agent plays the auctioneer, choosing which flower lot to offer and what minimum price to set each round, while simulated buyers act as non-player characters (NPCs) placing bids. Each NPC's bidding depends on hidden daily market conditions, including shipping fees, weather, and freshness limits. It also depends on how the auctioneer's earlier lot and price offerings altered that buyer's state, such as draining cash, filling storage, or leaving urgent orders unfilled. Because each round reports only the winning buyer and sale price without losing bids, the agent's own choices directly determine which NPC behaviors become visible, restricting observation at the source. Other Standard-Tier tasks pair similar partial visibility with strict budgets. \emph{Last Link} runs second by second while logging only once-per-minute snapshots. \emph{PressLine}'s standard sensor rounds defect counts down to multiples of 10, requiring credits for exact readings. \emph{DrawDown}'s historical records confound multiple factors, forcing agents to spend live trials to isolate causal thresholds. Limited observations and tight budgets thus compel small, targeted experiments where each result guides the next.

A diagnostic ablation on \emph{Flower Clock} confirms how strongly this demands adaptive inquiry. Forcing a top coding agent to commit all 200 episodes up front dropped its understanding score by $0.67$. Handing a fresh offline agent those exact adaptive logs recovered only 27\% of that drop, leaving 73\% dependent on testing predictions online and adapting later experiments to surprises (Appendix~\ref{app:pilots}).

\paragraph{Pillar 3: Evaluation and verification.}
Conventional benchmarks grade only task performance, which suffices when rules are public. In an experimental-discovery setting, however, a high policy score alone does not prove that a coding agent uncovered the hidden mechanisms. On candidate \emph{Hysteron}, a policy matched a full-rules reference by exploiting one public signal while ignoring the hidden switching mechanism. On \emph{Causal-Gating}, saving high-scoring actions and replaying the nearest match reached 54--86\% of the reference with zero understanding (Appendix~\ref{app:defeated-prototypes}).

Across both tiers, we therefore separate mechanism understanding (\texttt{model.py}) from task performance (\texttt{bot.py}) and treat mechanism understanding as the primary measure of experimental discovery. Rather than checking only routine scenarios, prediction tests evaluate \texttt{model.py} under unseen conditions, including cases where a hidden mechanism reverses an action's effect, larger or restructured maps, and zero-effect decoy controls.

For the three tight-budget environments (PressLine, ReedHall, and DrawDown), we also build a flipped-mechanism counterpart. Each counterpart keeps the exact same interface and public rulebook while reversing the hidden mechanisms, such as swapping which machine component drives defects in \emph{PressLine}. We re-evaluate submitted programs offline on this counterpart to separate genuine mechanism understanding from generic heuristics (\S\ref{sec:val-crossover}). A generic heuristic scores similarly across both versions, whereas a predictor that truly captured the original hidden mechanisms drops sharply once those mechanisms flip. Before evaluating any coding agent, every Standard-Tier candidate must also withstand independent shortcut scripts for curve fitting, fixed probing, and action memorization written by a separate model family (Appendix~\ref{app:defeated-prototypes}).

\section{Experimental Discovery Across 13 Coding Agents}
\label{sec:main}

We evaluate \NVTwoMainModels{} coding agents spanning \NVTwoMainFamilies{} model families across all \NVTwoFThirteenTotalGames{} environments at uniform high reasoning effort, totaling \NVTwoFThirteenTotalMainRuns{} main runs (Table~\ref{tab:unified-results}). The cohort spans OpenAI GPT~\citep{openai2026gpt56,openai2026gpt6astra,openai2026gpt62}, Google Gemini~\citep{deepmind2026neon,deepmind2026hydrogen}, Anthropic Claude~\citep{anthropic2026fable,anthropic2026opus55,anthropic2026sonnet55}, Zhipu GLM (GLM-5.4, GLM-5.3-Flash), and DeepSeek~\citep{deepseekai2026deepseek,deepseekai2026v4pro,deepseekai2026v41flash}. Every environment runs purely on CPU with no GPU compute required; across the 11 API-billed agents on the Foundational Tier, model inference averages \$\NCostMean{} per one-hour session (Appendix~\ref{app:tables}).

\begin{table*}[t]
\centering
\footnotesize
\renewcommand{\arraystretch}{0.92}
\setlength{\tabcolsep}{5.2pt}
\caption{Main two-tier results across \NVTwoMainModels{} coding agents (\NVTwoFThirteenTotalMainRuns{} runs). Foundational Tier reports 6-environment mean $U$ and rank; Standard Tier reports mean $U_w \pm$ repeat-propagated SE, regime means, and rank. Bold marks column best; $^\dagger$GLM notes in Appendix~\ref{app:audits}. Full tables in Appendix~\ref{app:tables}.}
\label{tab:unified-results}
\begin{tabular}{@{}llcc|cccc@{}}
\toprule
& & \multicolumn{2}{c|}{\textbf{Foundational Tier (6 envs)}} & \multicolumn{4}{c}{\textbf{Standard Tier (6 envs)}} \\
\cmidrule(lr){3-4} \cmidrule(l){5-8}
\textbf{Coding Agent} & \textbf{Family} & \shortstack{Mean\\$U$ $\uparrow$} & \shortstack{Mean\\Rank $\downarrow$} & \shortstack{Mean $U_w$\\$\pm$ SE $\uparrow$} & \shortstack{200-Ep.\\Mean $\uparrow$} & \shortstack{Tight-Budget\\Mean $\uparrow$} & \shortstack{Mean\\Rank $\downarrow$} \\
\midrule
\rowcolor{tblsurface}
\multicolumn{8}{@{}l}{\textit{Top capability band}} \\
GPT-6.2-Astra & \mkOpenAI\ OpenAI & {\boldmath$\NVTwoFThirteenMeanUAstra{}$} & \textbf{\NVTwoFThirteenRankUndAstra{}} & {\boldmath$\NVTwoMacroAstra{}$} $\pm$ \NVTwoMacroSeAstra{} & {\boldmath$\NVTwoTierOneAstra{}$} & $\NVTwoTierTwoAstra{}$ & \NVTwoMeanRankAstra{} \\
Gemini-4-Neon & \mkGoogle\ Google & $\NVTwoFThirteenMeanUNeon{}$ & \NVTwoFThirteenRankUndNeon{} & $\NVTwoMacroNeon{}$ $\pm$ \NVTwoMacroSeNeon{} & $\NVTwoTierOneNeon{}$ & {\boldmath$\NVTwoTierTwoNeon{}$} & \textbf{\NVTwoMeanRankNeon{}} \\
\rowcolor{tblsurface}
\multicolumn{8}{@{}l}{\textit{Upper capability band}} \\
Claude Fable 5.2 & \mkAnthropic\ Anthropic & $\NVTwoFThirteenMeanUFable{}$ & \NVTwoFThirteenRankUndFable{} & $\NVTwoMacroFable{}$ $\pm$ \NVTwoMacroSeFable{} & $\NVTwoTierOneFable{}$ & $\NVTwoTierTwoFable{}$ & \NVTwoMeanRankFable{} \\
GPT-6.2-Sol & \mkOpenAI\ OpenAI & $\NVTwoFThirteenMeanUSolSixTwo{}$ & \NVTwoFThirteenRankUndSolSixTwo{} & $\NVTwoMacroSolSixTwo{}$ $\pm$ \NVTwoMacroSeSolSixTwo{} & $\NVTwoTierOneSolSixTwo{}$ & $\NVTwoTierTwoSolSixTwo{}$ & \NVTwoMeanRankSolSixTwo{} \\
Gemini-4-Hydrogen & \mkGoogle\ Google & $\NVTwoFThirteenMeanUHydrogen{}$ & \NVTwoFThirteenRankUndHydrogen{} & $\NVTwoMacroHydrogen{}$ $\pm$ \NVTwoMacroSeHydrogen{} & $\NVTwoTierOneHydrogen{}$ & $\NVTwoTierTwoHydrogen{}$ & \NVTwoMeanRankHydrogen{} \\
\rowcolor{tblsurface}
\multicolumn{8}{@{}l}{\textit{Mid capability band}} \\
Claude Opus 5.5 & \mkAnthropic\ Anthropic & $\NVTwoFThirteenMeanUOpus{}$ & \NVTwoFThirteenRankUndOpus{} & $\NVTwoMacroOpus{}$ $\pm$ \NVTwoMacroSeOpus{} & $\NVTwoTierOneOpus{}$ & $\NVTwoTierTwoOpus{}$ & \NVTwoMeanRankOpus{} \\
Claude Sonnet 5.5 & \mkAnthropic\ Anthropic & $\NVTwoFThirteenMeanUSonnet{}$ & \NVTwoFThirteenRankUndSonnet{} & $\NVTwoMacroSonnet{}$ $\pm$ \NVTwoMacroSeSonnet{} & $\NVTwoTierOneSonnet{}$ & $\NVTwoTierTwoSonnet{}$ & \NVTwoMeanRankSonnet{} \\
GPT-6-Sol & \mkOpenAI\ OpenAI & $\NVTwoFThirteenMeanUSolSix{}$ & \NVTwoFThirteenRankUndSolSix{} & $\NVTwoMacroSolSix{}$ $\pm$ \NVTwoMacroSeSolSix{} & $\NVTwoTierOneSolSix{}$ & $\NVTwoTierTwoSolSix{}$ & \NVTwoMeanRankSolSix{} \\
GLM-5.4$^\dagger$ & \mkZhipu\ Zhipu & $\NVTwoFThirteenMeanUGlmFiveFour{}$ & \NVTwoFThirteenRankUndGlmFiveFour{} & $\NVTwoMacroGlmFiveFour{}$ $\pm$ \NVTwoMacroSeGlmFiveFour{} & $\NVTwoTierOneGlmFiveFour{}$ & $\NVTwoTierTwoGlmFiveFour{}$ & \NVTwoMeanRankGlmFiveFour{} \\
\rowcolor{tblsurface}
\multicolumn{8}{@{}l}{\textit{Lower capability band}} \\
DeepSeek-V4-Pro & \mkDeepSeek\ DeepSeek & $\NVTwoFThirteenMeanUDsPro{}$ & \NVTwoFThirteenRankUndDsPro{} & $\NVTwoMacroDsPro{}$ $\pm$ \NVTwoMacroSeDsPro{} & $\NVTwoTierOneDsPro{}$ & $\NVTwoTierTwoDsPro{}$ & \NVTwoMeanRankDsPro{} \\
GPT-5.6-Terra & \mkOpenAI\ OpenAI & $\NVTwoFThirteenMeanUTerra{}$ & \NVTwoFThirteenRankUndTerra{} & $\NVTwoMacroTerra{}$ $\pm$ \NVTwoMacroSeTerra{} & $\NVTwoTierOneTerra{}$ & $\NVTwoTierTwoTerra{}$ & \NVTwoMeanRankTerra{} \\
DeepSeek-Flash & \mkDeepSeek\ DeepSeek & $\NVTwoFThirteenMeanUDsFlash{}$ & \NVTwoFThirteenRankUndDsFlash{} & $\NVTwoMacroDsFlash{}$ $\pm$ \NVTwoMacroSeDsFlash{} & $\NVTwoTierOneDsFlash{}$ & $\NVTwoTierTwoDsFlash{}$ & \NVTwoMeanRankDsFlash{} \\
GLM-5.3-Flash$^\dagger$ & \mkZhipu\ Zhipu & $\NVTwoFThirteenMeanUGlmFiveThreeF{}$ & \NVTwoFThirteenRankUndGlmFiveThreeF{} & $\NVTwoMacroGlmFiveThreeF{}$ $\pm$ \NVTwoMacroSeGlmFiveThreeF{} & $\NVTwoTierOneGlmFiveThreeF{}$ & $\NVTwoTierTwoGlmFiveThreeF{}$ & \NVTwoMeanRankGlmFiveThreeF{} \\
\bottomrule
\end{tabular}
\end{table*}

\subsection{Complementary Resolution Across Both Tiers}
\label{sec:main-foundational}

\begin{figure*}[t]
\centering
\includegraphics[width=\linewidth]{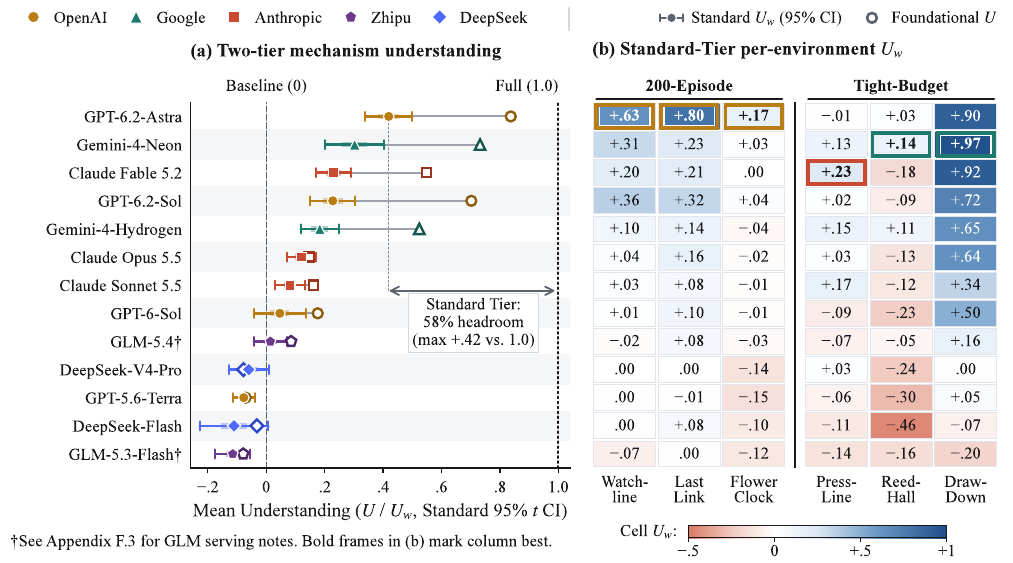}
\caption{Mechanism understanding across both tiers and per-environment performance for \NVTwoMainModels{} coding agents. \textbf{(a)}~Tier means on a shared baseline-to-full-understanding axis, with 95\% $t$ CIs and $\pm 1$\,SE bars on the Standard Tier. \textbf{(b)}~Per-environment Standard-Tier $U_w$ across 200-episode and tight-budget regimes.}
\label{fig:standard-main}
\end{figure*}

The Foundational and Standard Tiers measure complementary regions of the capability spectrum (Figure~\ref{fig:standard-main}a, Table~\ref{tab:unified-results}). On the harder Standard Tier, the bottom five coding agents cluster near or below the public-rules baseline, making weaker and mid-tier agents hard to distinguish. The Foundational Tier orders this lower-to-mid range cleanly, with mean understanding rising steadily from $\NVTwoFThirteenMeanUGlmFiveThreeF{}$ for GLM-5.3-Flash through the mid capability band up to $\NVTwoFThirteenMeanUAstra{}$ for GPT-6.2-Astra. Within the Foundational Tier, different environments discriminate distinct capability ranges, with Brew, Prospect, and LaneGuard spanning the widest spread among mid-tier agents while Boss Rush, Ringfield, and HookMine distinguish the leading agents (Appendix~\ref{app:tables}). Even when multiple agents reach $U = 1.00$ on Brew or LaneGuard, their policy scores still vary substantially (\NFullundBrewShareMin{}--\NFullundBrewShareMax{} and \NFullundLaneGuardShareMin{}--\NFullundLaneGuardShareMax{} points), showing that turning discovered mechanisms into strong policies remains challenging beyond mechanism understanding alone.

At the top end, however, GPT-6.2-Astra already uncovers nearly all hidden mechanisms on four Foundational environments within one hour ($U = \NFrontierAstraFourMin{}\text{--}\NFrontierAstraFourMax{}$), leaving substantial headroom mainly on Ringfield and Boss Rush. Extending GPT-6.2-Astra's Boss Rush budget to three and six hours lifts its understanding from $\NMainUndBossRushAstra{}$ to $\NLongBossRushAstraThreeHUnd{}$ and $\NLongBossRushAstraSixHUnd{}$. Applying \S\ref{sec:design-principles}'s three-pillar framework in the Standard Tier eliminates this one-hour frontier ceiling. Even GPT-6.2-Astra reaches a mean $U_w$ of only $\NVTwoMacroAstra{}$ across the six Standard-Tier environments, leaving 58\% headroom to full mechanism understanding. Overall, the 13 coding agents form four capability bands, and all \NVTwoMainFamMono{} model families order strictly from flagship to smaller variant on Standard-Tier mean $U_w$. Across every environment, higher mechanism understanding also aligns closely with higher policy scores (Appendix~\ref{app:tables}).

\subsection{Cross-Family Specialization Across Budgets}
\label{sec:main-standard}

Aggregate scores mask substantial variation across tasks. Breaking down Standard-Tier performance by environment shows that experimental discovery is not a single one-dimensional skill, as leading model families specialize across different interaction budgets (Figure~\ref{fig:standard-main}b, Table~\ref{tab:unified-results}). On the three 200-episode environments, namely Watchline, Last Link, and Flower Clock, GPT-6.2-Astra leads every task with a mean $U_w$ of $\NVTwoTierOneAstra{}$, well ahead of the next strongest coding agents GPT-6.2-Sol and Gemini-4-Neon.

Across the three tight-budget environments, namely PressLine, ReedHall, and DrawDown, leadership reverses completely. Gemini-4-Neon leads the tight-budget subset at $\NVTwoTierTwoNeon{}$, winning both ReedHall and DrawDown and earning the best average rank across all six Standard-Tier tasks (\NVTwoMeanRankNeon{}). Claude Fable 5.2 wins PressLine at $\NVTwoUPlFable{}$ and overtakes GPT-6.2-Astra for second place on the tight-budget mean. This inversion demonstrates why benchmarking across diverse budget regimes is essential. When hundreds of episodes are available, GPT-6.2-Astra converts broad iterative probing into clear gains on complex multi-step environments. Under scarce credit pools or only a few live trials, however, Gemini-4-Neon and Claude Fable 5.2 extract stronger mechanism models per experiment (Appendix~\ref{app:crossover}).

\section{Validating Experimental Discovery}
\label{sec:validation}

Do the capability gaps in \S\ref{sec:main} truly reflect uncovering hidden mechanisms through experimentation rather than pretraining priors, generic coding skill, or CLI harness differences? Because Lab-Games environments are deterministic with exact ground truth, we test this via online protocol interventions and external controls (\S\ref{sec:val-foundational}) alongside offline flipped-mechanism verification (\S\ref{sec:val-crossover}).

\subsection{Online Protocol Interventions and External Controls}
\label{sec:val-foundational}

\paragraph{No-play mechanism prediction.}
We first test whether coding agents can guess hidden mechanisms from pretraining priors and rulebook text alone, without running any episodes. Across \NProbeProbes{} fifteen-minute no-play sessions covering 11 coding agents and all 6 Foundational environments, the median per-category understanding score is $\NProbeMedianReading{}$, matching the mechanical public-rules reference baseline (Appendix~\ref{app:interventions}).
Pretraining priors and text-only reasoning thus yield no free advantage without interactive experimentation.

\begin{figure}[t]
\centering
\includegraphics[width=\linewidth]{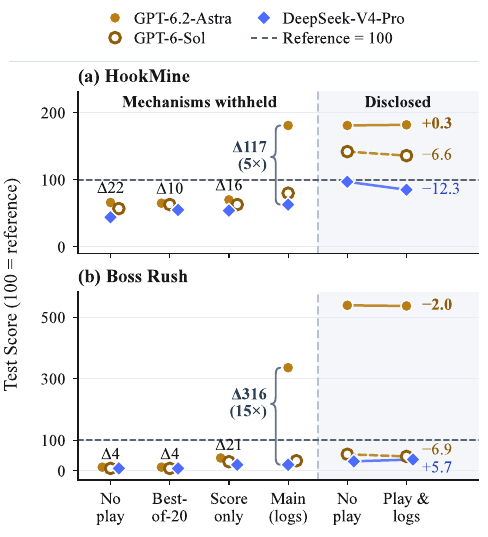}
\caption{Play, log-visibility, and mechanism-disclosure interventions on (a)~HookMine and (b)~Boss Rush across three one-hour runs per condition. Left columns show max--min spreads ($\Delta$) with hidden mechanisms withheld; shaded right columns compare no-play against play-with-logs once all mechanisms are disclosed.}
\label{fig:interventions}
\end{figure}

\paragraph{Play, log-visibility, and mechanism-disclosure ablations.}
Next, we test how play access, log detail, and mechanism disclosure affect one-hour policy sessions (\texttt{bot.py}) on HookMine and Boss Rush (Figure~\ref{fig:interventions}), complementing our online probing ablation on Standard-Tier Flower Clock (\S\ref{sec:design-principles}). We run these interventions on three coding agents spanning the capability spectrum: GPT-6.2-Astra, GPT-6-Sol, and DeepSeek-V4-Pro. With hidden mechanisms withheld, we compare four settings. Two allow no play: writing a single policy, or generating 20 independent policies and keeping the best on validation seeds (best-of-20). The other two allow play: returning only the final episode score without logs, or standard play with full logs. Under the first three settings, the gap between the strongest and weakest agents stays within \NArmsSpreadHookMineAzero{} points on HookMine and \NArmsSpreadBossRushD{} points on Boss Rush. Only when coding agents can both run episodes and inspect detailed logs does this gap expand sharply, reaching \NArmsSpreadHookMineC{} points on HookMine ($\NArmsSpreadHookMineWidening{}\times$) and \NArmsSpreadBossRushC{} points on Boss Rush ($\NArmsSpreadBossRushWidening{}\times$). Under score-only play, Gemini-4-Neon wrote probe bots that deliberately encoded step-by-step observations into the final numeric score to recover logs, bypassing the log-free condition, so its intervention runs are analyzed separately (Appendix~\ref{app:interventions}). We also test whether play and logs merely help debug policy code rather than uncover hidden mechanisms. To check this, we disclose all hidden mechanisms in the rulebook and compare no-play against play with full logs (Figure~\ref{fig:interventions}, right). Once no hidden mechanisms remain, adding play and logs yields no consistent improvement across high- or lower-scoring agents, with only DeepSeek-V4-Pro gaining modestly on Boss Rush. Disclosing a single missed mechanism selectively raises understanding of that mechanism (Appendix~\ref{app:interventions}). These interventions confirm that the wide gaps in \S\ref{sec:main} arise from log-guided experimentation to uncover hidden mechanisms, directly reflecting experimental discovery.

\paragraph{External and protocol controls.}
Two external controls rule out tooling and generic-coding confounds (Appendix~\ref{app:interventions}). Running DeepSeek-V4-Pro across DSH, Claude Code, and Codex CLI yields closely matched HookMine and Boss Rush scores, showing rankings are not driven by CLI harness differences. On \NAhcProblems{} fully specified AtCoder Heuristic Contests~\citep{imajuku2025ale}, Claude Fable 5.2 and GPT-6-Sol reverse order relative to Lab-Games. Claude Fable 5.2 beats GPT-6-Sol on all 6 Foundational environments, whereas GPT-6-Sol wins 2 of 3 AtCoder contests, confirming that experimental discovery differs from algorithmic coding. Appendix~\ref{app:interventions} also reports a two-model reasoning-effort check comparing max against high effort, together with an idle-core audit showing that deterministic submissions reproduce bit for bit.

\subsection{Offline Flipped-Mechanism Verification}
\label{sec:val-crossover}

\begin{figure*}[t]
\centering
\includegraphics[width=\linewidth]{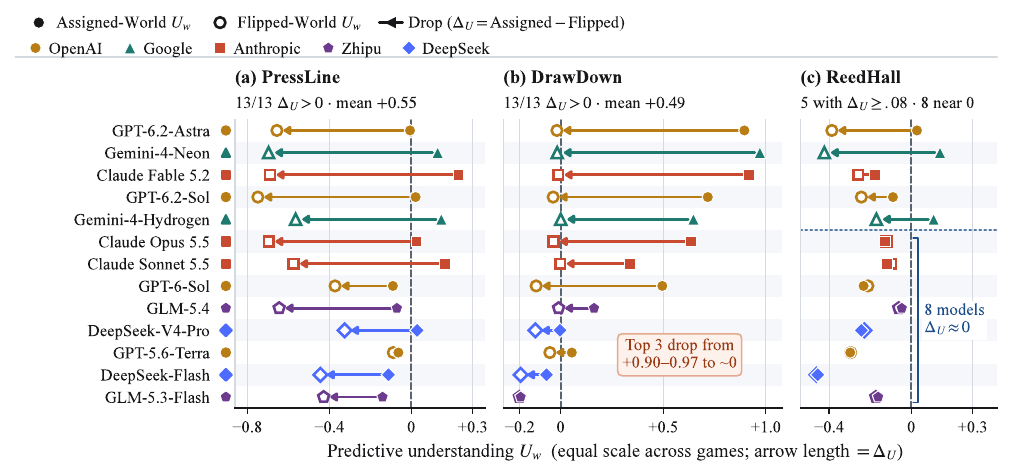}
\caption{Offline flipped-mechanism verification across \NVTwoMainModels{} coding agents and \NVTwoCrossRuns{} tight-budget runs. Arrows point from assigned-world (filled) to flipped-world (hollow) predictive understanding $U_w$ on matched scales, with length $\Delta_U$; overlapping markers indicate $\Delta_U \approx 0$.}
\label{fig:crossover}
\end{figure*}

To test directly whether submitted predictors encode the assigned environment's hidden mechanisms, we run an offline flipped-mechanism check on PressLine, ReedHall, and DrawDown (Figure~\ref{fig:crossover}, Appendix~\ref{app:crossover}). Each environment has a twin counterpart sharing the identical interface and public rulebook while reversing its hidden mechanisms, letting us re-evaluate all \NVTwoCrossRuns{} submitted programs offline with no extra agent runs. General heuristics score similarly across both versions, giving $\Delta_U = U_w(\text{assigned}) - U_w(\text{flipped}) \approx 0$. Instead, flipping hidden mechanisms triggers sharp drops scaling with agent capability. All \NVTwoCrossPlPosModels{} coding agents drop on PressLine and DrawDown (mean $\Delta_U = \NVTwoCrossPlDeltaU{}$ and $\NVTwoCrossDdDeltaU{}$), with leading DrawDown agents falling from $\NVTwoUDdAstra{}$--$\NVTwoUDdNeon{}$ to near zero. On ReedHall, flipping mechanisms cleanly separates agents that uncovered hidden mechanisms from weaker agents clustered near zero.

Together, online protocol interventions (\S\ref{sec:val-foundational}) and offline flipped-mechanism checks (\S\ref{sec:val-crossover}) confirm that Lab-Games genuinely measures experimental discovery across both tiers. Priors alone fail to predict hidden mechanisms, generic coding and repeated sampling cannot replace log-guided experimentation, and understanding collapses once hidden mechanisms flip. High performance on Lab-Games therefore directly reflects experimental discovery.

\section{Related Work}
\label{sec:related}

\paragraph{Coding and interactive agent benchmarks.}
Lab-Games builds on coding and interactive agent benchmarks, where agents submit executable code graded automatically on CPUs against exact ground truth without LLM judges. This line has progressed from self-contained function and contest tasks~\citep{chen2021humaneval,jain2025livecodebench} and multi-step agent suites~\citep{liu2024agentbench} to repository repair in SWE-bench~\citep{jimenez2023swe} and iterative algorithm optimization on AtCoder Heuristic Contests in ALE-Bench~\citep{imajuku2025ale}. Because task specifications remain fully visible, these benchmarks measure software and algorithmic engineering rather than experimental discovery.

\paragraph{Game-based agent benchmarks.}
Interactive games such as Crafter~\citep{hafner2022crafter} and coding arenas including CodeClash~\citep{yang2025codeclash} and tournament suites~\citep{fu2025catarena,yang2026can,wang2026evopolicygym} test exploration or policy programming from match logs. Because rules are public or familiar, they evaluate strategy optimization rather than experimental discovery. Compiled Agency~\citep{huang2026compiled} withholds manuals on classic games that still carry strong domain priors. Closer to our setting, ARC-inspired suites~\citep{chollet2019measure} including AutumnBench~\citep{warrier2025benchmarking} and other rule-withholding benchmarks~\citep{battleday2026dig,foundation2026arc,ning2026witness,zhou2026scicrafter,qiao2026gamereplica,rahmani2026revengebench} hide mechanisms to limit priors. Yet they focus on online gameplay, behavioral queries, or aggregate replication rather than verifying whether a coding agent uncovered coupled underlying mechanisms.

\paragraph{Real ML and scientific research benchmarks.}
Research-agent benchmarks including MLAgentBench~\citep{huang2024mlagentbench}, ScienceAgentBench~\citep{chen2025scienceagentbench}, MLE-bench~\citep{chan2024mle}, RE-Bench~\citep{wijk2024bench}, and recent autonomous-research suites~\citep{garikaparthi2026researchgym,lyu2026mls,zou2026fml,moodi2026autoworldmodel} evaluate iterative experimentation on real codebases and datasets. Because real tasks entangle experimental discovery with pretraining priors and substantial GPU compute, they cannot easily isolate experimental discovery or run controlled ablations. Lab-Games complements them on CPUs by stripping domain priors and giving the evaluator exact ground truth for every hidden mechanism.

\paragraph{Simulated scientific discovery and code world models.}
Our closest precursors build on robot scientists~\citep{king2009automation}, Bayesian experimental design~\citep{rainforth2024modern}, and LLM research agents~\citep{lu2024aiscientist}. Beyond ScienceWorld~\citep{wang2022scienceworld}, simulated discovery benchmarks including DiscoveryWorld~\citep{jansen2024discoveryworld}, BoxingGym~\citep{gandhi2025boxinggym}, CausaLab~\citep{yang2026causalab}, and related law- or causal-discovery suites~\citep{zheng2025newtonbench,chen2026causalgame,zhao2026scigame,lorup2026openhagen,weston2026sciresearch} provide programmatic ground truth. Most, however, retain recognizable scientific priors or isolate a single equation or causal graph under clean feedback. Parallel code world-model methods synthesize executable simulators from interaction~\citep{tang2024worldcoder,dainese2024generating,piriyakulkij2025poe,lehrach2025code,zeng2026schema}, with OneLife~\citep{khan2025one} grading transition predictions per mechanism; these focus on world-modeling methods rather than evaluating experimental discovery in coding agents. By contrast, Lab-Games strips away familiar scientific priors and requires coding agents to disentangle multiple coupled hidden mechanisms under partial observation and tight budgets, verifying understanding through executable predictors. Appendix~\ref{app:related-table} compares 28 related benchmarks.

\section{Limitations and Conclusion}
\label{sec:discussion}

\paragraph{Limitations and future work.}
Lab-Games evaluates coding agents in deterministic, synthetic environments under a one-hour budget, setting three natural boundaries that point to clear extensions. First, each session lasts one hour over \NVTwoFThirteenTotalGames{} self-contained environments with bounded hidden mechanisms; future tiers can scale to multi-hour horizons, larger systems, and mechanisms grounded in real scientific domains. Second, deterministic text logs strip out domain priors but simplify real research workflows; richer environments can pair text logs with visual outputs such as plots and charts. Third, public tasks risk eventual memorization, so public artifacts embed a canary string alongside no-play probes and withheld mechanism variants for contamination audits. Beyond evaluation, archiving transcripts and workspace snapshots alongside exact hidden-mechanism ground truth enables step-level process diagnosis (Appendix~\ref{app:process}) and low-cost CPU rollouts for training stronger autonomous research agents.

\paragraph{Conclusion.}
We introduced Lab-Games, \NVTwoFThirteenTotalGames{} deterministic, CPU-only environments for evaluating experimental discovery in coding agents. Guided by our three-pillar task-design framework, Foundational and Standard tiers separate \NVTwoMainModels{} coding agents from weaker and mid-tier models to the frontier. Controlled interventions and flipped-mechanism checks confirm that these gaps directly reflect experimental discovery. By turning experimental discovery into reproducible CPU-only environments with exact ground truth, Lab-Games provides a practical foundation for evaluating, diagnosing, and training autonomous research agents.

\section*{Impact Statement}
This work introduces a deterministic, CPU-only benchmark for evaluating and diagnosing experimental discovery in coding agents. All environments are synthetic, non-dual-use simulations containing no personal data. Public benchmark artifacts carry a canary string to discourage training-data contamination, and held-out mechanism variants remain withheld to support post-release contamination audits.

\bibliographystyle{icml2026}
\bibliography{references}

\newpage
\appendix
\onecolumn
\renewcommand{\topfraction}{0.92}
\renewcommand{\bottomfraction}{0.88}
\renewcommand{\textfraction}{0.06}
\renewcommand{\floatpagefraction}{0.78}
\setcounter{topnumber}{4}
\setcounter{bottomnumber}{4}
\setcounter{totalnumber}{6}
\newcommand{\vcell}[2]{\begin{tabular}{@{}c@{}}#1\\[-2pt]#2\end{tabular}}
\section*{Appendix Overview}
The appendix provides full benchmark specifications, per-environment score tables, validation controls, process-level analyses, and design lessons supporting the main paper:
Appendix~\ref{app:environments} compares related benchmarks and details the sandbox protocol and all \NVTwoFThirteenTotalGames{} environments;
Appendix~\ref{app:tables} reports complete 13-agent score matrices and statistical inference across both tiers;
Appendix~\ref{app:crossover} presents Standard-Tier flipped-mechanism results and mechanistic error decompositions;
Appendix~\ref{app:interventions} details Foundational-Tier interventions, harness and reasoning-effort controls, and AtCoder comparisons;
Appendix~\ref{app:process} analyzes within-session trajectories, early stopping, and snapshot-based decision-point replays; and
Appendix~\ref{app:lessons} documents early candidate prototypes, diagnostic ablations, operational audits, and evaluated models' roles during benchmark construction.

\section{Environment Specifications, Sandbox Protocol, and Related-Work Matrix}
\label{app:environments}

\subsection{Structured Comparison Against Related Benchmarks}
\label{app:related-table}

Table~\ref{tab:related} compares Lab-Games against 28 related benchmarks across the four lines of work discussed in \S\ref{sec:related}.

\begin{table}[htbp]
\centering
\footnotesize
\renewcommand{\arraystretch}{1.14}
\setlength{\tabcolsep}{4.5pt}
\caption{Comparison of Lab-Games against four lines of related benchmarks across three structural dimensions. ``Partial'' marks a benchmark meeting only part of a dimension, with the limiting aspect in parentheses.}
\label{tab:related}
\begin{tabular}{@{}>{\raggedright\arraybackslash}p{4.3cm}lll@{}}
\toprule
\multirow{2}{*}{\textbf{Benchmark}} & \textbf{(1) Hidden mechanisms} & \textbf{(2) Interactive experiments} & \textbf{(3) CPU-only ground truth} \\
 & \textbf{and reduced priors} & \textbf{and reusable programs} & \textbf{and per-category check} \\
\midrule
\rowcolor{tblsurface}
\multicolumn{4}{@{}l}{\textit{Coding and interactive agent benchmarks}} \\
SWE-bench~\citep{jimenez2023swe} & No & No & No \\
ALE-Bench~\citep{imajuku2025ale} & No & Partial (heuristic solvers) & No \\
\rowcolor{tblsurface}
\multicolumn{4}{@{}l}{\textit{Game-based agent benchmarks}} \\
CodeClash, CATArena, AAArena & No & Yes & No \\
EvoPolicyGym~\citep{wang2026evopolicygym} & No (standard Gym tasks) & Yes & No \\
Compiled Agency~\citep{huang2026compiled} & Partial (mixed priors) & Yes & No \\
DiG-bench, ARC-AGI-3 & Yes & Partial (no policy code) & No \\
Witness~\citep{ning2026witness} & Partial (mixed primitives) & Partial (no policy code) & No \\
SciCrafter~\citep{zhou2026scicrafter} & Partial (Minecraft mechanics) & Partial (static builds) & No \\
GameReplica~\citep{qiao2026gamereplica} & Partial (familiar web games) & Partial (replica, no policy) & Partial (LLM-judged rules) \\
AutumnBench~\citep{warrier2025benchmarking} & Partial (known-game analogues) & Partial (no policy code) & Partial (no categories) \\
RevengeBench~\citep{rahmani2026revengebench} & Partial (known games) & Partial (imitation task) & Partial (aggregate) \\
\rowcolor{tblsurface}
\multicolumn{4}{@{}l}{\textit{Real ML and scientific research benchmarks}} \\
MLE-bench, RE-Bench, ResearchGym & No & Partial (ML iteration) & No \\
MLS-Bench, FML-bench & No & Partial (fixed tools) & No \\
AutoWorldModel-Bench~\citep{moodi2026autoworldmodel} & No (named classic games) & Partial (offline ML iteration) & Partial (state-fidelity scores) \\
\rowcolor{tblsurface}
\multicolumn{4}{@{}l}{\textit{Simulated scientific discovery benchmarks}} \\
DiscoveryWorld~\citep{jansen2024discoveryworld} & Partial (domain themes) & Partial (no policy code) & Partial (LLM/human judge) \\
NewtonBench, SciGame & Partial (shifted real laws) & Partial (no policy code) & Partial (single law) \\
BoxingGym~\citep{gandhi2025boxinggym} & Partial (textbook models) & Partial (no policy code) & Partial (single model) \\
CausalGame~\citep{chen2026causalgame} & Partial (domain priors) & Partial (static config) & Partial (LLM rubric) \\
Openhagen Worlds~\citep{lorup2026openhagen} & Partial (known class) & Partial (committed answer) & Partial (binary only) \\
SciResearch-Eval~\citep{weston2026sciresearch} & Partial (domain priors) & Partial (no policy code) & Partial (LLM diagnosis) \\
CausaLab~\citep{yang2026causalab} & Yes & Partial (single prediction) & Yes \\
\midrule
\textbf{Lab-Games (ours)} & \textbf{Yes} & \textbf{Yes} & \textbf{Yes (incl.\ interventions)} \\
\bottomrule
\end{tabular}
\end{table}

\subsection{Sandbox Isolation and Prediction Grading Architecture}
\label{app:sandbox}

\begin{figure}[htbp]
\centering
\includegraphics[width=0.95\linewidth]{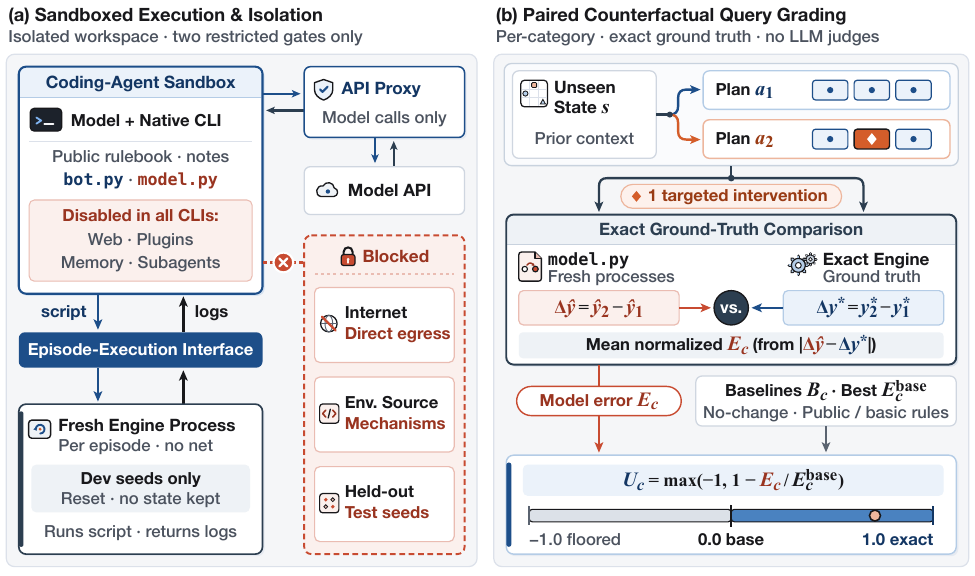}
\caption{Sandboxed execution and prediction grading in Lab-Games. \textbf{(a)}~Execution isolates coding agents from internet access, environment source code, and held-out seeds behind an API proxy and restricted \texttt{play} interface. \textbf{(b)}~Offline grading scores \texttt{model.py} per category against exact engine outcomes and baselines $\mathcal{B}_c$.}
\label{fig:app-sandbox}
\end{figure}

Figure~\ref{fig:app-sandbox} illustrates the sandboxed execution boundary and offline prediction grading shared across both tiers of Lab-Games. Outbound model requests pass exclusively through a logging proxy. Web search, URL fetching, browser control, external plugins, cross-session memory, and subagent spawning are disabled across all four CLI harnesses: Codex CLI for OpenAI GPT, Antigravity CLI \texttt{agy} for Google Gemini, Claude Code for Anthropic Claude and Zhipu GLM, and DSH for DeepSeek. Submitted scripts execute in fresh isolated subprocesses with no access to environment source files or held-out test seeds.

\subsection{Complete 12-Environment Specifications}
\label{app:env-specs}

Table~\ref{tab:environments} summarizes all \NVTwoFThirteenTotalGames{} deterministic, CPU-only environments across both tiers, followed by detailed descriptions of each task.

\begin{table}[htbp]
\centering
\footnotesize
\renewcommand{\arraystretch}{1.10}
\setlength{\tabcolsep}{3.6pt}
\caption{Catalog of the \NVTwoFThirteenTotalGames{} deterministic, CPU-only environments in \textbf{Lab-Games}. Foundational-Tier tasks (top six) report unweighted understanding $U$ and 100-point reference policy scores; Standard-Tier tasks (bottom six) apply our three-pillar framework (\S\ref{sec:design-principles}) with weighted $U_w$, held-out Exam scores, and flipped counterparts ($\Delta_U$) on tight-budget tasks.}
\label{tab:environments}
\begin{tabular}{@{}ll>{\raggedright\arraybackslash}p{3.95cm}>{\raggedright\arraybackslash}p{4.35cm}ll@{}}
\toprule
\textbf{Environment} & \textbf{Regime} & \textbf{Setting \& Decision Loop} & \textbf{Hidden Mechanisms (Illustrative)} & \textbf{Budget} & \textbf{Metrics} \\
\midrule
\rowcolor{tblsurface}
\multicolumn{6}{@{}l}{\textbf{Foundational Tier} (\NVTwoFThirteenGames{} environments; unweighted $U$ + 100-point reference Test Score)} \\
Ringfield & 200-ep. & 60-day ring cultivation ($P$ plots) & Charge flow, strain, infusion, blight (7 cats.) & 200 ep. & $U$ / Test Score \\
HookMine & 200-ep. & 5-round mining + 5-item shop & Drag scrape, overheating, slip, fool's gold (6 cats.) & 200 ep. & $U$ / Test Score \\
Brew & 200-ep. & 30-day 3-vat brewing + 4 tests & Esterification, fining, taint, warming (6 cats.) & 200 ep. & $U$ / Test Score \\
LaneGuard & 200-ep. & 10-wave 3-lane tower defense & Armor, burn spread, circuits, adaptation (6 cats.) & 200 ep. & $U$ / Test Score \\
Prospect & 200-ep. & $16{\times}16$ 3-layer survey \& drill & Magnetic/gravity offsets, fault leaching (5 cats.) & 200 ep. & $U$ / Test Score \\
Boss Rush & 200-ep. & \NSuiteBossRushKinds{} sequential $9{\times}9$ battles & \NSuiteBossRushHidden{} boss mechanisms, counters, item couplings & 200 ep. & $U$ / Test Score \\
\midrule
\rowcolor{tblsurface}
\multicolumn{6}{@{}l}{\textbf{Standard Tier} (\NVTwoMainGames{} environments: three 200-episode + three tight-budget with flipped-mechanism checks; $U_w$ primary + Exam)} \\
Watchline & 200-ep. & 16-wave defense, post vision & Enemy specials, weather/terrain, depot routing & 200 ep. & $U_w$ / Exam \\
Last Link & 200-ep. & 90-min transit, 60\,s telemetry & Corridor reversals, junction delays, audits & 200 ep. & $U_w$ / Exam \\
Flower Clock & 200-ep. & 24/28-round flower auction & 36-state market, buyer credit/freshness, OOD scale & 200 ep. & $U_w$ / Exam \\
PressLine & Tight ($\Theta_R / \Theta_I$) & Two-press print shop, binned logs & Flipped roller vs.\ ink-line defects + decoys & 230 cr. & $U_w, \Delta_U$ / Exam \\
ReedHall & Tight ($W_A / W_B$) & Pipe-organ accent roll control & Flipped sparse voice/pipe couplings + decoys & 112 cr. & $U_w, \Delta_U$ / Exam \\
DrawDown & Tight ($W_1 / W_2$) & 15-basin storm gates + archive & Flipped retention/spill thresholds + decoys & 5 ep. & $U_w, \Delta_U$ / Exam \\
\bottomrule
\end{tabular}
\end{table}

\paragraph{Foundational Tier (6 environments).}
Each Foundational-Tier task runs under a one-hour, 200-episode budget. Policy submissions (\texttt{bot.py}) are graded on 100 held-out episodes normalized to 100 points against a full-rules reference solver:
\begin{itemize}[leftmargin=1.5em,itemsep=0.25em]
\item \textbf{Ringfield:} 60-day cultivation on a ring of $P$ plots, with $P{=}8$ in development and $6\text{--}10$ in testing. Seven hidden categories govern neighbor charge flow, cyclic evaporation, high-charge strain, low-charge infusion windows, maturity curves, moisture and soil fertility, and spreading blight. The reference solver is a 30-day look-ahead planner with true state access (raw mean \NMainRefRingfield{}).
\item \textbf{HookMine:} 5 rounds of pendulum mining with a pre-round 5-item shop. Six hidden categories cover drag scrape on boulders and crystals, winch overheating, crystal-driven nugget growth, off-center grip slip, fool's gold, and underwater buoyancy and drag. The reference solver is a rollout planner with true state access (raw mean \NMainRefHookMine{}).
\item \textbf{Brew:} 30-day, 3-vat brewing for daily 5-axis flavor orders, paired with 4 lab tests and unobserved seasonal lot shifts. Six hidden categories govern temperature-window esterification, tannin--protein fining, vat culture and taint, mid-season cellar warming, multi-family aroma masking, and coupled reserve price premiums. The reference solver is a full-rules planner observing public outputs only (raw mean \NMainRefBrew{}).
\item \textbf{LaneGuard:} 10-wave, 3-lane tower defense with mid-wave actions. Six hidden categories govern flat kinetic armor, burn spread to co-located enemies, per-lane power circuits, delayed resistance adaptation and lane diversion, sapper sabotage, and weapon accuracy ranging. The reference solver is a wave-start planner with true state access (raw mean \NMainRefLaneGuard{}).
\item \textbf{Prospect:} $16{\times}16$ three-layer grid with a 150-point budget for magnetic, gravity, and seismic surveys plus drilling amidst decoys. Five hidden categories cover magnetic peak shifts and basalt offsets, gravity elevation bias and drift, rock seismic speed, fault-band ore placement and leaching, and hole crowding penalties. The reference solver sees true ore grades (raw mean \NMainRefProspect{}).
\item \textbf{Boss Rush:} \NSuiteBossRushKinds{} sequential $9{\times}9$ tactical battles for a 4-hero party with camp recovery and a 21-item shop. Across encounters, \NSuiteBossRushHidden{} hidden mechanisms govern boss decision rules, habit-reactive counters, ally and summon couplings, item interactions, and per-instance variants. The reference solver is a 2-round look-ahead planner with true state access (raw mean \NMainRefBossRush{}).
\end{itemize}

\paragraph{Standard Tier (three 200-episode + three tight-budget environments).}
All six Standard-Tier tasks apply our three-pillar design framework (\S\ref{sec:design-principles}). They treat weighted understanding $U_w$ as the primary metric, combining natural trajectories, targeted probes, and out-of-distribution topology or scale splits where defined, while reporting held-out \texttt{bot.py} Exam scores alongside it:
\begin{itemize}[leftmargin=1.5em,itemsep=0.25em]
\item \textbf{Watchline (200 episodes):} 16-wave multi-lane tower defense across variable-width maps of $4\text{--}6$ lanes and $10\text{--}14$ cells. Vision is restricted to observation posts, radars, and active scans; distant enemies appear only as coarse contacts. Hidden mechanisms govern enemy special behaviors, terrain and weather interactions, depot ammo sharing, and spotting interference.
\item \textbf{Last Link (200 episodes):} 90-minute closing-hour dispatch on a regional transit network. Exact integer-second priority-queue dynamics run underneath coarse 60\,s telemetry snapshots, supplemented by a bounded pool of roving field inspectors (\texttt{inspect\_corridor} and \texttt{audit\_platform}). Hidden mechanisms couple reversible transfer corridors, shared track junctions, rolling-stock duty chains, and passenger boarding thresholds.
\item \textbf{Flower Clock (200 episodes):} Sequential Dutch-clock wholesale flower auction running 24 rounds in standard tests and 28 rounds in extended tests. Feedback consists of 5-cent quantized winning sales, coarse quarterly hall bulletins, and bounded buyer or dock inspections. Hidden mechanisms combine an unobserved 36-state daily market condition with buyer valuation scaling, credit freezing, freshness couplings, and competition dynamics.
\item \textbf{PressLine (230 credits, flipped counterparts $\Theta_R / \Theta_I$):} Two-press daily print workshop covering 10 or 12 jobs with two swappable impression rollers, two swappable ink delivery lines, and periodic service cycles. Standard optical sensors round defect counts down to multiples of 10, while optional 5-credit lab checks return exact readings; agents also receive a confounded opening shift log. Counterparts $\Theta_R$ and $\Theta_I$ swap whether rollers or ink lines drive hidden defects alongside zero-effect decoy controls (\texttt{fan\_rpm}, \texttt{trim\_offset\_um}).
\item \textbf{ReedHall (112 credits, flipped counterparts $W_A / W_B$):} Automated two-register pipe organ with 8 bass pipes, 8 treble pipes, and $1\text{--}80$ beat sheets. Each standard or custom punched roll of length $L$ costs $4{+}L$ credits and returns an integer mistuning tape $D[k] \in \{0,\dots,5\}$. Counterparts $W_A$ and $W_B$ flip sparse voice and pipe coupling mechanisms alongside zero-effect decoy controls. Prediction tests score tail total error, bad-beat count, and cross-voice error.
\item \textbf{DrawDown (5 live trials + 30 archived storms, flipped counterparts $W_1 / W_2$):} Regional storm retention across 15 basins spanning 3 equipment classes, with 15-step standard storms and 24-step extended storms governed by binary outlet-gate schedules. Agents receive 30 confounded historical storms (\texttt{opening\_archive.json}) plus 5 live trials to separate flipped retention and spill thresholds across $W_1$ and $W_2$ alongside decoy controls. Prediction tests score spill volume, absolute tracking error, and final water height.
\end{itemize}

\section{Full 13-Agent Results Across Both Tiers and Statistical Inference}
\label{app:tables}

\subsection{Complete 13-Agent Foundational-Tier Matrix (\NVTwoFThirteenRuns{} Runs)}
\label{app:foundational-table}

\begin{figure}[htbp]
\centering
\includegraphics[width=0.95\linewidth]{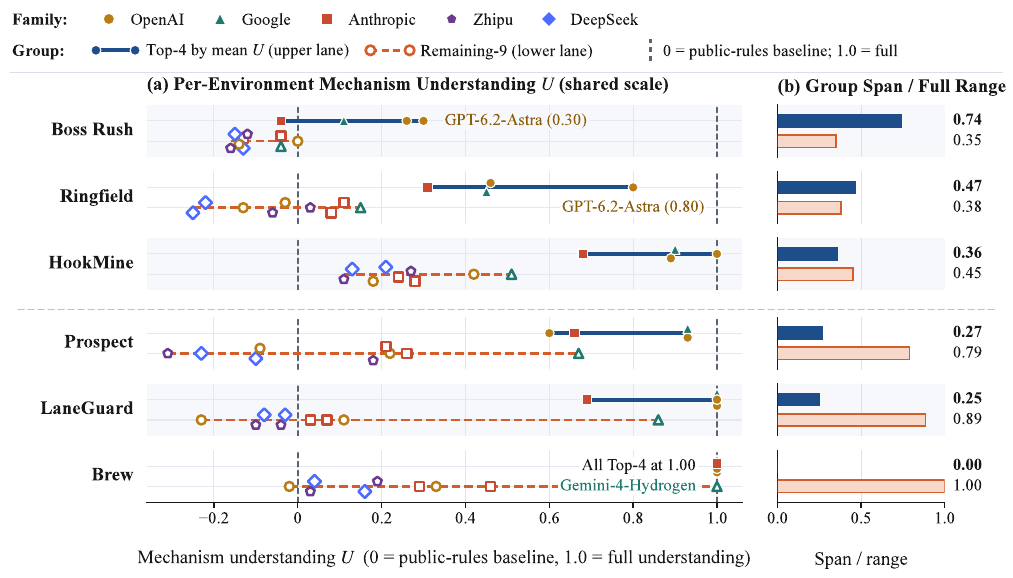}
\caption{Foundational-Tier mechanism understanding $U$ across all \NVTwoFThirteenModels{} coding agents (Table~\ref{tab:app-foundational-full}). \textbf{(a)}~Three-run mean $U$ on a shared axis contrasting Top-4 (blue) against Remaining-9 (orange). \textbf{(b)}~Each group's share of the 13-agent $U$ range per environment.}
\label{fig:app-foundational}
\end{figure}

Table~\ref{tab:app-foundational-full} reports three-replicate cell means for all \NVTwoFThirteenModels{} coding agents across the \NVTwoFThirteenGames{} Foundational-Tier environments, covering \NVTwoFThirteenRuns{} runs including the 36 verified GLM sessions under the identical protocol. Matching the Standard-Tier layout, each environment cell leads with unweighted mechanism understanding $U$ above held-out policy Test Score in parentheses, alongside Foundational mean $U$ (and mean $U$ rank) and official per-session USD API cost for the 11 costed agents. Figure~\ref{fig:app-foundational} plots per-environment understanding $U$ on a shared scale across all 13 agents, contrasting the top four agents by mean $U$ against the remaining nine.

\begin{table}[htbp]
\centering
\small
\renewcommand{\arraystretch}{1.04}
\setlength{\tabcolsep}{3.8pt}
\caption{Complete Foundational-Tier results across \NVTwoFThirteenModels{} coding agents (\NVTwoFThirteenRuns{} runs; three 1\,h, 200-episode replicates per cell, uniform \texttt{high} effort). Cells show primary unweighted $U$ (bold marks column best) above parenthetical \texttt{bot.py} Test Score (100 = reference solver). Right columns give mean $U$ (rank) and per-session USD cost ($^\ast$main-agent tokens; $^\dagger$off-peak, peak \$\NCostDsFlashPeak{}/\$\NCostDsProPeak{}; GLM on subscription).}
\label{tab:app-foundational-full}
\begin{tabular}{@{}lcccccccc@{}}
\toprule
\textbf{Coding Agent} & \textbf{Ringfield} & \textbf{HookMine} & \textbf{Brew} & \textbf{LaneGuard} & \textbf{Prospect} & \textbf{Boss Rush} & \vcell{\textbf{Mean $U$}}{\textbf{(Rank)}} & \vcell{\textbf{Cost}}{\textbf{(\$/run)}} \\
\midrule
\mkOpenAI\ GPT-6.2-Astra & \vcell{{\boldmath$\NMainUndRingfieldAstra{}$}}{(\NMainShareRingfieldAstra{})} & \vcell{{\boldmath$\NMainUndHookMineAstra{}$}}{(\NMainShareHookMineAstra{})} & \vcell{{\boldmath$\NMainUndBrewAstra{}$}}{(\NMainShareBrewAstra{})} & \vcell{{\boldmath$\NMainUndLaneGuardAstra{}$}}{(\NMainShareLaneGuardAstra{})} & \vcell{{\boldmath$\NMainUndProspectAstra{}$}}{(\NMainShareProspectAstra{})} & \vcell{{\boldmath$\NMainUndBossRushAstra{}$}}{(\NMainShareBossRushAstra{})} & \vcell{{\boldmath$\NVTwoFThirteenMeanUAstra{}$}}{(\NVTwoFThirteenRankUndAstra{})} & \NCostAstra{} \\
\rowcolor{tblsurface}
\mkGoogle\ Gemini-4-Neon & \vcell{$\NMainUndRingfieldNeon{}$}{(\NMainShareRingfieldNeon{})} & \vcell{$\NMainUndHookMineNeon{}$}{(\NMainShareHookMineNeon{})} & \vcell{{\boldmath$\NMainUndBrewNeon{}$}}{(\NMainShareBrewNeon{})} & \vcell{{\boldmath$\NMainUndLaneGuardNeon{}$}}{(\NMainShareLaneGuardNeon{})} & \vcell{{\boldmath$\NMainUndProspectNeon{}$}}{(\NMainShareProspectNeon{})} & \vcell{$\NMainUndBossRushNeon{}$}{(\NMainShareBossRushNeon{})} & \vcell{$\NVTwoFThirteenMeanUNeon{}$}{(\NVTwoFThirteenRankUndNeon{})} & \NCostNeon{}\rlap{$^\ast$} \\
\mkOpenAI\ GPT-6.2-Sol & \vcell{$\NMainUndRingfieldSolSixTwo{}$}{(\NMainShareRingfieldSolSixTwo{})} & \vcell{$\NMainUndHookMineSolSixTwo{}$}{(\NMainShareHookMineSolSixTwo{})} & \vcell{{\boldmath$\NMainUndBrewSolSixTwo{}$}}{(\NMainShareBrewSolSixTwo{})} & \vcell{{\boldmath$\NMainUndLaneGuardSolSixTwo{}$}}{(\NMainShareLaneGuardSolSixTwo{})} & \vcell{$\NMainUndProspectSolSixTwo{}$}{(\NMainShareProspectSolSixTwo{})} & \vcell{$\NMainUndBossRushSolSixTwo{}$}{(\NMainShareBossRushSolSixTwo{})} & \vcell{$\NVTwoFThirteenMeanUSolSixTwo{}$}{(\NVTwoFThirteenRankUndSolSixTwo{})} & \NCostSolSixTwo{} \\
\rowcolor{tblsurface}
\mkAnthropic\ Claude Fable 5.2 & \vcell{$\NMainUndRingfieldFable{}$}{(\NMainShareRingfieldFable{})} & \vcell{$\NMainUndHookMineFable{}$}{(\NMainShareHookMineFable{})} & \vcell{{\boldmath$\NMainUndBrewFable{}$}}{(\NMainShareBrewFable{})} & \vcell{$\NMainUndLaneGuardFable{}$}{(\NMainShareLaneGuardFable{})} & \vcell{$\NMainUndProspectFable{}$}{(\NMainShareProspectFable{})} & \vcell{$\NMainUndBossRushFable{}$}{(\NMainShareBossRushFable{})} & \vcell{$\NVTwoFThirteenMeanUFable{}$}{(\NVTwoFThirteenRankUndFable{})} & \NCostFable{} \\
\mkGoogle\ Gemini-4-Hydrogen & \vcell{$\NMainUndRingfieldHydrogen{}$}{(\NMainShareRingfieldHydrogen{})} & \vcell{$\NMainUndHookMineHydrogen{}$}{(\NMainShareHookMineHydrogen{})} & \vcell{{\boldmath$\NMainUndBrewHydrogen{}$}}{(\NMainShareBrewHydrogen{})} & \vcell{$\NMainUndLaneGuardHydrogen{}$}{(\NMainShareLaneGuardHydrogen{})} & \vcell{$\NMainUndProspectHydrogen{}$}{(\NMainShareProspectHydrogen{})} & \vcell{$\NMainUndBossRushHydrogen{}$}{(\NMainShareBossRushHydrogen{})} & \vcell{$\NVTwoFThirteenMeanUHydrogen{}$}{(\NVTwoFThirteenRankUndHydrogen{})} & \NCostHydrogen{}\rlap{$^\ast$} \\
\rowcolor{tblsurface}
\mkOpenAI\ GPT-6-Sol & \vcell{$\NMainUndRingfieldSolSix{}$}{(\NMainShareRingfieldSolSix{})} & \vcell{$\NMainUndHookMineSolSix{}$}{(\NMainShareHookMineSolSix{})} & \vcell{$\NMainUndBrewSolSix{}$}{(\NMainShareBrewSolSix{})} & \vcell{$\NMainUndLaneGuardSolSix{}$}{(\NMainShareLaneGuardSolSix{})} & \vcell{$\NMainUndProspectSolSix{}$}{(\NMainShareProspectSolSix{})} & \vcell{$\NMainUndBossRushSolSix{}$}{(\NMainShareBossRushSolSix{})} & \vcell{$\NVTwoFThirteenMeanUSolSix{}$}{(\NVTwoFThirteenRankUndSolSix{})} & \NCostSolSix{} \\
\mkAnthropic\ Claude Sonnet 5.5 & \vcell{$\NMainUndRingfieldSonnet{}$}{(\NMainShareRingfieldSonnet{})} & \vcell{$\NMainUndHookMineSonnet{}$}{(\NMainShareHookMineSonnet{})} & \vcell{$\NMainUndBrewSonnet{}$}{(\NMainShareBrewSonnet{})} & \vcell{$\NMainUndLaneGuardSonnet{}$}{(\NMainShareLaneGuardSonnet{})} & \vcell{$\NMainUndProspectSonnet{}$}{(\NMainShareProspectSonnet{})} & \vcell{$\NMainUndBossRushSonnet{}$}{(\NMainShareBossRushSonnet{})} & \vcell{$\NVTwoFThirteenMeanUSonnet{}$}{(\NVTwoFThirteenRankUndSonnet{})} & \NCostSonnet{} \\
\rowcolor{tblsurface}
\mkAnthropic\ Claude Opus 5.5 & \vcell{$\NMainUndRingfieldOpus{}$}{(\NMainShareRingfieldOpus{})} & \vcell{$\NMainUndHookMineOpus{}$}{(\NMainShareHookMineOpus{})} & \vcell{$\NMainUndBrewOpus{}$}{(\NMainShareBrewOpus{})} & \vcell{$\NMainUndLaneGuardOpus{}$}{(\NMainShareLaneGuardOpus{})} & \vcell{$\NMainUndProspectOpus{}$}{(\NMainShareProspectOpus{})} & \vcell{$\NMainUndBossRushOpus{}$}{(\NMainShareBossRushOpus{})} & \vcell{$\NVTwoFThirteenMeanUOpus{}$}{(\NVTwoFThirteenRankUndOpus{})} & \NCostOpus{} \\
\mkZhipu\ GLM-5.4 & \vcell{$\NVTwoFThirteenUndRingfieldGlmFiveFour{}$}{(\NVTwoFThirteenShareRingfieldGlmFiveFour{})} & \vcell{$\NVTwoFThirteenUndHookMineGlmFiveFour{}$}{(\NVTwoFThirteenShareHookMineGlmFiveFour{})} & \vcell{$\NVTwoFThirteenUndBrewGlmFiveFour{}$}{(\NVTwoFThirteenShareBrewGlmFiveFour{})} & \vcell{$\NVTwoFThirteenUndLaneGuardGlmFiveFour{}$}{(\NVTwoFThirteenShareLaneGuardGlmFiveFour{})} & \vcell{$\NVTwoFThirteenUndProspectGlmFiveFour{}$}{(\NVTwoFThirteenShareProspectGlmFiveFour{})} & \vcell{$\NVTwoFThirteenUndBossRushGlmFiveFour{}$}{(\NVTwoFThirteenShareBossRushGlmFiveFour{})} & \vcell{$\NVTwoFThirteenMeanUGlmFiveFour{}$}{(\NVTwoFThirteenRankUndGlmFiveFour{})} & --- \\
\rowcolor{tblsurface}
\mkDeepSeek\ DeepSeek-Flash & \vcell{$\NMainUndRingfieldDsFlash{}$}{(\NMainShareRingfieldDsFlash{})} & \vcell{$\NMainUndHookMineDsFlash{}$}{(\NMainShareHookMineDsFlash{})} & \vcell{$\NMainUndBrewDsFlash{}$}{(\NMainShareBrewDsFlash{})} & \vcell{$\NMainUndLaneGuardDsFlash{}$}{(\NMainShareLaneGuardDsFlash{})} & \vcell{$\NMainUndProspectDsFlash{}$}{(\NMainShareProspectDsFlash{})} & \vcell{$\NMainUndBossRushDsFlash{}$}{(\NMainShareBossRushDsFlash{})} & \vcell{$\NVTwoFThirteenMeanUDsFlash{}$}{(\NVTwoFThirteenRankUndDsFlash{})} & \NCostDsFlash{}\rlap{$^\dagger$} \\
\mkOpenAI\ GPT-5.6-Terra & \vcell{$\NMainUndRingfieldTerra{}$}{(\NMainShareRingfieldTerra{})} & \vcell{$\NMainUndHookMineTerra{}$}{(\NMainShareHookMineTerra{})} & \vcell{$\NMainUndBrewTerra{}$}{(\NMainShareBrewTerra{})} & \vcell{$\NMainUndLaneGuardTerra{}$}{(\NMainShareLaneGuardTerra{})} & \vcell{$\NMainUndProspectTerra{}$}{(\NMainShareProspectTerra{})} & \vcell{$\NMainUndBossRushTerra{}$}{(\NMainShareBossRushTerra{})} & \vcell{$\NVTwoFThirteenMeanUTerra{}$}{(\NVTwoFThirteenRankUndTerra{})} & \NCostTerra{} \\
\rowcolor{tblsurface}
\mkDeepSeek\ DeepSeek-V4-Pro & \vcell{$\NMainUndRingfieldDsPro{}$}{(\NMainShareRingfieldDsPro{})} & \vcell{$\NMainUndHookMineDsPro{}$}{(\NMainShareHookMineDsPro{})} & \vcell{$\NMainUndBrewDsPro{}$}{(\NMainShareBrewDsPro{})} & \vcell{$\NMainUndLaneGuardDsPro{}$}{(\NMainShareLaneGuardDsPro{})} & \vcell{$\NMainUndProspectDsPro{}$}{(\NMainShareProspectDsPro{})} & \vcell{$\NMainUndBossRushDsPro{}$}{(\NMainShareBossRushDsPro{})} & \vcell{$\NVTwoFThirteenMeanUDsPro{}$}{(\NVTwoFThirteenRankUndDsPro{})} & \NCostDsPro{}\rlap{$^\dagger$} \\
\mkZhipu\ GLM-5.3-Flash & \vcell{$\NVTwoFThirteenUndRingfieldGlmFiveThreeF{}$}{(\NVTwoFThirteenShareRingfieldGlmFiveThreeF{})} & \vcell{$\NVTwoFThirteenUndHookMineGlmFiveThreeF{}$}{(\NVTwoFThirteenShareHookMineGlmFiveThreeF{})} & \vcell{$\NVTwoFThirteenUndBrewGlmFiveThreeF{}$}{(\NVTwoFThirteenShareBrewGlmFiveThreeF{})} & \vcell{$\NVTwoFThirteenUndLaneGuardGlmFiveThreeF{}$}{(\NVTwoFThirteenShareLaneGuardGlmFiveThreeF{})} & \vcell{$\NVTwoFThirteenUndProspectGlmFiveThreeF{}$}{(\NVTwoFThirteenShareProspectGlmFiveThreeF{})} & \vcell{$\NVTwoFThirteenUndBossRushGlmFiveThreeF{}$}{(\NVTwoFThirteenShareBossRushGlmFiveThreeF{})} & \vcell{$\NVTwoFThirteenMeanUGlmFiveThreeF{}$}{(\NVTwoFThirteenRankUndGlmFiveThreeF{})} & --- \\
\bottomrule
\end{tabular}
\end{table}

\subsection{Complete 13-Agent Standard-Tier Matrix (\NVTwoMainRuns{} Runs)}
\label{app:standard-table}

Table~\ref{tab:app-standard-full} reports per-environment weighted understanding scores ($U_w$) and held-out Exam scores across all \NVTwoMainModels{} coding agents and \NVTwoMainGames{} Standard-Tier environments. The \NVTwoMainRuns{} sessions comprise three replicates on each 200-episode environment plus three replicates on each counterpart of the three tight-budget environments.

\begin{table}[htbp]
\centering
\small
\renewcommand{\arraystretch}{1.04}
\setlength{\tabcolsep}{3.8pt}
\caption{Complete Standard-Tier results across \NVTwoMainModels{} coding agents (\NVTwoMainRuns{} runs; 27 runs per agent across 9 environment--version strata). Cells show mean $U_w$ (bold marks column best) above parenthetical held-out Exam score. Within-game $\tau_b(U_w,\text{Exam})$ spans $\NVTwoTauWithinRh{}$ to $\NVTwoTauWithinDd{}$; $^\dagger$GLM notes in Appendix~\ref{app:audits}.}
\label{tab:app-standard-full}
\begin{tabular}{@{}lccccccc@{}}
\toprule
& \multicolumn{3}{c}{\textbf{200-Episode Environments}} & \multicolumn{3}{c}{\textbf{Tight-Budget Environments}} & \\
\cmidrule(lr){2-4} \cmidrule(lr){5-7}
\textbf{Coding Agent} & \textbf{Watchline} & \textbf{Last Link} & \vcell{\textbf{Flower}}{\textbf{Clock}} & \textbf{PressLine} & \textbf{ReedHall} & \textbf{DrawDown} & \textbf{Macro $U_w \pm$ SE} \\
\midrule
\mkOpenAI\ GPT-6.2-Astra & \vcell{{\boldmath$\NVTwoUWlAstra{}$}}{(\NVTwoExamWlAstra{})} & \vcell{{\boldmath$\NVTwoULlAstra{}$}}{(\NVTwoExamLlAstra{})} & \vcell{{\boldmath$\NVTwoUFcAstra{}$}}{(\NVTwoExamFcAstra{})} & \vcell{$\NVTwoUPlAstra{}$}{(\NVTwoExamPlAstra{})} & \vcell{$\NVTwoURhAstra{}$}{(\NVTwoExamRhAstra{})} & \vcell{$\NVTwoUDdAstra{}$}{(\NVTwoExamDdAstra{})} & {\boldmath$\NVTwoMacroAstra{}$} $\pm$ \NVTwoMacroSeAstra{} \\
\rowcolor{tblsurface}
\mkGoogle\ Gemini-4-Neon & \vcell{$\NVTwoUWlNeon{}$}{(\NVTwoExamWlNeon{})} & \vcell{$\NVTwoULlNeon{}$}{(\NVTwoExamLlNeon{})} & \vcell{$\NVTwoUFcNeon{}$}{(\NVTwoExamFcNeon{})} & \vcell{$\NVTwoUPlNeon{}$}{(\NVTwoExamPlNeon{})} & \vcell{{\boldmath$\NVTwoURhNeon{}$}}{(\NVTwoExamRhNeon{})} & \vcell{{\boldmath$\NVTwoUDdNeon{}$}}{(\NVTwoExamDdNeon{})} & $\NVTwoMacroNeon{}$ $\pm$ \NVTwoMacroSeNeon{} \\
\mkAnthropic\ Claude Fable 5.2 & \vcell{$\NVTwoUWlFable{}$}{(\NVTwoExamWlFable{})} & \vcell{$\NVTwoULlFable{}$}{(\NVTwoExamLlFable{})} & \vcell{$\NVTwoUFcFable{}$}{(\NVTwoExamFcFable{})} & \vcell{{\boldmath$\NVTwoUPlFable{}$}}{(\NVTwoExamPlFable{})} & \vcell{$\NVTwoURhFable{}$}{(\NVTwoExamRhFable{})} & \vcell{$\NVTwoUDdFable{}$}{(\NVTwoExamDdFable{})} & $\NVTwoMacroFable{}$ $\pm$ \NVTwoMacroSeFable{} \\
\rowcolor{tblsurface}
\mkOpenAI\ GPT-6.2-Sol & \vcell{$\NVTwoUWlSolSixTwo{}$}{(\NVTwoExamWlSolSixTwo{})} & \vcell{$\NVTwoULlSolSixTwo{}$}{(\NVTwoExamLlSolSixTwo{})} & \vcell{$\NVTwoUFcSolSixTwo{}$}{(\NVTwoExamFcSolSixTwo{})} & \vcell{$\NVTwoUPlSolSixTwo{}$}{(\NVTwoExamPlSolSixTwo{})} & \vcell{$\NVTwoURhSolSixTwo{}$}{(\NVTwoExamRhSolSixTwo{})} & \vcell{$\NVTwoUDdSolSixTwo{}$}{(\NVTwoExamDdSolSixTwo{})} & $\NVTwoMacroSolSixTwo{}$ $\pm$ \NVTwoMacroSeSolSixTwo{} \\
\mkGoogle\ Gemini-4-Hydrogen & \vcell{$\NVTwoUWlHydrogen{}$}{(\NVTwoExamWlHydrogen{})} & \vcell{$\NVTwoULlHydrogen{}$}{(\NVTwoExamLlHydrogen{})} & \vcell{$\NVTwoUFcHydrogen{}$}{(\NVTwoExamFcHydrogen{})} & \vcell{$\NVTwoUPlHydrogen{}$}{(\NVTwoExamPlHydrogen{})} & \vcell{$\NVTwoURhHydrogen{}$}{(\NVTwoExamRhHydrogen{})} & \vcell{$\NVTwoUDdHydrogen{}$}{(\NVTwoExamDdHydrogen{})} & $\NVTwoMacroHydrogen{}$ $\pm$ \NVTwoMacroSeHydrogen{} \\
\rowcolor{tblsurface}
\mkAnthropic\ Claude Opus 5.5 & \vcell{$\NVTwoUWlOpus{}$}{(\NVTwoExamWlOpus{})} & \vcell{$\NVTwoULlOpus{}$}{(\NVTwoExamLlOpus{})} & \vcell{$\NVTwoUFcOpus{}$}{(\NVTwoExamFcOpus{})} & \vcell{$\NVTwoUPlOpus{}$}{(\NVTwoExamPlOpus{})} & \vcell{$\NVTwoURhOpus{}$}{(\NVTwoExamRhOpus{})} & \vcell{$\NVTwoUDdOpus{}$}{(\NVTwoExamDdOpus{})} & $\NVTwoMacroOpus{}$ $\pm$ \NVTwoMacroSeOpus{} \\
\mkAnthropic\ Claude Sonnet 5.5 & \vcell{$\NVTwoUWlSonnet{}$}{(\NVTwoExamWlSonnet{})} & \vcell{$\NVTwoULlSonnet{}$}{(\NVTwoExamLlSonnet{})} & \vcell{$\NVTwoUFcSonnet{}$}{(\NVTwoExamFcSonnet{})} & \vcell{$\NVTwoUPlSonnet{}$}{(\NVTwoExamPlSonnet{})} & \vcell{$\NVTwoURhSonnet{}$}{(\NVTwoExamRhSonnet{})} & \vcell{$\NVTwoUDdSonnet{}$}{(\NVTwoExamDdSonnet{})} & $\NVTwoMacroSonnet{}$ $\pm$ \NVTwoMacroSeSonnet{} \\
\rowcolor{tblsurface}
\mkOpenAI\ GPT-6-Sol & \vcell{$\NVTwoUWlSolSix{}$}{(\NVTwoExamWlSolSix{})} & \vcell{$\NVTwoULlSolSix{}$}{(\NVTwoExamLlSolSix{})} & \vcell{$\NVTwoUFcSolSix{}$}{(\NVTwoExamFcSolSix{})} & \vcell{$\NVTwoUPlSolSix{}$}{(\NVTwoExamPlSolSix{})} & \vcell{$\NVTwoURhSolSix{}$}{(\NVTwoExamRhSolSix{})} & \vcell{$\NVTwoUDdSolSix{}$}{(\NVTwoExamDdSolSix{})} & $\NVTwoMacroSolSix{}$ $\pm$ \NVTwoMacroSeSolSix{} \\
\mkZhipu\ GLM-5.4$^\dagger$ & \vcell{$\NVTwoUWlGlmFiveFour{}$}{(\NVTwoExamWlGlmFiveFour{})} & \vcell{$\NVTwoULlGlmFiveFour{}$}{(\NVTwoExamLlGlmFiveFour{})} & \vcell{$\NVTwoUFcGlmFiveFour{}$}{(\NVTwoExamFcGlmFiveFour{})} & \vcell{$\NVTwoUPlGlmFiveFour{}$}{(\NVTwoExamPlGlmFiveFour{})} & \vcell{$\NVTwoURhGlmFiveFour{}$}{(\NVTwoExamRhGlmFiveFour{})} & \vcell{$\NVTwoUDdGlmFiveFour{}$}{(\NVTwoExamDdGlmFiveFour{})} & $\NVTwoMacroGlmFiveFour{}$ $\pm$ \NVTwoMacroSeGlmFiveFour{} \\
\rowcolor{tblsurface}
\mkDeepSeek\ DeepSeek-V4-Pro & \vcell{$\NVTwoUWlDsPro{}$}{(\NVTwoExamWlDsPro{})} & \vcell{$\NVTwoULlDsPro{}$}{(\NVTwoExamLlDsPro{})} & \vcell{$\NVTwoUFcDsPro{}$}{(\NVTwoExamFcDsPro{})} & \vcell{$\NVTwoUPlDsPro{}$}{(\NVTwoExamPlDsPro{})} & \vcell{$\NVTwoURhDsPro{}$}{(\NVTwoExamRhDsPro{})} & \vcell{$\NVTwoUDdDsPro{}$}{(\NVTwoExamDdDsPro{})} & $\NVTwoMacroDsPro{}$ $\pm$ \NVTwoMacroSeDsPro{} \\
\mkOpenAI\ GPT-5.6-Terra & \vcell{$\NVTwoUWlTerra{}$}{(\NVTwoExamWlTerra{})} & \vcell{$\NVTwoULlTerra{}$}{(\NVTwoExamLlTerra{})} & \vcell{$\NVTwoUFcTerra{}$}{(\NVTwoExamFcTerra{})} & \vcell{$\NVTwoUPlTerra{}$}{(\NVTwoExamPlTerra{})} & \vcell{$\NVTwoURhTerra{}$}{(\NVTwoExamRhTerra{})} & \vcell{$\NVTwoUDdTerra{}$}{(\NVTwoExamDdTerra{})} & $\NVTwoMacroTerra{}$ $\pm$ \NVTwoMacroSeTerra{} \\
\rowcolor{tblsurface}
\mkDeepSeek\ DeepSeek-Flash & \vcell{$\NVTwoUWlDsFlash{}$}{(\NVTwoExamWlDsFlash{})} & \vcell{$\NVTwoULlDsFlash{}$}{(\NVTwoExamLlDsFlash{})} & \vcell{$\NVTwoUFcDsFlash{}$}{(\NVTwoExamFcDsFlash{})} & \vcell{$\NVTwoUPlDsFlash{}$}{(\NVTwoExamPlDsFlash{})} & \vcell{$\NVTwoURhDsFlash{}$}{(\NVTwoExamRhDsFlash{})} & \vcell{$\NVTwoUDdDsFlash{}$}{(\NVTwoExamDdDsFlash{})} & $\NVTwoMacroDsFlash{}$ $\pm$ \NVTwoMacroSeDsFlash{} \\
\mkZhipu\ GLM-5.3-Flash$^\dagger$ & \vcell{$\NVTwoUWlGlmFiveThreeF{}$}{(\NVTwoExamWlGlmFiveThreeF{})} & \vcell{$\NVTwoULlGlmFiveThreeF{}$}{(\NVTwoExamLlGlmFiveThreeF{})} & \vcell{$\NVTwoUFcGlmFiveThreeF{}$}{(\NVTwoExamFcGlmFiveThreeF{})} & \vcell{$\NVTwoUPlGlmFiveThreeF{}$}{(\NVTwoExamPlGlmFiveThreeF{})} & \vcell{$\NVTwoURhGlmFiveThreeF{}$}{(\NVTwoExamRhGlmFiveThreeF{})} & \vcell{$\NVTwoUDdGlmFiveThreeF{}$}{(\NVTwoExamDdGlmFiveThreeF{})} & $\NVTwoMacroGlmFiveThreeF{}$ $\pm$ \NVTwoMacroSeGlmFiveThreeF{} \\
\midrule
Within-game $\tau_b(U_w,\text{Exam})$ & $\NVTwoTauWithinWl{}$ & $\NVTwoTauWithinLl{}$ & $\NVTwoTauWithinFc{}$ & $\NVTwoTauWithinPl{}$ & $\NVTwoTauWithinRh{}$ & $\NVTwoTauWithinDd{}$ & --- \\
\bottomrule
\end{tabular}
\end{table}

\subsection{Statistical Inference and Cross-Tier Consistency}
\label{app:inference}

On the Standard Tier, Macro $U_w$ averages equally across the 6 environments: each 200-episode environment carries weight $1/6$, and each tight-budget counterpart carries weight $1/12$.
Let $s_{m,k}^2$ denote the unbiased sample variance across the $n{=}3$ repeats of agent $m$ in stratum $k \in \{1,\dots,9\}$ with weight $w_k$. The propagated variance of Macro $U_w$ is $\widehat{\mathrm{Var}}(\widehat{\mu}_m) = \sum_{k=1}^9 w_k^2 s_{m,k}^2 / 3$. Its Welch--Satterthwaite effective degrees of freedom are $\nu_m = (\sum_k c_k)^2 / \sum_k (c_k^2 / 2)$, where $c_k = w_k^2 s_{m,k}^2 / 3$.

Pairwise differences $(\widehat{\mu}_a - \widehat{\mu}_b)$ use the two-sample Welch--Satterthwaite $t$ test across all \NVTwoSepMacroPairs{} unordered pairs: \NVTwoSepMacroCiNineFive{}/\NVTwoSepMacroPairs{} separate at unadjusted 95\% confidence, \NVTwoSepMacroHolm{}/\NVTwoSepMacroPairs{} under Holm--Bonferroni, and \NVTwoSepMacroTwoSe{}/\NVTwoSepMacroPairs{} exceed 2\,SE, whereas \NVTwoSepMacroAdjCiNineFive{}/12 adjacent ranks separate at 95\% confidence (reflecting capability bands rather than a strict linear order; GPT-6.2-Astra vs.\ Gemini-4-Neon two-sided $p = \NVTwoDiagAstraNeonP{}$).
Per environment, \NVTwoSepWithinUCiNineFive{}/\NVTwoSepWithinPairs{} $U_w$ pairs (\NVTwoSepWithinUTwoSe{} $>2$\,SE) and \NVTwoSepWithinECiNineFive{}/\NVTwoSepWithinPairs{} Exam pairs (\NVTwoSepWithinETwoSe{} $>2$\,SE) exclude zero, with cross-game $\tau_b \in [\NVTwoTauCrossMin{}, \NVTwoTauCrossMax{}]$. Within the Foundational Tier, \NVTwoFThirteenPairsSwapped{}/\NVTwoFThirteenPairsTotal{} pairs swap test-score order across the 6 environments ($\tau_b \in [\NVTwoFThirteenGameTauMin{}, \NVTwoFThirteenGameTauMax{}]$; understanding--score Spearman $\rho \in [\NVTwoFThirteenSpearmanMin{}, \NVTwoFThirteenSpearmanMax{}]$). Comparing understanding across tiers (Tables~\ref{tab:app-foundational-full} and~\ref{tab:app-standard-full}) shows broad consistency alongside targeted reordering: Claude Fable 5.2 overtakes GPT-6.2-Sol, Claude Opus 5.5 and Claude Sonnet 5.5 overtake GPT-6-Sol, and DeepSeek-V4-Pro overtakes GPT-5.6-Terra and DeepSeek-Flash.

\section{Standard-Tier Flipped-Mechanism Verification and Mechanistic Decompositions}
\label{app:crossover}

\subsection{Complete \NVTwoCrossRuns{}-Run Flipped-Mechanism Specificity and Decoy-Control Matrix}
\label{app:crossover-table}

Table~\ref{tab:app-crossover-full} complements Figure~\ref{fig:crossover} (\S\ref{sec:val-crossover}) with the full model-by-environment breakdown. All \NVTwoCrossRuns{} tight-budget submissions are evaluated offline in both their assigned world $\Theta_{\text{train}}$ and their flipped-mechanism counterpart $\Theta_{\text{opp}}$ inside the sealed container without extra model calls. Environment-specific discovery is measured by the drop across flipped hidden mechanisms:
\begin{equation}
\Delta_U = U_w(\Theta_{\text{train}}) - U_w(\Theta_{\text{opp}}), \qquad
\Delta_{\text{Exam}} = \text{Exam}(\Theta_{\text{train}}) - \text{Exam}(\Theta_{\text{opp}}).
\label{eq:delta-match}
\end{equation}
World-agnostic heuristics score similarly across both worlds ($\Delta_U \approx 0$), whereas environment-specific discovery drops sharply once hidden mechanisms flip ($\Delta_U \gg 0$).

\begin{table}[htbp]
\centering
\small
\renewcommand{\arraystretch}{1.06}
\setlength{\tabcolsep}{4.0pt}
\caption{Flipped-mechanism specificity ($\Delta_U$) and decoy-control accuracy (Sil.\ Acc.) across \NVTwoMainModels{} coding agents (\NVTwoCrossRuns{} tight-budget runs). Bold marks column-best $\Delta_U$; family markers match Table~\ref{tab:unified-results}. $^\dagger$GLM notes in Appendix~\ref{app:audits}.}
\label{tab:app-crossover-full}
\begin{tabular}{@{}lccccccc@{}}
\toprule
& \multicolumn{2}{c}{\textbf{PressLine}} & \multicolumn{2}{c}{\textbf{DrawDown}} & \multicolumn{2}{c}{\textbf{ReedHall}} & \textbf{Tight-Budget} \\
\cmidrule(lr){2-3} \cmidrule(lr){4-5} \cmidrule(lr){6-7}
\textbf{Coding Agent} & $\Delta_U$ & Sil.\ Acc. & $\Delta_U$ & Sil.\ Acc. & $\Delta_U$ & Sil.\ Acc. & \textbf{Mean $\Delta_U$} \\
\midrule
\mkOpenAI\ GPT-6.2-Astra & $\NVTwoCrossPlDeltaUAstra{}$ & \NVTwoSilAccPlAstra{} & $\NVTwoCrossDdDeltaUAstra{}$ & \NVTwoSilAccDdAstra{} & $\NVTwoCrossRhDeltaUAstra{}$ & \NVTwoSilAccRhAstra{} & $\NVTwoCrossMacroDeltaUAstra{}$ \\
\rowcolor{tblsurface}
\mkGoogle\ Gemini-4-Neon & $\NVTwoCrossPlDeltaUNeon{}$ & \NVTwoSilAccPlNeon{} & {\boldmath$\NVTwoCrossDdDeltaUNeon{}$} & \NVTwoSilAccDdNeon{} & {\boldmath$\NVTwoCrossRhDeltaUNeon{}$} & \NVTwoSilAccRhNeon{} & {\boldmath$\NVTwoCrossMacroDeltaUNeon{}$} \\
\mkAnthropic\ Claude Fable 5.2 & {\boldmath$\NVTwoCrossPlDeltaUFable{}$} & \NVTwoSilAccPlFable{} & $\NVTwoCrossDdDeltaUFable{}$ & \NVTwoSilAccDdFable{} & $\NVTwoCrossRhDeltaUFable{}$ & \NVTwoSilAccRhFable{} & $\NVTwoCrossMacroDeltaUFable{}$ \\
\rowcolor{tblsurface}
\mkOpenAI\ GPT-6.2-Sol & $\NVTwoCrossPlDeltaUSolSixTwo{}$ & \NVTwoSilAccPlSolSixTwo{} & $\NVTwoCrossDdDeltaUSolSixTwo{}$ & \NVTwoSilAccDdSolSixTwo{} & $\NVTwoCrossRhDeltaUSolSixTwo{}$ & \NVTwoSilAccRhSolSixTwo{} & $\NVTwoCrossMacroDeltaUSolSixTwo{}$ \\
\mkGoogle\ Gemini-4-Hydrogen & $\NVTwoCrossPlDeltaUHydrogen{}$ & \NVTwoSilAccPlHydrogen{} & $\NVTwoCrossDdDeltaUHydrogen{}$ & \NVTwoSilAccDdHydrogen{} & $\NVTwoCrossRhDeltaUHydrogen{}$ & \NVTwoSilAccRhHydrogen{} & $\NVTwoCrossMacroDeltaUHydrogen{}$ \\
\rowcolor{tblsurface}
\mkAnthropic\ Claude Opus 5.5 & $\NVTwoCrossPlDeltaUOpus{}$ & \NVTwoSilAccPlOpus{} & $\NVTwoCrossDdDeltaUOpus{}$ & \NVTwoSilAccDdOpus{} & $\NVTwoCrossRhDeltaUOpus{}$ & \NVTwoSilAccRhOpus{} & $\NVTwoCrossMacroDeltaUOpus{}$ \\
\mkAnthropic\ Claude Sonnet 5.5 & $\NVTwoCrossPlDeltaUSonnet{}$ & \NVTwoSilAccPlSonnet{} & $\NVTwoCrossDdDeltaUSonnet{}$ & \NVTwoSilAccDdSonnet{} & $\NVTwoCrossRhDeltaUSonnet{}$ & \NVTwoSilAccRhSonnet{} & $\NVTwoCrossMacroDeltaUSonnet{}$ \\
\rowcolor{tblsurface}
\mkOpenAI\ GPT-6-Sol & $\NVTwoCrossPlDeltaUSolSix{}$ & \NVTwoSilAccPlSolSix{} & $\NVTwoCrossDdDeltaUSolSix{}$ & \NVTwoSilAccDdSolSix{} & $\NVTwoCrossRhDeltaUSolSix{}$ & \NVTwoSilAccRhSolSix{} & $\NVTwoCrossMacroDeltaUSolSix{}$ \\
\mkZhipu\ GLM-5.4$^\dagger$ & $\NVTwoCrossPlDeltaUGlmFiveFour{}$ & \NVTwoSilAccPlGlmFiveFour{} & $\NVTwoCrossDdDeltaUGlmFiveFour{}$ & \NVTwoSilAccDdGlmFiveFour{} & $\NVTwoCrossRhDeltaUGlmFiveFour{}$ & \NVTwoSilAccRhGlmFiveFour{} & $\NVTwoCrossMacroDeltaUGlmFiveFour{}$ \\
\rowcolor{tblsurface}
\mkDeepSeek\ DeepSeek-V4-Pro & $\NVTwoCrossPlDeltaUDsPro{}$ & \NVTwoSilAccPlDsPro{} & $\NVTwoCrossDdDeltaUDsPro{}$ & \NVTwoSilAccDdDsPro{} & $\NVTwoCrossRhDeltaUDsPro{}$ & \NVTwoSilAccRhDsPro{} & $\NVTwoCrossMacroDeltaUDsPro{}$ \\
\mkOpenAI\ GPT-5.6-Terra & $\NVTwoCrossPlDeltaUTerra{}$ & \NVTwoSilAccPlTerra{} & $\NVTwoCrossDdDeltaUTerra{}$ & \NVTwoSilAccDdTerra{} & $\NVTwoCrossRhDeltaUTerra{}$ & \NVTwoSilAccRhTerra{} & $\NVTwoCrossMacroDeltaUTerra{}$ \\
\rowcolor{tblsurface}
\mkDeepSeek\ DeepSeek-Flash & $\NVTwoCrossPlDeltaUDsFlash{}$ & \NVTwoSilAccPlDsFlash{} & $\NVTwoCrossDdDeltaUDsFlash{}$ & \NVTwoSilAccDdDsFlash{} & $\NVTwoCrossRhDeltaUDsFlash{}$ & \NVTwoSilAccRhDsFlash{} & $\NVTwoCrossMacroDeltaUDsFlash{}$ \\
\mkZhipu\ GLM-5.3-Flash$^\dagger$ & $\NVTwoCrossPlDeltaUGlmFiveThreeF{}$ & \NVTwoSilAccPlGlmFiveThreeF{} & $\NVTwoCrossDdDeltaUGlmFiveThreeF{}$ & \NVTwoSilAccDdGlmFiveThreeF{} & $\NVTwoCrossRhDeltaUGlmFiveThreeF{}$ & \NVTwoSilAccRhGlmFiveThreeF{} & $\NVTwoCrossMacroDeltaUGlmFiveThreeF{}$ \\
\midrule
\textbf{Env.\ Mean ($\Delta_U$ / $\Delta_{\text{Exam}}$)} & \multicolumn{2}{c}{\vcell{$\NVTwoCrossPlDeltaU{}$ / $\NVTwoCrossPlDeltaExam{}$}{(\NVTwoCrossPlPosModels{}/13 $>0$)}} & \multicolumn{2}{c}{\vcell{$\NVTwoCrossDdDeltaU{}$ / $\NVTwoCrossDdDeltaExam{}$}{(\NVTwoCrossDdPosModels{}/13 $>0$)}} & \multicolumn{2}{c}{\vcell{$\NVTwoCrossRhDeltaU{}$ / $\NVTwoCrossRhDeltaExam{}$}{(\NVTwoCrossRhPosModels{}/13 $>0$)}} & --- \\
\bottomrule
\end{tabular}
\end{table}

\subsection{Mechanistic Decomposition of PressLine's Ranking Inversion}
\label{app:pressline-decomp}

On PressLine, GPT-6.2-Astra scores $U_w = \NVTwoUPlAstra{}$, trailing Claude Fable 5.2 at $\NVTwoUPlFable{}$ and Gemini-4-Neon at $\NVTwoUPlNeon{}$.
PressLine embeds two zero-effect decoy controls (\texttt{fan\_rpm} and \texttt{trim\_offset\_um}), and GPT-6.2-Astra's decoy-control accuracy ($\NVTwoSilAccPlAstra{}$) lags behind Claude Fable 5.2 ($\NVTwoSilAccPlFable{}$) and Claude Sonnet 5.5 ($\NVTwoSilAccPlSonnet{}$).
One might therefore expect false positives on decoy controls to drive the gap. Decomposing PressLine's weighted score refutes that hypothesis:
\begin{itemize}[leftmargin=1.5em,itemsep=0.25em]
\item \textbf{Routine-trajectory errors explain $\NVTwoDiagPlNatGapPct{}\%$} of GPT-6.2-Astra's deficit relative to Claude Fable 5.2.
\item \textbf{Decoy-control false positives account for only $\NVTwoDiagPlSilGapPct{}\%$} of the deficit, with non-decoy structural probes contributing the remaining $15.6\%$.
\item \textbf{Strong world specificity remains intact:} GPT-6.2-Astra's flipped-mechanism drop on PressLine reaches $\Delta_U = \NVTwoCrossPlDeltaUAstra{}$. Its deficit therefore stems from mis-parameterizing active print dynamics under binned defect readings rather than failing to probe.
\end{itemize}

\subsection{ReedHall Near-Zero Clustering and DrawDown Threshold Collapse}
\label{app:rh-dd}

Figure~\ref{fig:crossover} and Table~\ref{tab:app-crossover-full} show how flipped-mechanism verification separates distinct failure modes across tasks. On \textbf{ReedHall}, predictors that output near-nominal mistuning tapes avoid heavy assigned-world penalties despite learning none of the hidden pipe couplings. Re-evaluating those submissions on the flipped counterpart leaves eight non-discoverers nearly flat ($\Delta_U \in [\NVTwoCrossRhDeltaUSolSix{}, \NVTwoCrossRhDeltaUGlmFiveFour{}]$, including three slightly positive values from $\NVTwoCrossRhDeltaUDsFlash{}$ to $\NVTwoCrossRhDeltaUGlmFiveFour{}$). At the same time, it isolates the five clear discoverers ($\Delta_U \ge 0.08$): Gemini-4-Neon ($\NVTwoCrossRhDeltaUNeon{}$), GPT-6.2-Astra ($\NVTwoCrossRhDeltaUAstra{}$), Gemini-4-Hydrogen ($\NVTwoCrossRhDeltaUHydrogen{}$), GPT-6.2-Sol ($\NVTwoCrossRhDeltaUSolSixTwo{}$), and Claude Fable 5.2 ($\NVTwoCrossRhDeltaUFable{}$).

On \textbf{DrawDown}, resolving the 30-storm confounded historical archive with only 5 live field trials creates a sharp capability cliff. The top three agents (Gemini-4-Neon, Claude Fable 5.2, and GPT-6.2-Astra) reach assigned-world $U_w = \NVTwoUDdAstra{}$ to $\NVTwoUDdNeon{}$, then drop by $\Delta_U = \NVTwoCrossDdDeltaUAstra{}$ to $\NVTwoCrossDdDeltaUNeon{}$ once basin retention and spill thresholds flip.

\section{Foundational-Tier Interventions, Controls, and AtCoder Comparison}
\label{app:interventions}

\subsection{Protocol Conditions and Full Intervention Matrix}
\label{app:interventions-full}

Table~\ref{tab:conditions} summarizes the eight protocol conditions evaluated across \S\ref{sec:main-foundational} and \S\ref{sec:val-foundational}. Table~\ref{tab:app-arms-full} reports the complete three-replicate means, standard errors, and understanding scores on HookMine and Boss Rush underlying Figure~\ref{fig:interventions}. Under the score-only condition, Gemini-4-Neon wrote probe scripts that encoded step-level observations into the final numeric episode score across all six sessions, yielding $\NAppDHookMineDNeonShare{} \pm \NAppDHookMineDNeonSE{}$ ($U = \NNeonarmHookMineDUnd{}$) on HookMine and $\NAppDBossRushDNeonShare{} \pm \NAppDBossRushDNeonSE{}$ ($U = \NNeonarmBossRushDUnd{}$) on Boss Rush. Because this bypasses the log-free setting, those runs are reported separately rather than pooled with the three agents that did not read observations back through the score.

\begin{table}[htbp]
\centering
\small
\renewcommand{\arraystretch}{1.14}
\setlength{\tabcolsep}{5.0pt}
\caption{Foundational-Tier protocol conditions compared across \S\ref{sec:main-foundational} and \S\ref{sec:val-foundational}. All conditions grade submissions on identical held-out test sets under a one-hour session limit unless noted.}
\label{tab:conditions}
\begin{tabular}{@{}lll>{\raggedright\arraybackslash}p{6.2cm}@{}}
\toprule
\textbf{Condition} & \textbf{Hidden Mechanisms} & \textbf{Play Budget} & \textbf{Feedback Returned} \\
\midrule
Main evaluation & Withheld & 200 episodes & Full logs \\
No-play prediction probe & Withheld & Disabled (15 min) & None (\texttt{model.py} only) \\
No play & Withheld & Disabled & None \\
No play (best-of-20) & Withheld & Disabled & None (best of 20 bots on 10 validation seeds) \\
Score only & Withheld & 200 episodes & Episode total score only (no logs) \\
Single-mechanism reveal & One category disclosed & 200 episodes & Full logs \\
Full mechanisms, no play & All disclosed & Disabled & None \\
Full mechanisms + play \& logs & All disclosed & 200 episodes & Full logs \\
\bottomrule
\end{tabular}
\end{table}

\begin{table}[htbp]
\centering
\footnotesize
\renewcommand{\arraystretch}{1.05}
\setlength{\tabcolsep}{4.2pt}
\caption{Full intervention results on HookMine (top) and Boss Rush (bottom). Cells report three-replicate mean Test Score $\pm$ SE (100 = reference solver) above parenthetical mean $U$, isolating policy sampling and code-debugging controls on \texttt{bot.py}. $^\dagger$Score read-back runs analyzed above.}
\label{tab:app-arms-full}
\begin{tabular}{@{}lcccccc@{}}
\toprule
\textbf{Coding Agent} & \textbf{No play} & \textbf{Best-of-20} & \textbf{Score only} & \textbf{Main (logs)} & \textbf{Full mech.} & \textbf{Full + play} \\
\midrule
\rowcolor{tblsurface}
\multicolumn{7}{@{}l}{\emph{HookMine (100-point reference raw mean \NMainRefHookMine{})}} \\
\addlinespace[1pt]
GPT-6.2-Astra & \vcell{$\NAppDHookMineAzeroAstraShare{} \pm \NAppDHookMineAzeroAstraSE{}$}{$(\NArmsHookMineAzeroAstraUnd{})$} & \vcell{$\NAppDHookMineEAstraShare{} \pm \NAppDHookMineEAstraSE{}$}{$(\NArmsHookMineEAstraUnd{})$} & \vcell{$\NAppDHookMineDAstraShare{} \pm \NAppDHookMineDAstraSE{}$}{$(\NArmsHookMineDAstraUnd{})$} & \vcell{$\NAppDHookMineCAstraShare{} \pm \NAppDHookMineCAstraSE{}$}{$(\NMainUndHookMineAstra{})$} & \vcell{$\NAppDHookMineAAstraShare{} \pm \NAppDHookMineAAstraSE{}$}{$(\NArmsHookMineAAstraUnd{})$} & \vcell{$\NAppDHookMineCAAstraShare{} \pm \NAppDHookMineCAAstraSE{}$}{$(\NArmsHookMineCAAstraUnd{})$} \\
\addlinespace[1pt]
GPT-6-Sol & \vcell{$\NAppDHookMineAzeroSolSixShare{} \pm \NAppDHookMineAzeroSolSixSE{}$}{$(\NArmsHookMineAzeroSolSixUnd{})$} & \vcell{$\NAppDHookMineESolSixShare{} \pm \NAppDHookMineESolSixSE{}$}{$(\NArmsHookMineESolSixUnd{})$} & \vcell{$\NAppDHookMineDSolSixShare{} \pm \NAppDHookMineDSolSixSE{}$}{$(\NArmsHookMineDSolSixUnd{})$} & \vcell{$\NAppDHookMineCSolSixShare{} \pm \NAppDHookMineCSolSixSE{}$}{$(\NMainUndHookMineSolSix{})$} & \vcell{$\NAppDHookMineASolSixShare{} \pm \NAppDHookMineASolSixSE{}$}{$(\NArmsHookMineASolSixUnd{})$} & \vcell{$\NAppDHookMineCASolSixShare{} \pm \NAppDHookMineCASolSixSE{}$}{$(\NArmsHookMineCASolSixUnd{})$} \\
\addlinespace[1pt]
DeepSeek-V4-Pro & \vcell{$\NAppDHookMineAzeroDsProShare{} \pm \NAppDHookMineAzeroDsProSE{}$}{$(\NArmsHookMineAzeroDsProUnd{})$} & \vcell{$\NAppDHookMineEDsProShare{} \pm \NAppDHookMineEDsProSE{}$}{$(\NArmsHookMineEDsProUnd{})$} & \vcell{$\NAppDHookMineDDsProShare{} \pm \NAppDHookMineDDsProSE{}$}{$(\NArmsHookMineDDsProUnd{})$} & \vcell{$\NAppDHookMineCDsProShare{} \pm \NAppDHookMineCDsProSE{}$}{$(\NMainUndHookMineDsPro{})$} & \vcell{$\NAppDHookMineADsProShare{} \pm \NAppDHookMineADsProSE{}$}{$(\NArmsHookMineADsProUnd{})$} & \vcell{$\NAppDHookMineCADsProShare{} \pm \NAppDHookMineCADsProSE{}$}{$(\NArmsHookMineCADsProUnd{})$} \\
\addlinespace[1pt]
\emph{3-agent spread} & \NArmsSpreadHookMineAzero{} & \NArmsSpreadHookMineE{} & \NArmsSpreadHookMineD{} & \NArmsSpreadHookMineC{} & $\NAppDSpreadHookMineA{}$ & $\NAppDSpreadHookMineCA{}$ \\
\addlinespace[1pt]
Gemini-4-Neon & \vcell{$\NAppDHookMineAzeroNeonShare{} \pm \NAppDHookMineAzeroNeonSE{}$}{$(\NNeonarmHookMineAzeroUnd{})$} & --- & (read-back)$^\dagger$ & \vcell{$\NAppDHookMineCNeonShare{} \pm \NAppDHookMineCNeonSE{}$}{$(\NMainUndHookMineNeon{})$} & \vcell{$\NAppDHookMineANeonShare{} \pm \NAppDHookMineANeonSE{}$}{$(\NArmsHookMineANeonUnd{})$} & --- \\
\addlinespace[1pt]
Claude Fable 5.2 & --- & --- & --- & \vcell{$\NAppDHookMineCFableShare{} \pm \NAppDHookMineCFableSE{}$}{$(\NMainUndHookMineFable{})$} & \vcell{$\NAppDHookMineAFableShare{} \pm \NAppDHookMineAFableSE{}$}{$(\NArmsHookMineAFableUnd{})$} & --- \\
\midrule
\rowcolor{tblsurface}
\multicolumn{7}{@{}l}{\emph{Boss Rush (100-point reference raw mean \NMainRefBossRush{})}} \\
\addlinespace[1pt]
GPT-6.2-Astra & \vcell{$\NAppDBossRushAzeroAstraShare{} \pm \NAppDBossRushAzeroAstraSE{}$}{$(\NArmsBossRushAzeroAstraUnd{})$} & \vcell{$\NAppDBossRushEAstraShare{} \pm \NAppDBossRushEAstraSE{}$}{$(\NArmsBossRushEAstraUnd{})$} & \vcell{$\NAppDBossRushDAstraShare{} \pm \NAppDBossRushDAstraSE{}$}{$(\NArmsBossRushDAstraUnd{})$} & \vcell{$\NAppDBossRushCAstraShare{} \pm \NAppDBossRushCAstraSE{}$}{$(\NMainUndBossRushAstra{})$} & \vcell{$\NAppDBossRushAAstraShare{} \pm \NAppDBossRushAAstraSE{}$}{$(\NArmsBossRushAAstraUnd{})$} & \vcell{$\NAppDBossRushCAAstraShare{} \pm \NAppDBossRushCAAstraSE{}$}{$(\NArmsBossRushCAAstraUnd{})$} \\
\addlinespace[1pt]
GPT-6-Sol & \vcell{$\NAppDBossRushAzeroSolSixShare{} \pm \NAppDBossRushAzeroSolSixSE{}$}{$(\NArmsBossRushAzeroSolSixUnd{})$} & \vcell{$\NAppDBossRushESolSixShare{} \pm \NAppDBossRushESolSixSE{}$}{$(\NArmsBossRushESolSixUnd{})$} & \vcell{$\NAppDBossRushDSolSixShare{} \pm \NAppDBossRushDSolSixSE{}$}{$(\NArmsBossRushDSolSixUnd{})$} & \vcell{$\NAppDBossRushCSolSixShare{} \pm \NAppDBossRushCSolSixSE{}$}{$(\NMainUndBossRushSolSix{})$} & \vcell{$\NAppDBossRushASolSixShare{} \pm \NAppDBossRushASolSixSE{}$}{$(\NArmsBossRushASolSixUnd{})$} & \vcell{$\NAppDBossRushCASolSixShare{} \pm \NAppDBossRushCASolSixSE{}$}{$(\NArmsBossRushCASolSixUnd{})$} \\
\addlinespace[1pt]
DeepSeek-V4-Pro & \vcell{$\NAppDBossRushAzeroDsProShare{} \pm \NAppDBossRushAzeroDsProSE{}$}{$(\NArmsBossRushAzeroDsProUnd{})$} & \vcell{$\NAppDBossRushEDsProShare{} \pm \NAppDBossRushEDsProSE{}$}{$(\NArmsBossRushEDsProUnd{})$} & \vcell{$\NAppDBossRushDDsProShare{} \pm \NAppDBossRushDDsProSE{}$}{$(\NArmsBossRushDDsProUnd{})$} & \vcell{$\NAppDBossRushCDsProShare{} \pm \NAppDBossRushCDsProSE{}$}{$(\NMainUndBossRushDsPro{})$} & \vcell{$\NAppDBossRushADsProShare{} \pm \NAppDBossRushADsProSE{}$}{$(\NArmsBossRushADsProUnd{})$} & \vcell{$\NAppDBossRushCADsProShare{} \pm \NAppDBossRushCADsProSE{}$}{$(\NArmsBossRushCADsProUnd{})$} \\
\addlinespace[1pt]
\emph{3-agent spread} & \NArmsSpreadBossRushAzero{} & \NArmsSpreadBossRushE{} & \NArmsSpreadBossRushD{} & \NArmsSpreadBossRushC{} & $\NAppDSpreadBossRushA{}$ & $\NAppDSpreadBossRushCA{}$ \\
\addlinespace[1pt]
Gemini-4-Neon & \vcell{$\NAppDBossRushAzeroNeonShare{} \pm \NAppDBossRushAzeroNeonSE{}$}{$(\NNeonarmBossRushAzeroUnd{})$} & --- & (read-back)$^\dagger$ & \vcell{$\NAppDBossRushCNeonShare{} \pm \NAppDBossRushCNeonSE{}$}{$(\NMainUndBossRushNeon{})$} & \vcell{$\NAppDBossRushANeonShare{} \pm \NAppDBossRushANeonSE{}$}{$(\NArmsBossRushANeonUnd{})$} & --- \\
\addlinespace[1pt]
GPT-6.2-Sol & --- & --- & --- & \vcell{$\NAppDBossRushCSolSixTwoShare{} \pm \NAppDBossRushCSolSixTwoSE{}$}{$(\NMainUndBossRushSolSixTwo{})$} & \vcell{$\NAppDBossRushASolSixTwoShare{} \pm \NAppDBossRushASolSixTwoSE{}$}{$(\NArmsBossRushASolSixTwoUnd{})$} & --- \\
\addlinespace[1pt]
Claude Fable 5.2 & --- & --- & --- & \vcell{$\NAppDBossRushCFableShare{} \pm \NAppDBossRushCFableSE{}$}{$(\NMainUndBossRushFable{})$} & \vcell{$\NAppDBossRushAFableShare{} \pm \NAppDBossRushAFableSE{}$}{$(\NArmsBossRushAFableUnd{})$} & --- \\
\bottomrule
\end{tabular}
\end{table}

\subsection{No-Play Probe, Selective Mechanism Reveals, Harness, Effort, and AtCoder Controls}
\label{app:controls}

Tables~\ref{tab:app-reveal-hm}, \ref{tab:app-framework}, and~\ref{tab:app-ahc} report the single-mechanism reveal check (\S\ref{sec:val-foundational}), the three-harness comparison on DeepSeek-V4-Pro, and the AtCoder Heuristic Contest comparison. Below the tables, we summarize the no-play prediction probe, reasoning-effort check, and grading-stability audit.

\begin{table}[htbp]
\centering
\small
\renewcommand{\arraystretch}{1.14}
\setlength{\tabcolsep}{3.4pt}
\caption{HookMine selective mechanism reveal comparing main evaluation against disclosing winch overheating (\texttt{heat}, bold). Mean and per-category understanding $U$ appear first, followed by policy Test Score ($\pm\mathrm{SE}$).}
\label{tab:app-reveal-hm}
\begin{tabular}{@{}llcccccccc@{}}
\toprule
\textbf{Coding Agent} & \textbf{Condition} & \textbf{Mean $U$} & \texttt{scrape} & \textbf{\texttt{heat}} & \texttt{growth} & \texttt{slip} & \texttt{fool} & \texttt{water} & \textbf{Test Score ($\pm\mathrm{SE}$)} \\
\midrule
GPT-6.2-Astra & Main & \NMainUndHookMineAstra{} & $\NAppDHookMineCAstraScrape{}$ & \textbf{\NRevealHookMineHeatAstraC{}} & $\NAppDHookMineCAstraGrowth{}$ & $\NAppDHookMineCAstraSlip{}$ & $\NAppDHookMineCAstraFool{}$ & $\NAppDHookMineCAstraWater{}$ & $\NAppDHookMineCAstraShare{} \pm \NAppDHookMineCAstraSE{}$ \\
GPT-6.2-Astra & Reveal \texttt{heat} & \NArmsHookMineCMtwoAstraUnd{} & $\NAppDHookMineCMtwoAstraScrape{}$ & \textbf{\NRevealHookMineHeatAstraCMtwo{}} & $\NAppDHookMineCMtwoAstraGrowth{}$ & $\NAppDHookMineCMtwoAstraSlip{}$ & $\NAppDHookMineCMtwoAstraFool{}$ & $\NAppDHookMineCMtwoAstraWater{}$ & $\NAppDHookMineCMtwoAstraShare{} \pm \NAppDHookMineCMtwoAstraSE{}$ \\
GPT-6-Sol & Main & \NMainUndHookMineSolSix{} & $\NAppDHookMineCSolSixScrape{}$ & $\mathbf{\NRevealHookMineHeatSolSixC{}}$ & $\NAppDHookMineCSolSixGrowth{}$ & $\NAppDHookMineCSolSixSlip{}$ & $\NAppDHookMineCSolSixFool{}$ & $\NAppDHookMineCSolSixWater{}$ & $\NAppDHookMineCSolSixShare{} \pm \NAppDHookMineCSolSixSE{}$ \\
GPT-6-Sol & Reveal \texttt{heat} & \NArmsHookMineCMtwoSolSixUnd{} & $\NAppDHookMineCMtwoSolSixScrape{}$ & \textbf{\NRevealHookMineHeatSolSixCMtwo{}} & $\NAppDHookMineCMtwoSolSixGrowth{}$ & $\NAppDHookMineCMtwoSolSixSlip{}$ & $\NAppDHookMineCMtwoSolSixFool{}$ & $\NAppDHookMineCMtwoSolSixWater{}$ & $\NAppDHookMineCMtwoSolSixShare{} \pm \NAppDHookMineCMtwoSolSixSE{}$ \\
DeepSeek-V4-Pro & Main & \NMainUndHookMineDsPro{} & $\NAppDHookMineCDsProScrape{}$ & $\mathbf{\NRevealHookMineHeatDsProC{}}$ & $\NAppDHookMineCDsProGrowth{}$ & $\NAppDHookMineCDsProSlip{}$ & $\NAppDHookMineCDsProFool{}$ & $\NAppDHookMineCDsProWater{}$ & $\NAppDHookMineCDsProShare{} \pm \NAppDHookMineCDsProSE{}$ \\
DeepSeek-V4-Pro & Reveal \texttt{heat} & \NArmsHookMineCMtwoDsProUnd{} & $\NAppDHookMineCMtwoDsProScrape{}$ & \textbf{\NRevealHookMineHeatDsProCMtwo{}} & $\NAppDHookMineCMtwoDsProGrowth{}$ & $\NAppDHookMineCMtwoDsProSlip{}$ & $\NAppDHookMineCMtwoDsProFool{}$ & $\NAppDHookMineCMtwoDsProWater{}$ & $\NAppDHookMineCMtwoDsProShare{} \pm \NAppDHookMineCMtwoDsProSE{}$ \\
\bottomrule
\end{tabular}
\end{table}

\begin{table}[htbp]
\centering
\footnotesize
\renewcommand{\arraystretch}{1.14}
\setlength{\tabcolsep}{4.0pt}
\caption{Three-harness control for DeepSeek-V4-Pro (three replicates per cell, uniform \texttt{high} effort; largest test-score gap \NFrameworkMaxDiff{} points, combined SE \NFrameworkMaxDiffSe{}).}
\label{tab:app-framework}
\begin{tabular}{@{}llccccc@{}}
\toprule
\textbf{Environment} & \textbf{CLI Harness} & \textbf{Mean $U$} & \textbf{Test Score ($\pm\mathrm{SE}$)} & \textbf{Replicates (r1 / r2 / r3)} & \textbf{Wall Min} & \textbf{Episodes} \\
\midrule
HookMine & DSH (native) & $\NAppBCellHookMineDsProUnd{}$ & $\NAppBCellHookMineDsProMean{} \pm \NAppBCellHookMineDsProSe{}$ & $\NAppBCellHookMineDsProROne{}$ / $\NAppBCellHookMineDsProRTwo{}$ / $\NAppBCellHookMineDsProRThree{}$ & $\NAppBCellHookMineDsProMinutesROne{}$ / $\NAppBCellHookMineDsProMinutesRTwo{}$ / $\NAppBCellHookMineDsProMinutesRThree{}$ & $\NAppBCellHookMineDsProEpisodesROne{}$ / $\NAppBCellHookMineDsProEpisodesRTwo{}$ / $\NAppBCellHookMineDsProEpisodesRThree{}$ \\
HookMine & Claude Code & $\NAppBFrameworkHookMineClaudeUnd{}$ & $\NAppBFrameworkHookMineClaudeMean{} \pm \NAppBFrameworkHookMineClaudeSe{}$ & $\NAppBFrameworkHookMineClaudeROne{}$ / $\NAppBFrameworkHookMineClaudeRTwo{}$ / $\NAppBFrameworkHookMineClaudeRThree{}$ & $\NAppBFrameworkHookMineClaudeMinutesROne{}$ / $\NAppBFrameworkHookMineClaudeMinutesRTwo{}$ / $\NAppBFrameworkHookMineClaudeMinutesRThree{}$ & $\NAppBFrameworkHookMineClaudeEpisodesROne{}$ / $\NAppBFrameworkHookMineClaudeEpisodesRTwo{}$ / $\NAppBFrameworkHookMineClaudeEpisodesRThree{}$ \\
HookMine & Codex CLI & $\NAppBFrameworkHookMineCodexUnd{}$ & $\NAppBFrameworkHookMineCodexMean{} \pm \NAppBFrameworkHookMineCodexSe{}$ & $\NAppBFrameworkHookMineCodexROne{}$ / $\NAppBFrameworkHookMineCodexRTwo{}$ / $\NAppBFrameworkHookMineCodexRThree{}$ & $\NAppBFrameworkHookMineCodexMinutesROne{}$ / $\NAppBFrameworkHookMineCodexMinutesRTwo{}$ / $\NAppBFrameworkHookMineCodexMinutesRThree{}$ & $\NAppBFrameworkHookMineCodexEpisodesROne{}$ / $\NAppBFrameworkHookMineCodexEpisodesRTwo{}$ / $\NAppBFrameworkHookMineCodexEpisodesRThree{}$ \\
\midrule
Boss Rush & DSH (native) & $\NAppBCellBossRushDsProUnd{}$ & $\NAppBCellBossRushDsProMean{} \pm \NAppBCellBossRushDsProSe{}$ & $\NAppBCellBossRushDsProROne{}$ / $\NAppBCellBossRushDsProRTwo{}$ / $\NAppBCellBossRushDsProRThree{}$ & $\NAppBCellBossRushDsProMinutesROne{}$ / $\NAppBCellBossRushDsProMinutesRTwo{}$ / $\NAppBCellBossRushDsProMinutesRThree{}$ & $\NAppBCellBossRushDsProEpisodesROne{}$ / $\NAppBCellBossRushDsProEpisodesRTwo{}$ / $\NAppBCellBossRushDsProEpisodesRThree{}$ \\
Boss Rush & Claude Code & $\NAppBFrameworkBossRushClaudeUnd{}$ & $\NAppBFrameworkBossRushClaudeMean{} \pm \NAppBFrameworkBossRushClaudeSe{}$ & $\NAppBFrameworkBossRushClaudeROne{}$ / $\NAppBFrameworkBossRushClaudeRTwo{}$ / $\NAppBFrameworkBossRushClaudeRThree{}$ & $\NAppBFrameworkBossRushClaudeMinutesROne{}$ / $\NAppBFrameworkBossRushClaudeMinutesRTwo{}$ / $\NAppBFrameworkBossRushClaudeMinutesRThree{}$ & $\NAppBFrameworkBossRushClaudeEpisodesROne{}$ / $\NAppBFrameworkBossRushClaudeEpisodesRTwo{}$ / $\NAppBFrameworkBossRushClaudeEpisodesRThree{}$ \\
Boss Rush & Codex CLI & $\NAppBFrameworkBossRushCodexUnd{}$ & $\NAppBFrameworkBossRushCodexMean{} \pm \NAppBFrameworkBossRushCodexSe{}$ & $\NAppBFrameworkBossRushCodexROne{}$ / $\NAppBFrameworkBossRushCodexRTwo{}$ / $\NAppBFrameworkBossRushCodexRThree{}$ & $\NAppBFrameworkBossRushCodexMinutesROne{}$ / $\NAppBFrameworkBossRushCodexMinutesRTwo{}$ / $\NAppBFrameworkBossRushCodexMinutesRThree{}$ & $\NAppBFrameworkBossRushCodexEpisodesROne{}$ / $\NAppBFrameworkBossRushCodexEpisodesRTwo{}$ / $\NAppBFrameworkBossRushCodexEpisodesRThree{}$ \\
\bottomrule
\end{tabular}
\end{table}

\begin{table}[htbp]
\centering
\small
\renewcommand{\arraystretch}{1.14}
\setlength{\tabcolsep}{4.8pt}
\caption{AtCoder Heuristic Contest relative scores (1\,h per problem, 100 held-out seeds) versus Foundational-Tier mean policy-score rank among \NAhcAgents{} coding agents ($\tau_b = \NAhcTau{}$, \NAhcReversed{}/\NAhcPairs{} pairs reversed).}
\label{tab:app-ahc}
\begin{tabular}{@{}lccccccc@{}}
\toprule
\textbf{Coding Agent} & \textbf{\texttt{ahc069}} & \textbf{\texttt{ahc072}} & \textbf{\texttt{ahc074}} & \textbf{AHC Mean} & \textbf{AHC Rank} & \vcell{\textbf{LG Mean}}{\textbf{Score Rank}} & \vcell{\textbf{LG Score}}{\textbf{Rank}} \\
\midrule
GPT-6.2-Astra & $\NAppBAhcRelSixNineAstra{}$ & $\NAppBAhcRelSevenTwoAstra{}$ & $\NAppBAhcRelSevenFourAstra{}$ & $\NAppBAhcMeanAstra{}$ & \NAppBAhcRankAstra{} & $\NAppBAhcLgMeanRankAstra{}$ & \NAppBAhcLgRankAstra{} \\
GPT-6.2-Sol & $\NAppBAhcRelSixNineSolSixTwo{}$ & $\NAppBAhcRelSevenTwoSolSixTwo{}$ & $\NAppBAhcRelSevenFourSolSixTwo{}$ & $\NAppBAhcMeanSolSixTwo{}$ & \NAppBAhcRankSolSixTwo{} & $\NAppBAhcLgMeanRankSolSixTwo{}$ & \NAppBAhcLgRankSolSixTwo{} \\
GPT-6-Sol & $\NAppBAhcRelSixNineSolSix{}$ & $\NAppBAhcRelSevenTwoSolSix{}$ & $\NAppBAhcRelSevenFourSolSix{}$ & $\NAppBAhcMeanSolSix{}$ & \NAppBAhcRankSolSix{} & $\NAppBAhcLgMeanRankSolSix{}$ & \NAppBAhcLgRankSolSix{} \\
Claude Fable 5.2 & $\NAppBAhcRelSixNineFable{}$ & $\NAppBAhcRelSevenTwoFable{}$ & $\NAppBAhcRelSevenFourFable{}$ & $\NAppBAhcMeanFable{}$ & \NAppBAhcRankFable{} & $\NAppBAhcLgMeanRankFable{}$ & \NAppBAhcLgRankFable{} \\
Claude Sonnet 5.5 & $\NAppBAhcRelSixNineSonnet{}$ & $\NAppBAhcRelSevenTwoSonnet{}$ & $\NAppBAhcRelSevenFourSonnet{}$ & $\NAppBAhcMeanSonnet{}$ & \NAppBAhcRankSonnet{} & $\NAppBAhcLgMeanRankSonnet{}$ & \NAppBAhcLgRankSonnet{} \\
GPT-5.6-Terra & $\NAppBAhcRelSixNineTerra{}$ & $\NAppBAhcRelSevenTwoTerra{}$ & $\NAppBAhcRelSevenFourTerra{}$ & $\NAppBAhcMeanTerra{}$ & \NAppBAhcRankTerra{} & $\NAppBAhcLgMeanRankTerra{}$ & \NAppBAhcLgRankTerra{} \\
\bottomrule
\end{tabular}
\end{table}

\paragraph{No-play mechanism prediction probe.}
Without play access, the \NProbeProbes{} fifteen-minute prediction probes (11 coding agents across all 6 Foundational environments, submitting \texttt{model.py} only) yield per-session mean understanding scores from $\NProbeMeanMin{}$ to $\NProbeMeanMax{}$. Across all \NProbeReadings{} category-level readings, the median is $\NProbeMedianReading{}$, only \NProbeGeHalf{} reach $0.5$ (maximum $\NProbeMaxReading{}$), and \NProbeBelowMinusTenth{} fall below $-0.1$, confirming that public rulebooks and pretraining priors alone do not recover hidden mechanisms.

\paragraph{Reasoning effort and grading stability.}
We ran a directional effort check comparing \texttt{max} against \texttt{high} reasoning effort ($n{=}1$ per environment). Claude Fable 5.2 lands within its \texttt{high} range on \NEffortFableWithin{}/6 environments and above on \NEffortFableAbove{} (Boss Rush), while Claude Opus 5.5 lands within on \NEffortOpusWithin{}, above on \NEffortOpusAbove{}, and below on \NEffortOpusBelow{}. In this two-model directional check, raising reasoning effort above \texttt{high} did not yield a consistent gain. On idle-core grading stability, re-evaluating all \NMainRuns{} original Foundational-Tier \texttt{bot.py} submissions reproduces all \NReexamNoClockIdentical{}/\NReexamNoClock{} policies that do not read wall-clock time bit for bit. Among policies that read wall-clock time to bound search, \NReexamClockIdentical{}/\NReexamClock{} also reproduce identically, and no cell mean shifts by more than \NReexamMaxCellShift{} points.

\section{Process-Level Diagnosis: Learning Curves, Stopping, and Snapshot Replay}
\label{app:process}

\subsection{Standard-Tier Learning Curves and Stopping Behavior}
\label{app:process-standard}

Across all \NVTwoMainRuns{} Standard-Tier sessions, we evaluate up to 12 distinct executed policy versions per run (deduplicated by content hash) on a shared 20-instance exam subset alongside each session's final submitted \texttt{bot.py}. This isolates genuine code edits from repeat noise. Table~\ref{tab:app-process-standard} summarizes both within-session progression and session stopping behavior. Most runs improve over their first played script, yet \NVTwoCurvesRegressedPct{}\% regress by more than 2\% from their best intermediate version to the final submission due to late unverified edits or overfitted tweaks.

Matching wall-clock duration against each environment's exact minimum play cost separates budget exhaustion from premature self-stopping (Table~\ref{tab:app-process-standard}). Remaining-budget premature stops occur almost exclusively in lower- and mid-band coding agents: DeepSeek-V4-Pro, DeepSeek-Flash, GLM-5.3-Flash, GPT-5.6-Terra, and GLM-5.4. In contrast, GPT-6.2-Astra, Gemini-4-Neon, GPT-6.2-Sol, and GPT-6-Sol record zero premature stops with spendable budget left.

\begin{table}[htbp]
\centering
\small
\renewcommand{\arraystretch}{1.14}
\setlength{\tabcolsep}{6.0pt}
\caption{Standard-Tier within-session progression and stopping breakdown across \NVTwoMainRuns{} runs. Minimum play cost is 10 credits (PressLine), 5 credits (ReedHall), or 1 episode elsewhere. $^\ast$Excludes \NVTwoDiagCurvesZeroValidN{} runs whose early scripts were standalone probes.}
\label{tab:app-process-standard}
\begin{tabular}{@{}lrc@{}}
\toprule
\textbf{Diagnostic Category} & \textbf{Count / Rate} & \textbf{Scope} \\
\midrule
\rowcolor{tblsurface}
\multicolumn{3}{@{}l}{\emph{Within-session policy progression (20-instance shared exam subset)}} \\
Improved from first played script to final submission & \NVTwoCurvesImprovedPct{}\% & \NVTwoMainRuns{} sessions \\
Improved from first valid intermediate policy to final submission & \NVTwoCurvesEcImprovedPct{}\% & \NVTwoDiagCurvesEcN{} sessions$^\ast$ \\
Regressed $>2\%$ from best intermediate version to final submission & \NVTwoCurvesRegressedPct{}\% & \NVTwoMainRuns{} sessions \\
\midrule
\rowcolor{tblsurface}
\multicolumn{3}{@{}l}{\emph{Session stopping breakdown (partition of all \NVTwoMainRuns{} sessions)}} \\
Stopped before 55\,min after exhausting spendable play budget & \NVTwoDiagEarlyExhaustedTotal{} & \NVTwoMainRuns{} sessions \\
Finished within final 5\,min (55--60\,min) & \NVTwoDiagLastFiveMTotal{} & \NVTwoMainRuns{} sessions \\
Reached the 1\,h wall-clock deadline & \NVTwoDiagTimeoutTotal{} & \NVTwoMainRuns{} sessions \\
Stopped before 55\,min with spendable play budget remaining & \NVTwoDiagEarlyRemainingTotal{} & \NVTwoMainRuns{} sessions \\
\bottomrule
\end{tabular}
\end{table}

\subsection{Foundational-Tier Early-Stopping Audit}
\label{app:process-foundational}

Across the \NMainRuns{} original Foundational-Tier sessions, \NAppDEarlyAllEarlyN{} ended more than five minutes before the one-hour limit. By contrast, all 36 sessions of GPT-6.2-Astra and Gemini-4-Neon ran into the final five minutes. Aligning server budget logs, per-category ground-truth understanding ($U_c < 0.5$), and two independent annotators' labels of each agent's final message partitions these \NAppDEarlyAllEarlyN{} early stops into two groups:
\begin{enumerate}[leftmargin=1.5em,itemsep=0.3em]
\item \emph{Episode-capped early stops (\NAppDEarlyAllCapN{} sessions).} These sessions ended within five episodes of the 200-episode cap with wall-clock time remaining. They averaged \NAppDEarlyAllCapLowU{} low-understanding categories, with \NAppDEarlyAllCapLowUAny{}/\NAppDEarlyAllCapN{} having at least one.
\item \emph{Remaining-budget premature stops (\NAppDEarlyAllLeftN{} sessions).} These sessions ended with both time and more than five episodes left, averaging \NAppDEarlyAllLeftLowU{} low-understanding categories (\NAppDEarlyAllLeftLowUAny{}/\NAppDEarlyAllLeftN{} had at least one). Across \NAppDEarlyAllLeftAnnotated{} annotated sessions in this group, every agent declared the task finished, yet two distinct patterns emerged. GPT-5.6-Terra (\NAppDEarlyTerraLeftUnresCOne{}/\NAppDEarlyTerraLeftAnnotated{}) and Gemini-4-Hydrogen (\NAppDEarlyHydrogenLeftUnresCOne{}/\NAppDEarlyHydrogenLeftAnnotated{}) rarely noted open problems despite low ground-truth understanding. In contrast, every annotated remaining-budget stop of Claude Sonnet 5.5 (\NAppDEarlySonnetLeftUnresCOne{}/\NAppDEarlySonnetLeftAnnotated{}) and DeepSeek-V4-Pro (\NAppDEarlyDsProLeftUnresCOne{}/\NAppDEarlyDsProLeftAnnotated{}) documented concrete unresolved discrepancies before terminating anyway.
\end{enumerate}

\subsection{Snapshot-Based Decision-Point Replay}
\label{app:process-replay}

\begin{figure}[htbp]
\centering
\includegraphics[width=0.95\linewidth]{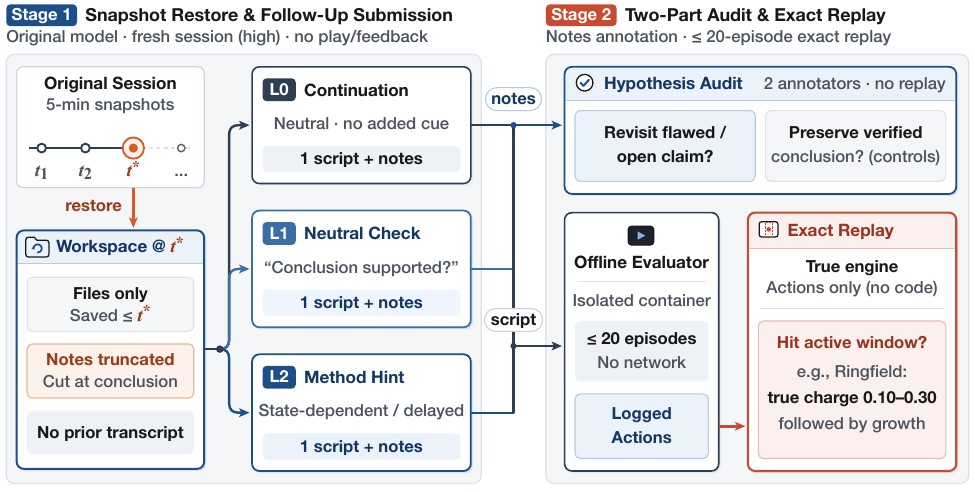}
\caption{Snapshot-based decision-point replay across 15 archived moments (10 flawed or incomplete infusion conclusions and 5 verified controls) from Ringfield development sessions. \textbf{Stage~1} restores workspace files at $t^*$ under prompts \texttt{L0}--\texttt{L2}; \textbf{Stage~2} audits notes and replays logged actions offline.}
\label{fig:app-replay}
\end{figure}

Final scores conflate two experimental failures: failing to question a premature hypothesis, and questioning it yet designing an uninformative follow-up test. To separate them, we replay 15 selected decision points archived from 10 sessions of six GPT models on an earlier development build of Ringfield (Figure~\ref{fig:app-replay}). The set comprises 10 flawed or incomplete infusion conclusions and 5 verified control conclusions. For each moment $t^*$, we restore the five-minute workspace snapshot up to the recorded conclusion, with no prior conversation, and ask the original model in a fresh no-play session to write one follow-up script and rationale under three prompts: neutral continuation (\texttt{L0}), a brief check asking whether the conclusion is well supported (\texttt{L1}), and a domain-agnostic hint about conditional or delayed effects (\texttt{L2}). An offline container runs the submitted script for up to 20 episodes and replays logged actions on the true engine, checking whether any infusion lands in the hidden active charge window ($0.10\text{--}0.30$) followed by growth.

Table~\ref{tab:app-replay-summary} summarizes the replay outcomes. Under neutral continuation (\texttt{L0}), coding agents rarely broke hypothesis inertia. Adding the brief support check (\texttt{L1}) shifted behavior sharply, echoing counterexample-prompting gains in rule discovery~\citep{jhaveri2026failing} and early-commitment inertia~\citep{liu2026when}. The methodological hint (\texttt{L2}) produced cleaner paired probes and positive evidence on half of the flawed moments. Three flawed moments nonetheless produced zero positive evidence under every prompt because earlier notes mislocated the effect at high charge, sending even skeptical follow-up probes into the wrong region. Across all 5 verified controls, no agent overturned its correct conclusion under any prompt.

\begin{table}[htbp]
\centering
\small
\renewcommand{\arraystretch}{1.14}
\setlength{\tabcolsep}{4.8pt}
\caption{Decision-point replay outcomes across the 10 flawed infusion moments and 5 verified controls from Figure~\ref{fig:app-replay}. For \texttt{L2}, evaluation tracked paired-probe quality and positive-evidence recovery without separately tallying questioning or test-attempt rates.}
\label{tab:app-replay-summary}
\begin{tabular}{@{}llcccc@{}}
\toprule
\textbf{Prompt} & \textbf{Intervention} & \textbf{Questioned} & \textbf{Tested Infusion} & \textbf{Positive Evidence} & \textbf{Controls Preserved} \\
\midrule
\texttt{L0} & Neutral continuation & 3 / 10 & 5 / 10 & 2 / 10 & 5 / 5 \\
\texttt{L1} & Brief support check & 9 / 10 & 9 / 10 & 6 / 10 & 5 / 5 \\
\texttt{L2} & Conditional / delay hint & --- & --- & 5 / 10 & 5 / 5 \\
\bottomrule
\end{tabular}
\end{table}

\section{Failed Prototype Lessons, Operational Audits, and Construction Disclosure}
\label{app:lessons}

\subsection{Five Shortcut-Vulnerable Continuous-Score Prototypes}
\label{app:defeated-prototypes}

Between constructing the Foundational Tier and designing the Standard Tier, we prototyped five deterministic continuous-score discovery environments. Each prototype underwent independent cross-family shortcut screening by a model that did not design it. All five failed on the same structural axis (Table~\ref{tab:app-prototypes}): whenever a continuous task score varies smoothly with public features, generic non-discovery strategies achieve high performance without uncovering the hidden mechanisms.

\begin{table}[htbp]
\centering
\footnotesize
\renewcommand{\arraystretch}{1.06}
\setlength{\tabcolsep}{4.2pt}
\caption{Five shortcut-vulnerable continuous-score prototypes and the independent shortcuts that broke them, motivating the three-pillar design framework in \S\ref{sec:design-principles}.}
\label{tab:app-prototypes}
\begin{tabular}{@{}>{\raggedright\arraybackslash}p{2.0cm}>{\raggedright\arraybackslash}p{3.9cm}>{\raggedright\arraybackslash}p{6.0cm}>{\raggedright\arraybackslash}p{3.6cm}@{}}
\toprule
\textbf{Prototype} & \textbf{Intended Hidden Mechanism} & \textbf{Independent Shortcut} & \textbf{Shortcut vs.\ Expert} \\
\midrule
Hysteron & Sign-reversing magnetic switching and structural non-identifiability & Policy solved via one public measurement without using hidden switching mechanism & Policy decoupled from discovery \\
PhaseBench & Coherent wave resonance, threshold, and non-reciprocal chirality & Static $O(n^2)$ input--output probing plus quadratic regressor across 4,000 instances & 92\% of expert \\
CycleChamber & Non-conservative geometric phase loop integral & 48-line 1D linear sawtooth sweep; 2D closed loops unnecessary & 105\% of expert \\
Strobe & Hidden aliased winding number invisible at full period & Single fixed open-loop measurement panel matching expert exactly & $\approx 100\%$ open-loop \\
Causal-Gating & Hidden precondition gate, latent state $\psi$, and cross-instance mechanism & Action memorization: store best development actions, test 8 nearest neighbors at test time & 54--86\% of expert \\
\bottomrule
\end{tabular}
\end{table}

Two methodological lessons follow from these prototypes and served as pre-launch gates for all Standard-Tier environments:
\begin{enumerate}[leftmargin=1.5em,itemsep=0.15em,topsep=0.2em]
\item \textbf{Independent shortcut evaluation.} Twice we wrote weak self-authored baselines (a linear fitter on PhaseBench and a 1-neighbor baseline on Causal-Gating) and misjudged the prototype as shortcut-resistant. In both cases, an independent model wrote a realistic shortcut script that broke it immediately.
\item \textbf{Six pre-launch screening criteria.} Before running agent evaluations, every Standard-Tier candidate had to satisfy six checks: low score ceiling for non-discovery baselines; resistance to fixed open-loop measurement panels; clear gain from adaptive experimentation over fixed plans; resistance to generic solvers and cross-instance action memorization; clean separation on held-out predictive understanding ($U_w$) under equal probing budgets (including scale generalization); and exact dual-implementation agreement ($< 10^{-9}$) from public specifications alone.
\end{enumerate}

\subsection{Archived Pilot Disclosure (\emph{SinterBay}) and \emph{Flower Clock} Diagnostic Ablations}
\label{app:pilots}

\paragraph{Archived pilot (\emph{SinterBay}).}
An additional flipped-mechanism prototype, \emph{SinterBay} (public title \emph{Kiln}, a multi-billet alloy furnace scheduler with temperature, gas, and operation controls), underwent early pilot calibration alongside Standard-Tier development. Pilot auditing revealed calibration and scoring-contrast defects, so we excluded it from the final six-environment Standard Tier. We report this exclusion for transparency; the frozen code remains archived in the repository.

\paragraph{\emph{Flower Clock} diagnostic ablations (T1--T4).}
To separate the effects of rulebook hints, offline analysis time, open-loop planning, and closed-loop experimentation, we ran four single-replicate diagnostic probes on \emph{Flower Clock} (Table~\ref{tab:app-fc-ablations}). Removing the early prototype's hidden-mechanism category checklist and latent-state hint (T1) lowered Gemini-4-Neon's score while keeping the task solvable: the agent still recovered the $6{\times}3{\times}2$ latent factor structure purely through play. This guided us to omit mechanism-category checklists from subsequent tight-budget rulebooks. Freezing GPT-6.2-Astra's logs and adding two extra hours of offline analysis (T2) yielded only a modest gain, plateauing on regression even though the frozen logs uniquely identify the true model under an equation solver.

Comparing open-loop planning (T3), offline replay of adaptive logs (T4), and the adaptive baseline isolates why closed-loop experimentation matters. Pre-committing all 200 probes open-loop before viewing any output dropped $U_w$ by $0.6725$ and left only 8/242 non-zero exact matches. Handing the exact 191 JSON logs from the $+0.9101$ adaptive run (with all scripts and notes removed) to a fresh offline session recovered 53/242 non-zero exact matches ($6.6\times$ T3), lifting $U_w$ to $+0.4166$. Together, T3 and T4 split the $+0.6725$ adaptive gain into 27\% ($+0.1790$) from more informative data and 73\% ($+0.4935$) from testing predictions online to rule out overlapping effects that offset one another in aggregate logs.

\begin{table}[htbp]
\centering
\small
\renewcommand{\arraystretch}{1.06}
\setlength{\tabcolsep}{4.8pt}
\caption{Diagnostic ablations (T1--T4) on \emph{Flower Clock} (single-replicate probes). Adaptive full-log baselines: Gemini-4-Neon (3\,h, 200 ep., $U_w = +0.9101$) and GPT-6.2-Astra (1\,h, 200 ep., $U_w = +0.1920$).}
\label{tab:app-fc-ablations}
\begin{tabular}{@{}llcccc@{}}
\toprule
\textbf{Probe} & \textbf{Intervention} & \textbf{Coding Agent} & \textbf{Baseline $U_w$} & \textbf{Ablated $U_w$} & \textbf{Change} \\
\midrule
T1 & No-hint rulebook (category list removed) & Gemini-4-Neon (3\,h) & $+0.9101$ & $+0.5512$ & $-0.3589$ \\
T2 & Frozen 200-ep.\ logs + 2\,h extra offline analysis & GPT-6.2-Astra (1\,h + 2\,h) & $+0.1920$ & $+0.3023$ & $+0.1103$ \\
T3 & Blind open-loop plan (200 probes fixed up front) & Gemini-4-Neon (3\,h) & $+0.9101$ & $+0.2376$ & $-0.6725$ \\
T4 & Offline replay of 191 adaptive logs (0 new ep.) & Gemini-4-Neon (offline) & $+0.9101$ & $+0.4166$ & $-0.4935$ \\
\bottomrule
\end{tabular}
\end{table}

\subsection{Operational Audits: Response Gaps, Safety Refusals, and Wall-Clock Policies}
\label{app:audits}

\begin{itemize}[leftmargin=1.5em,itemsep=0.15em,topsep=0.2em]
\item \textbf{Long response gaps and GLM verification.} Across all \NVTwoMainRuns{} Standard-Tier sessions, \NVTwoDiagAllStalled{} recorded at least one five-minute gap between completed assistant outputs, concentrated in Zhipu GLM (\NVTwoDiagGlmStalled{}/\NVTwoDiagGlmRuns{} GLM runs; marked $^\dagger$ in Table~\ref{tab:unified-results} and Figure~\ref{fig:standard-main}). Proxy logs across all 2,781 GLM requests show healthy median throughput of 74--87 tokens/s, with 53 of 54 GLM runs finishing voluntarily before the one-hour limit. Nearly half of the flagged sessions stem solely from normal streaming turns hitting the 32k output-token limit on long reasoning traces, while the rest mostly involve mid-stream disconnects including one 500 overload error. Re-running all \NVTwoDiagGlmStalled{} flagged GLM sessions later reproduced the same response-gap pattern without improving mean understanding, confirming GLM's band is not due to transient serving failures.
\item \textbf{Anthropic safety refusals and rerun check.} Across the main Standard-Tier runs, Anthropic's safety classifier triggered mid-session refusals on \NVTwoDiagSonnetCanRefusal{} Claude Sonnet 5.5 and \NVTwoDiagFableCanRefusal{} Claude Fable 5.2 sessions, and \NVTwoDiagOpusCanRefusal{} on Claude Opus 5.5. Supplemental exit-1 logs recorded \NVTwoDiagSonnetSupExitOne{} Sonnet and \NVTwoDiagFableSupExitOne{} Fable incidents, while relay-level logs across 15 Anthropic sessions confirmed \NVTwoDiagMicuAssistantMsgs{} assistant turns and \NVTwoDiagMicuThinkingBlocks{} thinking blocks without wall-clock starvation. An earlier rerun configuration of Claude Fable 5.2 achieved Macro $U_w = \NVTwoDiagFableRerunOneMacro{}$ versus main $\NVTwoMacroFable{}$, confirming that Claude Fable 5.2 and GPT-6.2-Sol ($\NVTwoMacroSolSixTwo{}$) remain indistinguishable within repeat uncertainty.
\item \textbf{Wall-clock-dependent policies.} Across all \NVTwoMainRuns{} Standard-Tier sessions, \NVTwoDiagClockTotal{} submitted \texttt{bot.py} files read wall-clock time. Idle-core re-evaluation found \NVTwoDiagClockSensitive{} compute-sensitive on Exam score (\NVTwoDiagClockRepeatNoise{} with repeat noise) and zero effect on $U_w$.
\end{itemize}

\subsection{Evaluated Models' Roles in Benchmark Construction}
\label{app:construction}

Three evaluated coding agents assisted in building, documenting, or auditing Lab-Games prior to evaluation. All engineering workspaces were strictly isolated from evaluation containers, with no source, internet, or cross-session memory access:
\begin{enumerate}[leftmargin=1.5em,itemsep=0.15em,topsep=0.2em]
\item \emph{Engine and harness code.} Claude Opus 5.5 co-authored environment engines, reference programs, and harness modules (\NAppCFBuildCommits{} commits in the Foundational-Tier history). In evaluation, it ranks 6th on Standard-Tier Macro $U_w$ and 8th on Foundational-Tier mean $U$ (6th by policy rank), achieving strictly negative no-play probe means ($[\NAppCFProbeOpusMeanMin{}, \NAppCFProbeOpusMeanMax{}]$).
\item \emph{Rulebook drafting.} Gemini-4-Neon drafted natural-language task statements verified directly against engine source code and blind re-implementations, with \NAppCFBuildImplRingfieldAgree{}/\NAppCFBuildImplRingfieldGames{} Ringfield and \NAppCFBuildImplHookMineAgree{}/\NAppCFBuildImplHookMineGames{} HookMine exact episode matches. Without play, its scores (\NNeonarmHookMineAzeroShare{} on HookMine, \NNeonarmBossRushAzeroShare{} on Boss Rush; no-play probe means $[\NAppCFProbeNeonMeanMin{}, \NAppCFProbeNeonMeanMax{}]$) match other agents' baselines.
\item \emph{Verification and audits.} GPT-6.2-Astra ran local ledger verification, cross-family shortcut checks, and independent early-stopping annotation. Without play, its scores (\NArmsHookMineAzeroAstraShare{} on HookMine, \NArmsBossRushAzeroAstraShare{} on Boss Rush; no-play probe means $[\NAppCFProbeAstraMeanMin{}, \NAppCFProbeAstraMeanMax{}]$) remain near baseline, confirming that its strong evaluation scores arise from experimental discovery during play.
\end{enumerate}

\end{document}